\documentclass[lettersize,journal]{IEEEtran}
\usepackage{amsmath,amsfonts}
\usepackage{algorithmic}
\usepackage{array}
\usepackage[caption=false,font=normalsize,labelfont=sf,textfont=sf]{subfig}
\usepackage{textcomp}
\usepackage{stfloats}
\usepackage{url}
\usepackage{verbatim}
\usepackage{graphicx}
\usepackage{color}

\usepackage{booktabs}
\usepackage{multirow}

\usepackage[
    colorlinks=true,
    urlcolor=blue,
    linkcolor=black,
    citecolor=black
]{hyperref}

\usepackage{booktabs}
\usepackage{tabularx}

\newcommand{\mstd}[2]{#1\,$\pm$\,{\fontsize{5pt}{6pt}\selectfont #2}}

\def\BibTeX{{\rm B\kern-.05em{\sc i\kern-.025em b}\kern-.08em
    T\kern-.1667em\lower.7ex\hbox{E}\kern-.125emX}}
    
\usepackage{balance}
\begin{document}
\title{TerraCon: A Terrain Constraint-Annotated Human Locomotion Dataset for Assistive Robotics}

 \author{Lulu~Song, Sha~Fan, Fengyuan~Yu, Xinrui~Chen,
 Jiaqi~Miao, Zi'ang~Lu, Yuecong~Xu, and Chao~Deng%
 \thanks{Lulu~Song, Sha~Fan, Fengyuan~Yu, Xinrui~Chen,
 Jiaqi~Miao, and Zi'ang~Lu are with the College of Automation,
 Nanjing University of Posts and Telecommunications, Nanjing, China.
 Yuecong~Xu is with the Department of Electrical and Computer
 Engineering, National University of Singapore, Singapore.
 Chao~Deng is with the College of Automation and the Institute
 of Advanced Technology, Nanjing University of Posts and
Telecommunications, Nanjing, China.
 Sha~Fan and Yuecong~Xu are the corresponding authors
(e-mail: fansha\_90@njupt.edu.cn; yc.xu@nus.edu.sg).}
 }
 \IEEEaftertitletext{\vspace{-35pt}}

\maketitle

\begin{abstract}
Adaptive assistance in lower-limb robots requires accurate perception of human locomotion states and terrain conditions. 
In real-world environments, diverse terrain geometry determines available foothold distributions and shapes locomotion patterns.
However, existing datasets provide limited coverage of systematically designed scenarios with complex terrain geometries.
Broader coverage would support the analysis of locomotion adaptations and the training and evaluation of motion-based terrain perception methods.
To address this gap, we introduce TerraCon, a terrain constraint-annotated human locomotion dataset.
TerraCon characterizes geometric constraints imposed by the terrain on foot placement within a locomotion-centered coordinate frame.
Accordingly, locomotion data are collected using wearable inertial and plantar pressure sensors across scenarios with individual and combined directional constraints.
The recordings are annotated with bilateral gait phases and 3D terrain constraints relative to the ipsilateral and contralateral lower limbs.
TerraCon contains approximately 12 hours of recordings from 48 participants across 17 terrain scenarios. 
Finally, a benchmark is established to evaluate representative models for orientation angle prediction, gait phase classification, and terrain constraint prediction under subject, scenario and joint generalization settings. 
The benchmark results assess the value of individual constraint scenarios for locomotion modeling under more complex terrain configurations and highlight the potential and challenges of terrain constraint inference.

\end{abstract}


\section{Introduction}

\begin{figure}[t]
\centering
\includegraphics[width=\linewidth]{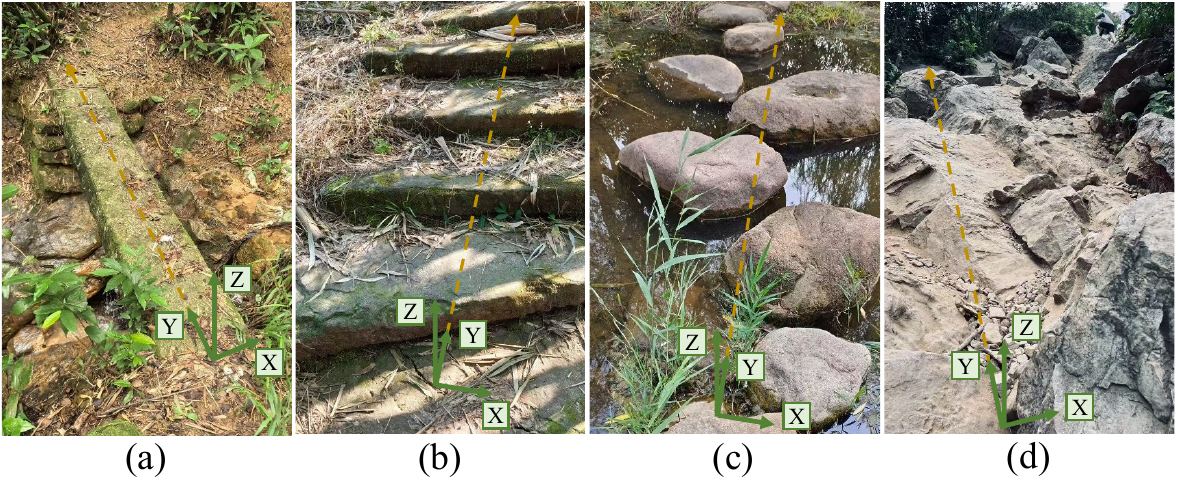}
\caption{Representative terrain conditions characterized by spatial constraints along the X, Y, and Z directions.
The yellow trajectory indicates the forward direction of the subject.
(a) Narrow pathway with lateral constraints along the X-axis.
(b) Mountain stone steps with vertical variations along the Z-axis.
(c) Stepping stones with irregular foothold distributions along the X and Y directions.
(d) Irregular rocky terrain with coupled variations along the X, Y, and Z directions.}
\label{fig:terrain_examples}
\end{figure}

\IEEEPARstart{L}{ower-limb} assistive robots have primarily focused on locomotion assistance in structured scenarios, such as level walking and stair climbing~\cite{molinaro2024estimating,zhang2026data}.
Under such structured conditions, periodic locomotion patterns have been widely exploited for gait state estimation and assistance control~\cite{ sepas2023deep,zhou2025robust}.
However, in real-world environments, diverse terrain conditions induce locomotion adaptations that deviate from periodic locomotion patterns~\cite{matthis2018gaze}.
Examples include narrow pathways that restrict lateral foot placement, stairs that introduce vertical displacement, and irregular terrain with coupled variations across directions, as illustrated in Fig.~\ref{fig:terrain_examples}.
Different terrain conditions require distinct assistance strategies for assistive robots~\cite{tricomi2025leveraging,qian2024terrain}.
Reliable terrain perception can support automatic adaptation of robotic assistance to changing environments.

Datasets relevant to lower-limb assistive robotics include visual environment datasets and human locomotion datasets.
Visual environment datasets provide images or paired visual and depth recordings of locomotion environments, along with environment annotations, to support training and evaluation of terrain recognition methods~\cite{kurbis2024development, whipps2024lavated,martin2023jrdb}.
During deployment, perception systems process camera or depth observations to recognize terrain categories or reconstruct environmental geometry~\cite{tricomi2025leveraging, wang2025exosense}.
Such approaches require additional cameras or depth sensors.
Moreover, observations of the surrounding terrain do not by themselves identify the footholds selected by the user or the local spatial conditions encountered along the chosen path.
In contrast, human locomotion reflects body-environment interaction, and adaptations in foothold selection and lower-limb orientation encode environmental information~\cite{matthis2018gaze, muller2024analysis}.
Existing motion datasets capture human movement across predefined locomotion scenarios to support locomotion analysis and assistance control~\cite{dimitrov2023high}.
Using models trained on such datasets, assistive robotic systems identify predefined locomotion modes from wearable sensor signals and select the corresponding assistance strategies~\cite{lee2024ai}.
However, existing locomotion datasets cover structured terrain scenarios, including level ground, stairs, and ramps.
Geometric variations are commonly introduced within each scenario, such as changes in stair height or ramp inclination.
Real-world environments can combine geometric features that are not adequately described by a single predefined category.
Characterizing locomotion under complex terrain geometries requires recordings across the relevant geometric configurations.
The large number of possible terrain geometry combinations makes exhaustive data collection impractical for locomotion modeling and motion-based terrain perception.

The influence of terrain geometry on human locomotion depends on the direction of travel. 
For example, ascending and descending the same staircase require different lower-limb movements despite unchanged terrain geometry. World-coordinate descriptions alone do not explicitly relate terrain geometry to the direction of travel. 
We define a locomotion-centered terrain coordinate frame that follows the human forward direction (Fig.~\ref{fig:terrain_examples}).
The X-, Y-, and Z-axes define the lateral, forward, and vertical directions, respectively. 
Terrain geometry is described through individual and combined variations along these directions.
By decomposing complex terrain into physically interpretable directional constraints, the frame enables (i) analysis of how individual constraints affect locomotion, (ii) inference from locomotion under individual constraints to locomotion under combined constraints, and (iii) inverse inference from locomotion adaptations to terrain constraints.

%----------------------------
%----------------------------
%----------------------------
\begin{table*}[t]
\centering
\caption{Comparison of TerraCon with published datasets.}
\label{tab:dataset_comparison}

\begingroup
\setlength{\tabcolsep}{4.5pt}
\renewcommand{\arraystretch}{1.18}
\newcommand{\cmark}{$\checkmark$}
\newcommand{\xmark}{--}

\resizebox{\textwidth}{!}{%
\begin{tabular}{@{}lllcccccc@{}}
\toprule
\multirow{2}{*}[-2pt]{Dataset}
& \multicolumn{2}{c}{Dataset characteristics}
& \multicolumn{4}{c}{Spatial locomotion conditions}
& \multicolumn{2}{c}{Annotations} \\
\cmidrule(lr){2-3}
\cmidrule(lr){4-7}
\cmidrule(l){8-9}

& Sensors
& Variations
& Lat. (X)
& Fwd. (Y)
& Vert. (Z)
& Decomp. \& Comb.
& Gait
& 3D Constraints \\
\midrule

Dimitrov \emph{et al.}~\cite{dimitrov2023high}
& MoCap, FPs, HDsEMG, IMUs
& Sidestepping, transitions, speed, ramps, stairs
& \xmark & \xmark & \cmark & \xmark
& \cmark & \xmark \\

Schreiber \& Moissenet~\cite{schreiber2019multimodal}
& MoCap, FPs, EMG
& Walking speed
& \xmark & \xmark & \xmark & \xmark
& \cmark & \xmark \\

van der Zee \emph{et al.}~\cite{vanderzee2022biomechanics}
& MoCap, FPs
& Speed, step length, step width
& \cmark & \cmark & \xmark & \xmark
& \xmark & \xmark \\

Wang \emph{et al.}~\cite{wang2025dataset}
& MoCap, FPs
& Walking and running, speed, step width
& \cmark & \xmark & \xmark & \xmark
& \cmark & \xmark \\

Chatzaki \emph{et al.}~\cite{chatzaki2021smart}
& IMUs, PPSs
& Age, Parkinson's disease, turning, transitions, speed
& \xmark & \xmark & \xmark & \xmark
& \cmark & \xmark \\

Voisard \emph{et al.}~\cite{voisard2025dataset}
& IMUs
& Age, neurological/orthopedic conditions, turning
& \xmark & \xmark & \xmark & \xmark
& \cmark & \xmark \\

Fukuchi \emph{et al.}~\cite{fukuchi2018public}
& MoCap, FPs
& Age groups, walking speed
& \xmark & \xmark & \xmark & \xmark
& \xmark & \xmark \\

Losing \& Hasenj{\"a}ger~\cite{losing2022multimodal}
& IMUs, PPSs, eye tracker
& Turning, ramps, stairs, pavements
& \xmark & \xmark & \cmark & \xmark
& \cmark & \xmark \\

Lencioni \emph{et al.}~\cite{lencioni2019human}
& MoCap, FPs, EMG
& Age, heel/toe walking, speed, stairs
& \xmark & \xmark & \cmark & \xmark
& \cmark & \xmark \\

Camargo \emph{et al.}~\cite{camargo2021comprehensive}
& MoCap, FPs, EMG, IMUs, GONs
& Speed, ramp inclination, stair height
& \xmark & \xmark & \cmark & \xmark
& \cmark & \xmark \\

Grimmer \emph{et al.}~\cite{grimmer2023darmstadt}
& MoCap, FPs, EMG, IMUs
& Gait transitions, stair height
& \xmark & \xmark & \cmark & \xmark
& \xmark & \xmark \\

Reznick \emph{et al.}~\cite{reznick2021lower}
& MoCap, FPs
& Transitions, speed, acceleration, inclines, stairs
& \xmark & \xmark & \cmark & \xmark
& \cmark & \xmark \\

Luo \emph{et al.}~\cite{luo2020database}
& IMUs
& Slopes, cross-slopes, stairs, surface irregularity
& \cmark & \xmark & \cmark & \xmark
& \xmark & \xmark \\

Jlassi \emph{et al.}~\cite{jlassi2024nacob}
& IMUs
& Surface type and irregularity
& \xmark & \xmark & \xmark & \xmark
& \xmark & \xmark \\

\midrule

TerraCon (Ours)
& IMUs, PPSs
& Individual and combined 3D terrain variations
& \cmark & \cmark & \cmark & \cmark
& \cmark & \cmark \\

\bottomrule
\end{tabular}%
}

\vspace{3pt}
\begin{minipage}{\textwidth}
\scriptsize
MoCap: optical motion capture;
FPs: force plates;
EMG: electromyography;
HDsEMG: high-density surface EMG;
IMUs: inertial measurement units;
PPSs: plantar pressure sensors;
GONs: electrogoniometers;
–: not varied, not applicable, or not reported.
Lat. (X), Fwd. (Y), and Vert. (Z) indicate variations in lateral step width, forward step length, and vertical terrain elevation.
Decomp. \& Comb. denotes systematic decomposition of complex terrain into individual geometric components and their combinations.
Gait indicates the availability of gait event or gait phase annotations.
3D Constraints indicates the availability of quantitative
3D terrain constraint annotations.
\end{minipage}

\endgroup
\end{table*}
%----------------------------
%----------------------------
%----------------------------
%----------------------------

Based on this perspective, we introduce TerraCon, a terrain constraint-annotated human locomotion dataset for studying terrain-induced locomotion adaptations and motion-based terrain perception in assistive robotics.
Unlike existing locomotion datasets, which are typically designed by scenario categories, TerraCon organizes scenarios with individual and combined spatial constraints using the established locomotion-centered coordinate frame.
Locomotion data are collected using wearable inertial and plantar pressure sensors.
TerraCon contains approximately 12 hours of recordings from 48 participants, each completing 34 trials across 17 scenarios.
The recordings are annotated with bilateral gait phases and 3D terrain constraints.
We establish benchmarks for orientation angle prediction, gait phase classification, and terrain constraint prediction.
Our dataset and benchmark are publicly available at 
\url{https://github.com/AICON3/TerraCon}.
The main contributions of this work are summarized as follows:
\begin{enumerate}
\item We introduce TerraCon, a locomotion dataset with terrain scenarios systematically designed based on the established locomotion-centered coordinate frame. 
The scenario design incorporates individual and combined directional constraints.

\item 
TerraCon provides bilateral gait-phase labels and quantitative ipsilateral and contralateral terrain constraint annotations along the X, Y, and Z axes.

\item A benchmark is established using representative models for orientation angle prediction, gait phase classification, and terrain constraint prediction. Model performance is evaluated on unseen subjects, unseen terrain constraint configurations, and settings where both subjects and configurations are unseen.

\item We further investigate how environmental spatial constraints affect locomotion and examine the value of individual constraint scenarios for locomotion modeling under more complex terrain configurations. The potential and limitations of inferring terrain constraints from human motion are also assessed across subjects and terrain configurations.

\end{enumerate}

The rest of this paper is organized as follows.
We first review existing locomotion datasets and research on locomotion analysis and motion-based terrain inference in Section~\ref{sec:related_work}.
Section~\ref{sec:data_collection} describes the construction of TerraCon, including terrain scenario design, wearable sensor setup, and the data acquisition protocol.
The dataset composition and processing procedure are then presented in Section~\ref{sec:dataset}, together with gait phase annotation, bilateral terrain constraint annotation, and statistical analysis of locomotion patterns.
In Section~\ref{sec:benchmark}, we establish benchmark tasks and evaluate representative  models under subject- and scenario-level settings.
Finally, Section~\ref{sec:conclusion} concludes this paper and discusses the current limitations and future directions.

\section{Related Work}
\label{sec:related_work}

\subsection{Human Locomotion Datasets}

Human locomotion datasets provide an empirical basis for studying human movement and its adaptation to environmental conditions~\cite{guo2025gait}.
Representative datasets capture variations in human-related factors and environmental conditions, as summarized in TABLE~\ref{tab:dataset_comparison}.
Human-related factors include movement tasks, locomotion parameters, and participant characteristics.
Movement tasks include sidestepping, turning, and locomotion transitions~\cite{dimitrov2023high,chatzaki2021smart}.
Locomotion parameters include walking speed, step length, and step width~\cite{schreiber2019multimodal,vanderzee2022biomechanics,wang2025dataset}.
Participant characteristics include age~\cite{chatzaki2021smart,fukuchi2018public}, anthropometric measures~\cite{vanderzee2022biomechanics}, and neurological or orthopedic conditions~\cite{chatzaki2021smart,voisard2025dataset}.
Studies of movement tasks and locomotion parameters characterize gait changes across walking conditions, while studies of participant characteristics examine gait differences across individuals and populations.
Environmental conditions include recording settings, terrain geometry, and surface properties.
Recording settings include treadmill-based experiments, indoor overground courses, and outdoor urban routes~\cite{fukuchi2018public,losing2022multimodal}.
Terrain geometry varies through ramp inclinations and stair heights~\cite{camargo2021comprehensive,grimmer2023darmstadt}.
Datasets also include irregular terrain and different walking surfaces to study locomotion adaptations to surface geometry and properties~\cite{luo2020database,jlassi2024nacob}.
Existing locomotion datasets cover structured terrain scenarios, including level ground, stairs, and ramps.
Recordings are commonly organized by terrain category, with geometric parameters specified within each category.
Geometric relationships between scenarios from different categories are less explicitly described.
However, real-world environments can combine geometric features that are not adequately described by a single predefined category.
Characterizing locomotion under complex terrain geometries requires recordings across the relevant geometric configurations.
The large number of possible feature combinations and parameter settings makes exhaustive scenario construction and data collection impractical.
To support systematic comparisons across terrain configurations, TerraCon incorporates individual and combined geometric variations into the scenario design.

Existing datasets provide gait and terrain annotations to support locomotion analysis and terrain inference.
Gait annotations include events such as initial contact and toe-off,
and phases such as stance and swing~\cite{chatzaki2021smart,voisard2025dataset,chao2022gaitset}.
Terrain annotations often include nominal geometric parameters, such as stair height and ramp inclination~\cite{camargo2021comprehensive,grimmer2023darmstadt,vielemeyer2026full}.
However, nominal geometric parameters alone do not explicitly describe the spatial relationships among locally available footholds relative to the direction of travel.
We investigate how terrain annotations can account for the direction of travel to explicitly represent local foothold geometry.
In TerraCon, the proposed labels give signed coordinate differences between predefined reachable foothold centers for the ipsilateral and contralateral limbs in a locomotion-centered coordinate frame.

\subsection{Locomotion Analysis and Terrain Inference}
Data-driven human locomotion analysis uses models to learn how limb movements evolve over time and vary across walking conditions.
Accurate human locomotion analysis helps assistive robots coordinate assistance with human movement.
For example, gait phase estimation supports synchronization of assistive torque with the gait cycle~\cite{medrano2023realtime}.
Joint motion prediction can support advance planning of robotic assistance~\cite{tang2026human}.
Locomotion mode recognition guides the selection of assistance profiles for different walking conditions~\cite{zhang2024realtime}.
Motion data for locomotion analysis are commonly collected using optical motion capture (MoCap) systems or wearable inertial measurement units (IMUs).
MoCap systems measure body kinematics within calibrated recording spaces, typically in laboratory settings.
Wearable IMUs enable motion recording beyond laboratory environments without external cameras~\cite{phan2026biomechanics}.
Various learning methods analyze IMU recordings to characterize human movement.
Recurrent neural networks (RNNs) incorporate body shape information to reconstruct human motion~\cite{xiao2024fast}.
Temporal convolutional networks (TCNs) combined with physical constraints estimate lower limb kinematics~\cite{guo2025physics}.
Hybrid architectures combine temporal convolutions and Transformer layers for gait phase estimation~\cite{ji2025human}.
Mamba models use hierarchical processing to estimate body poses and global translation from sparse IMU measurements~\cite{liao2025hiposer}.
Large language models (LLMs) guide semantic alignment between inertial recordings and activity descriptions for recognition across datasets~\cite{yan2025semantic}.
Beyond model architecture, generalization to unseen participants and terrain configurations is an important aspect of model evaluation.
While terrain generalization is commonly assessed using held-out terrain categories or individual geometric parameter settings, transfer to unseen combinations of geometric variations remains underexplored.
To address this gap, TerraCon defines systematic training and test splits to evaluate whether models trained on individual geometric variations generalize to unseen combinations.

Beyond characterizing human movement, locomotion recordings provide information about terrain conditions.
MoCap data have been used to reconstruct the spatial geometry of support surfaces.
Simos \emph{et al.} infer potential foot contacts from low, locally stationary ankle and toe trajectories.
Contact information guides the fitting of predefined ramps, staircases, independent support surfaces, and seats in a virtual environment.
Body trajectories constrain the reconstructed geometry to avoid intersections with the moving body~\cite{simos2026terra}.
However, camera setup and marker visibility requirements limit optical MoCap deployment in everyday environments~\cite{ma2025vmarker}.
Wearable IMUs capture body motion through acceleration and angular velocity measurements in local sensor frames.
Existing studies use IMU signals to recognize terrain conditions and estimate geometric parameters.
For example, Weigand \emph{et al.} estimate stair inclination using measurements from a single shank-mounted IMU~\cite{weigand2022continuous}.
Coser \emph{et al.} use lower limb IMU recordings to classify terrain conditions and estimate ramp inclination and stair height~\cite{coser2025deep}.
We observe that the reviewed methods rely on predefined terrain categories or geometric priors for terrain inference.
Complex environments may contain geometric combinations beyond the assumed categories or structures.
TerraCon supports direct prediction of quantitative terrain relationships from wearable motion signals without requiring a preceding terrain classification step.
The benchmark evaluates terrain constraint prediction across participants and terrain configurations.
In addition, unlike MoCap systems, IMUs do not directly measure body positions in world coordinates. In TerraCon, data collection  standardized initial posture by requiring participants to stand upright with feet together before each trial. 
The standardized initial posture provides a reference for future studies of spatial motion estimation and 3D terrain reconstruction.

\section{Dataset Collection}
\label{sec:data_collection}
In this section, we describe the construction of the proposed dataset, including the locomotion-centered terrain coordinate frame, terrain scenario design, sensor configuration, and experimental protocol.

\subsection{Locomotion-Centered Terrain Coordinate Frame}
Terrain constraints refer to geometric restrictions on foot placement imposed by the spatial arrangement of available footholds.
A locomotion-centered terrain coordinate frame is established to describe terrain constraints relative to the direction of travel.
The Y-axis aligns with the direction of travel in each trial, while the X- and Z-axes represent the lateral and vertical directions, respectively.
The coordinate frame provides a shared geometric representation for systematic scenario design and quantitative terrain annotation across different terrain configurations.
In the terrain schematics, yellow lines indicate the direction of travel during forward trials, and green arrows indicate the positive directions of the coordinate axes.

\subsection{Terrain Scenario Design}
The terrain scenarios are designed to investigate human locomotion under spatial constraints, formalized through feasible foothold configurations.
Locomotion proceeds through ordered sequences of foothold configurations rather than isolated geometric states.
The scenario design captures both individual configurations and directed transitions between consecutive footholds.
To illustrate the number of possible transitions, consider $n$ discrete constraint levels per spatial direction.
Assuming all combinations and transitions are admissible, a single axis yields $n^2$ ordered transitions.
Accordingly, separate coverage of three individual axes involves $3n^2$ transitions.
Coverage of the three possible two-axis combinations produces $3n^4$ transitions.
Joint coverage of all three axes produces $(n^3)^2=n^6$ nominal transitions.
TerraCon scenarios are categorized by the number of constrained axes as unconstrained, single-axis, two-axis, or three-axis scenarios.
The individual and combined constraint scenarios enable evaluation of whether models trained on single-axis data generalize to unseen multi-axis combinations.
Successful transfer may reduce the need for exhaustive data collection across geometric combinations.

\subsubsection{Unconstrained locomotion scenario}
To establish a reference condition without explicit spatial constraints, participants walk forward on a wide, flat pathway.
The scenario is denoted as $WALK$, with no predefined foothold constraints.

\subsubsection{Single-axis constraint scenarios}
Single-axis scenarios were designed to examine locomotion responses to geometric variations along the X-, Y-, and Z-axes.

\begin{figure}[t]
    \centering
    \includegraphics[width=0.32\textwidth]{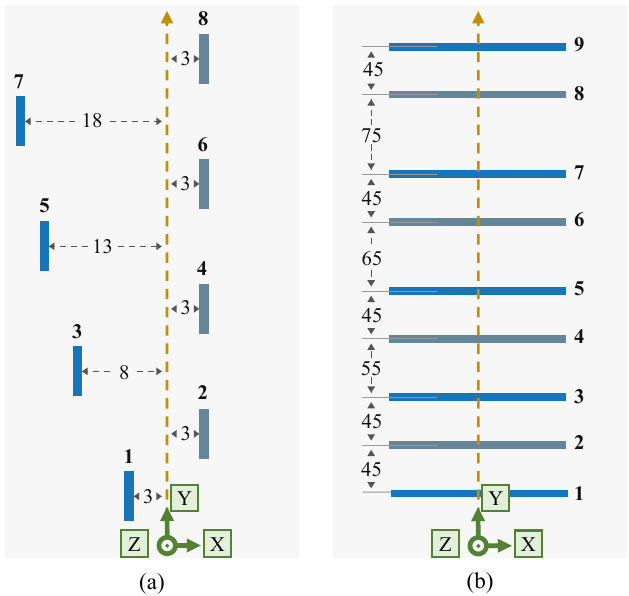}
    \vspace{-0.6em}
    \caption{Designed single-axis constraint locomotion scenarios
in the TerraCon dataset:
(a) X-axis constraint scenario ($X$) and
(b) Y-axis constraint scenario ($Y$).
Only representative portions of the complete experimental
routes are shown.}
    \label{fig:terrain_design_walk}
\end{figure}

The X-axis constraint scenario, denoted as $X$, characterizes lateral spatial constraints by varying available foot placement positions along the X-axis, as illustrated in Fig.~\ref{fig:terrain_design_walk}(a). 
Step width is the lateral distance between consecutive left and right foot placements. A mean step width of $16.8 \pm 4.4$ cm was reported for healthy young adults during overground walking at a comfortable, self-selected speed~\cite{collins2013two}.
Accordingly, the lateral offset of each available foothold from a reference line aligned with the direction of travel is specified based on step width characteristics.
Six lateral offset distances of 3, 8, 13, 18, 23, and 28 cm are selected to represent different levels of lateral spatial constraints. 
The 8 cm offset approximates half the reported mean step width, whereas the 3 cm offset represents a narrower placement. Larger offsets of 13, 18, 23, and 28 cm require progressively greater lateral foot placement adjustments. 
A $6\times6$ traversal strategy covers all combinations of left and right foot positions and yields 36 lateral foot placement states.

The Y-axis constraint scenario, denoted as $Y$, uses controlled foot placement variations along the Y-axis to characterize forward spatial constraints, as illustrated in Fig.~\ref{fig:terrain_design_walk}(b). 
Step length is defined as the forward distance between consecutive contralateral foot placements.
A mean step length of $79.2\pm3.6$ cm was reported for healthy young adults during overground walking at a comfortable, self-selected speed~\cite{collins2013two}.
Accordingly, six step lengths of 45, 55, 65, 75, 85, and 95 cm are selected at 10 cm intervals to represent different levels of forward spatial constraints. 
Step lengths of 65 and 75 cm fall within the typical range, whereas 45 and 55 cm represent shorter steps and 85 and 95 cm represent longer steps.
A $6\times6$ traversal strategy covers all combinations of consecutive left and right step lengths and yields 36 forward foot placement states.

\begin{figure*}[t]
    \centering
    \includegraphics[width=0.8\textwidth]{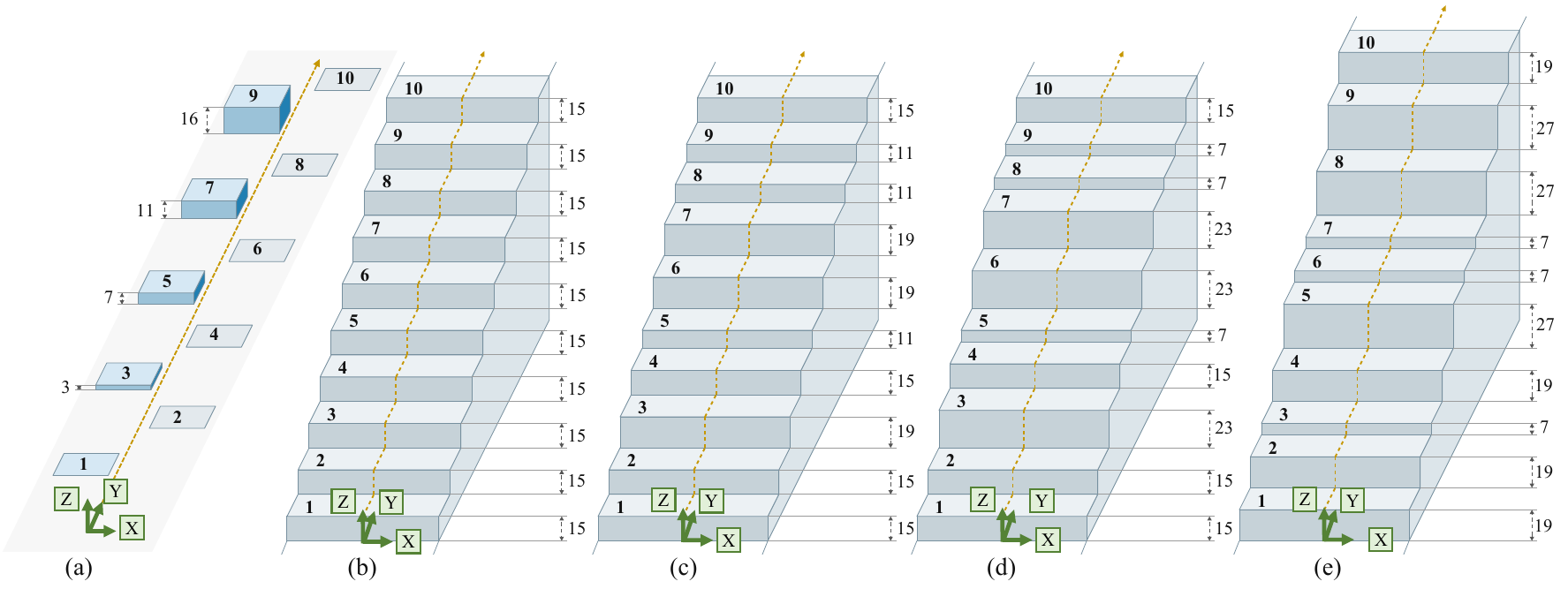}
    \vspace{-0.6em}
    \caption{Designed Z-axis terrain scenarios in the TerraCon dataset:
(a) non-accumulated height variation scenario ($Z1$),
(b) standard stair scenario ($STAIR$),
(c) small-amplitude accumulated height variation scenario ($Z2$),
(d) medium-amplitude accumulated height variation scenario ($Z3$),
and (e) large-amplitude accumulated height variation scenario ($Z4$).
(a) and (b) show a representative portion of the complete
experimental route.}
    \label{fig:terrain_design_z}
\end{figure*}

The Z-axis constraint scenario, denoted as $Z$, uses controlled foothold elevations to characterize vertical spatial constraints.
The vertical variations are categorized into non-accumulated and accumulated conditions according to their distribution along the walking direction.
The non-accumulated condition represents irregular terrains with independent height changes between consecutive footholds, where the elevation variations do not continuously increase along the walking direction, as shown in Fig.~\ref{fig:terrain_design_z}(a).
In contrast, the accumulated condition represents structured vertical environments, such as stairs, where foothold elevations gradually increase along the walking direction, as shown in Fig.~\ref{fig:terrain_design_z}(b)--(e).

The non-accumulated height variation scenario, denoted as $Z1$, introduces local vertical variations between consecutive footholds.
Adult shank length is approximately 40 cm according to anthropometric measurements~\cite{dumas2007adjustments}.
Based on adult shank dimensions and height variations observed in natural environments, six foothold heights of 0, 3, 7, 11, 16, and 20 cm are selected, as illustrated in Fig.~\ref{fig:terrain_design_z}(a).
The selected heights span approximately 0--50\% of adult shank length, from minor unevenness to larger vertical variations.
A $6\times6$ traversal strategy covers all transitions between the six foothold heights and yields 36 vertical transition conditions.

The accumulated height variation scenarios include a standard stair scenario, denoted as $STAIR$, and three modified stair scenarios, denoted as $Z2$--$Z4$, as illustrated in Fig.~\ref{fig:terrain_design_z}(b)--(e).
The $STAIR$ scenario represents a structured vertical environment with a fixed step height of 15 cm based on conventional stair dimensions and contains 13 ascending steps.
The $Z2$--$Z4$ scenarios introduce different levels of vertical variation while preserving the ascending structure of $STAIR$.
Specifically, $Z2$ uses step heights of 11, 15, and 19 cm to represent small-amplitude variations. The step heights in $Z3$ and $Z4$ are 7, 15, and 23 cm and 7, 19, and 27 cm, respectively, to represent medium- and large-amplitude variations.
Each modified stair scenario uses a $3\times3$ traversal of the three predefined step heights to define ten ascending steps.

\subsubsection{Two-axis constraint scenarios}

\begin{figure}[t]
    \centering
    \includegraphics[width=0.5\textwidth]{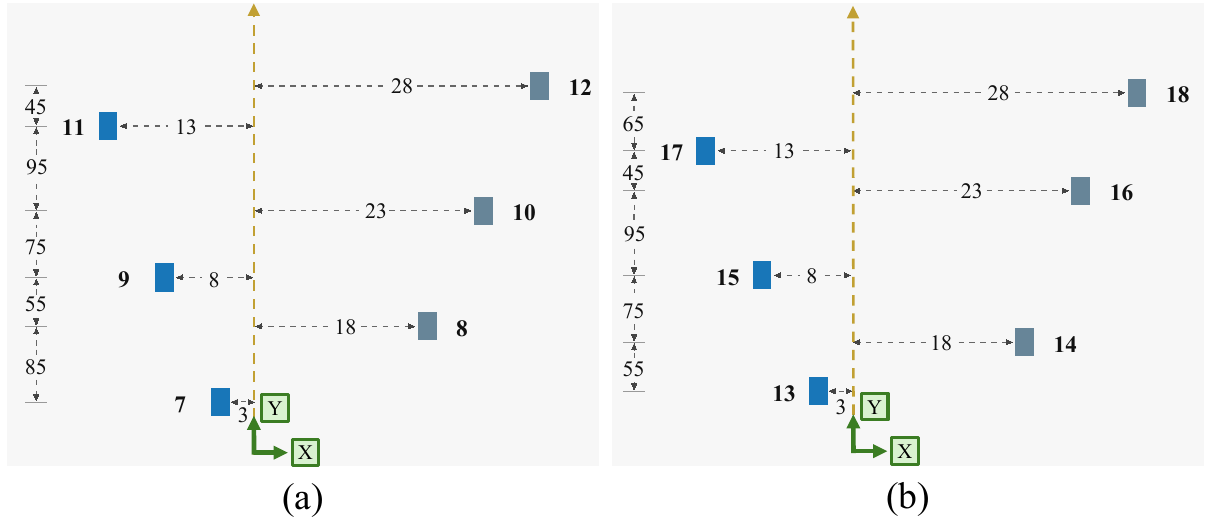}
    \vspace{-0.6em}
    \caption{Examples of XY-axis coupled constraint scenarios in the TerraCon dataset:
(a) and (b) represent different traversal patterns of lateral and forward foothold configurations.}
    \label{fig:terrain_design_XY}
\end{figure}

The two-axis constraint scenario, denoted as $XY$, combines lateral and forward foothold variations to investigate coupled spatial constraints in the horizontal plane.
The vertical dimension remains unconstrained.
Lateral foot placement and forward step length follow the predefined $X$- and $Y$-axis constraint configurations.
The resulting two-dimensional locomotion space and representative traversal patterns are illustrated in Fig.~\ref{fig:terrain_design_XY}.
By combining six lateral positions and six forward step lengths, the $XY$ scenario contains $6\times6$ spatial states.
Considering transitions between consecutive foothold states, the complete transition space contains $36\times36$ possible state transitions.
To reduce experimental complexity while maintaining sufficient spatial coverage, the 36 spatial states are divided into six groups according to their spatial distribution.
Six traversal sequences are defined by the group visit orders and denoted as $XY1$ (123456), $XY2$ (124536), $XY3$ (134256), $XY4$ (154236), $XY5$ (143526), and $XY6$ (143256).
Each traversal sequence specifies the order in which the spatial states are visited during locomotion.

\subsubsection{Three-axis constraint scenarios}

\begin{figure*}[t]
    \centering
    \includegraphics[width=0.75\textwidth]{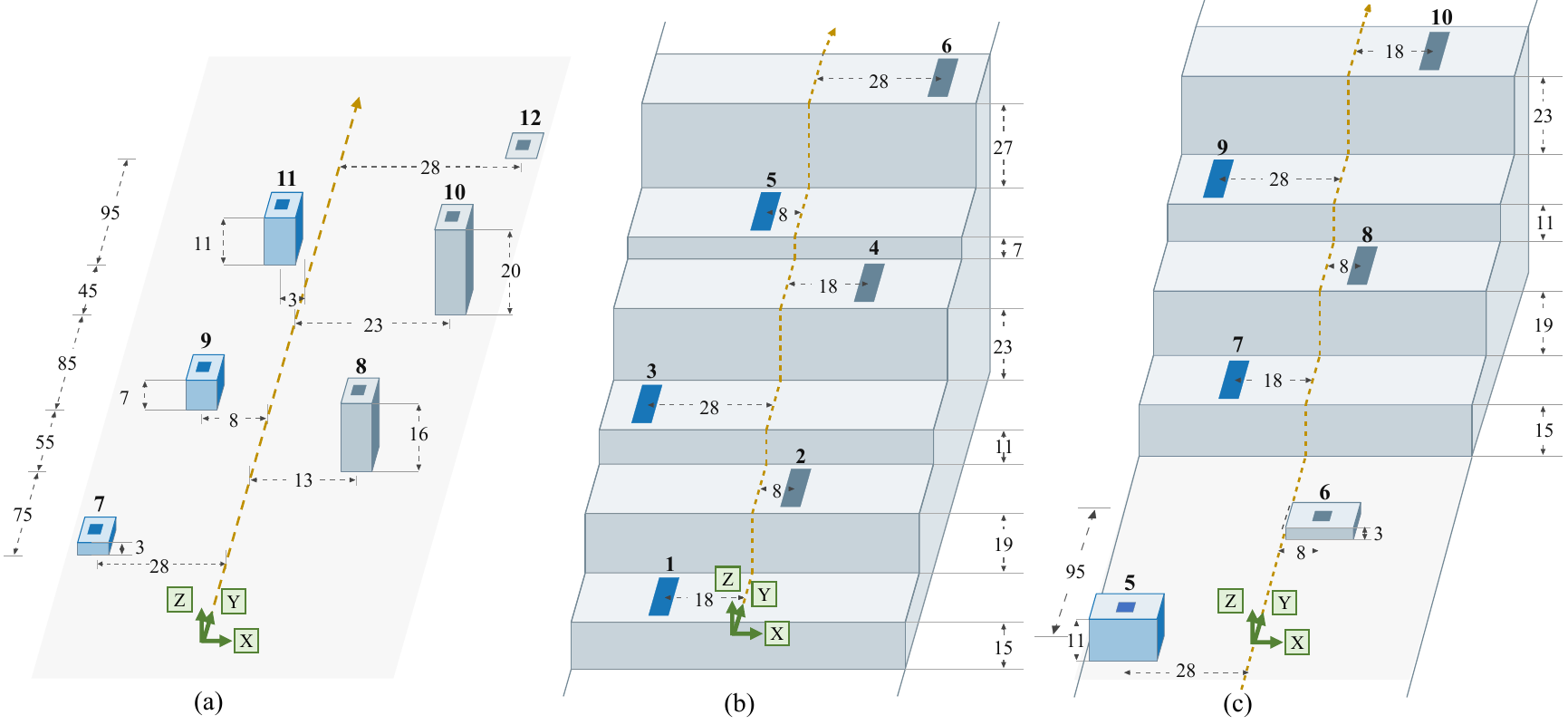}
    \vspace{-0.6em}
    \caption{Designed XYZ-axis coupled constraint scenarios in the TerraCon dataset:
(a) $XYZ1$ with non-accumulated vertical variations,
(b) $XYZ2$ with accumulated vertical variations,
and (c) $XYZ3$ with combined non-accumulated and accumulated vertical variations.
Only representative portions of the complete experimental routes are shown.
}
    \label{fig:terrain_design_XYZ}
\end{figure*}

The three-axis constraint scenarios, denoted as $XYZ$, combine lateral foot placement, forward step length, and foothold elevation to investigate three-dimensional terrain constraints.
The resulting three-dimensional locomotion environments are illustrated in Fig.~\ref{fig:terrain_design_XYZ}.
The horizontal configurations follow the predefined $X$- and $Y$-axis constraints. The vertical configurations follow the non-accumulated and accumulated height variation patterns of the $Z$-axis scenarios.
Three $XYZ$ scenarios are designed based on different combinations of horizontal and vertical constraints.
The $XYZ1$ scenario combines $X$- and $Y$-axis constraints with non-accumulated height changes between consecutive footholds, as illustrated in Fig.~\ref{fig:terrain_design_XYZ}(a).
The $XYZ1$ scenario contains 12 foothold positions.
The $XYZ2$ scenario combines horizontal constraints with accumulated, stair-like elevation changes, as illustrated in Fig.~\ref{fig:terrain_design_XYZ}(b).
The scenario contains 12 stair steps, with forward spacing along the Y-axis fixed due to space limitations.
The $XYZ3$ scenario combines non-accumulated and accumulated vertical variations, as illustrated in
Fig.~\ref{fig:terrain_design_XYZ}(c).
The $XYZ3$ scenario includes six foothold positions with non-accumulated height variations and six stair steps with accumulated height variations, for a total of 12 locomotion steps.

\subsection{Sensor Setup}
\label{sec:Sensor_Setup}

\begin{figure}[t]
    \centering
    \includegraphics[width=0.4\textwidth]{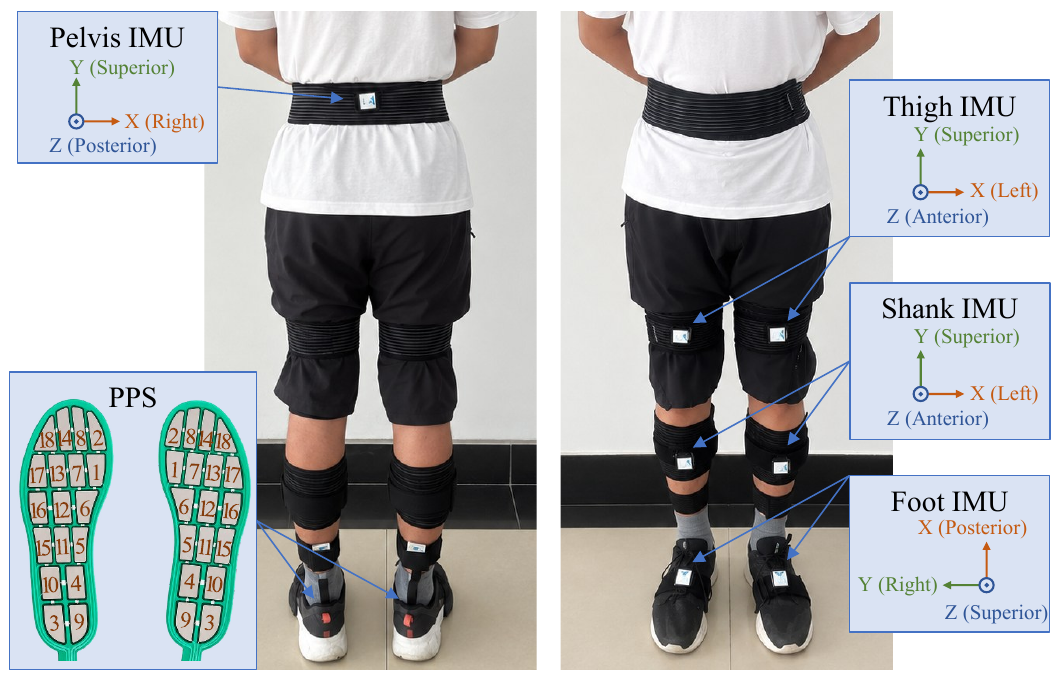}
    \vspace{-0.6em}
    \caption{Overview of the wearable sensor configuration and local coordinate definitions. IMUs are attached to the pelvis, thighs, shanks, and feet, while plantar pressure sensors are placed inside both shoes. The local coordinate axes of each IMU are illustrated and defined relative to the subject.}
    \label{fig:sensor_placement}
\end{figure}

\subsubsection{Inertial measurement units}
\label{sec:Sensor_Setup_imu}
We employ seven IMUs (WT901SDCL-BT50) to collect lower-limb motion data.
Each IMU records three-axis acceleration, angular velocity, and magnetic field data at 100 Hz.
The IMUs are attached to bilateral thighs, shanks, feet, and to the center of the posterior pelvis, as illustrated in Fig.~\ref{fig:sensor_placement}.
The thigh and shank IMUs are mounted on the anterior surfaces of the corresponding segments. 
The thigh, shank, and pelvis IMUs are mounted vertically, whereas the foot IMUs are mounted horizontally on the dorsal surfaces of the feet.
Each IMU follows a right-handed local coordinate system with axis directions shown in Fig.~\ref{fig:sensor_placement}.

\subsubsection{Plantar pressure sensors}

To assist with gait event identification, RX-ES42-18 plantar pressure sensors (PPSs) are employed to record plantar pressure signals during locomotion. 
Each sensor consists of a thin-film sensing matrix with 18 active sensing units in a $6\times4$ layout and samples at 50 Hz.
The sensing films are placed inside both shoes. 
The distribution and numbering of the sensing units are shown in Fig.~\ref{fig:sensor_placement}.

\subsubsection{Motion capture reference}

Marker-based optical motion capture provides reference orientations for evaluating IMU-based orientation estimates~\cite{Laidig2023VQF}. 
We use a NOKOV MoCap system to validate lower-limb orientation estimates from our IMU setup.
Reflective markers are placed on the lower-limb segments according to the Helen Hayes marker set.
MoCap and IMU data are collected from 10 participants during walking and stair climbing in the laboratory.
IMU-derived orientation angles are compared with the MoCap reference angles.
The mean absolute error (MAE) between IMU-derived and MoCap reference orientation angles is $2.8^\circ \pm 0.6^\circ$ across participants and scenarios. 
This error is below the $5^\circ$ MAE threshold adopted for clinical acceptability in a previous study of IMU-based lower-limb joint angle estimation~\cite{Marsan2025REEV}.

\subsection{Data Acquisition Protocol}
The study protocol was approved by the Institutional Review Board of Nanjing University of Posts and Telecommunications (Approval No. 2026B001).
%The study protocol was approved by the Institutional Review Board (institution and approval number withheld for anonymous review).
Written informed consent was obtained from all participants before data collection.
Participant information included age, sex, body weight, height, and lower-limb anthropometric measurements.
Anthropometric measurements included distances between anatomical landmarks on the pelvis, thighs, shanks, and feet.
After participant information was recorded, the IMUs and PPSs were fitted according to the predefined sensor placement protocol.
Participants then performed locomotion tasks across 17 experimental scenarios, with trials recorded in both traversal directions for each scenario.
The positions at the two ends of each experimental route were labeled $P_1$ and $P_2$.
Forward (FWD) trials proceeded from $P_1$ to $P_2$, whereas backward (BWD) trials proceeded from $P_2$ to $P_1$.
Participants faced the direction of travel in both traversal directions.
Before each trial, the IMUs were initialized to establish the orientation reference and synchronize time.
During initialization, participants stood upright with their feet together.
At the start of each trial, participants stood still at the designated starting position.
The trial start time was recorded before a standardized five-count countdown.
Participants began walking after the countdown.
Upon reaching the endpoint, participants stood still for another five-count countdown.
The trial end time was recorded after the countdown.
During each trial, IMU signals, PPS signals, and trial metadata were simultaneously recorded.
After all experimental scenarios were completed, data recording was stopped, and the IMUs and PPSs were removed.

\begin{figure}[t]
    \centering
    \includegraphics[width=0.45\textwidth]{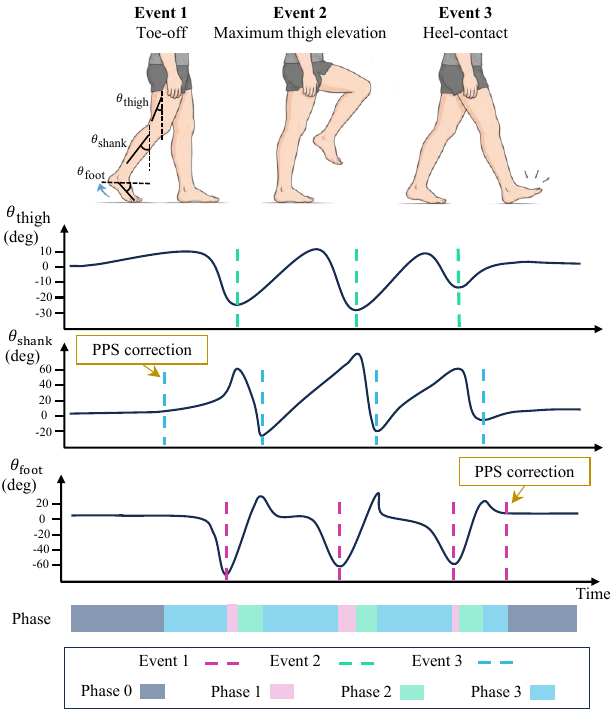}
    \vspace{-0.6em}
    \caption{Event-based gait phase annotation using IMU-derived lower-limb orientation angles and plantar pressure signals. Gait events are detected from IMU measurements and corrected using plantar pressure signals. The resulting events define four gait phases labeled 0--3.}
    \label{fig:gait_event_annotation}
\end{figure}

\section{Dataset Composition and Annotation}
\label{sec:dataset}
In this section, we introduce the composition and processing procedures of the proposed dataset.
The participant characteristics and locomotion trials are first described,  followed by the synchronization and organization of the multimodal recordings.
The gait phase and terrain constraint annotation strategies are then presented.
Finally, statistical analyses characterize the diversity of locomotion patterns in the dataset.

\subsection{Participants and Locomotion Trials}

A total of 48 participants were recruited for data collection, including 26
males and 22 females.
Participants had a mean age of $21.3\pm2.4$ years, a mean body weight of $64.4\pm14.4$ kg, and a mean height of $170.6\pm8.5$ cm.
Lower-limb anthropometric measurements were recorded for each participant, including distances between anatomical landmarks on the pelvis, thighs, shanks, and feet.
The dataset covers 17 terrain scenarios: unconstrained walking ($WALK$), single-axis constraint scenarios ($X$, $Y$, $STAIR$, and $Z1$--$Z4$), two-axis constraint scenarios ($XY1$--$XY6$), and three-axis constraint scenarios ($XYZ1$--$XYZ3$).
Each terrain scenario was traversed in both directions:
FWD ($P_1$ to $P_2$) and BWD ($P_2$ to $P_1$).
Accordingly, each participant completed 34 trials across the 17 terrain scenarios.

\subsection{Data Processing}
Raw IMU recordings are first converted from binary files into structured motion data containing acceleration, angular velocity, and orientation measurements.
The original timestamps are retained.
Missing frames caused by occasional hardware or communication issues are filled using temporal interpolation.
The original sampling rates of 100 Hz for IMU signals and 50 Hz for PPS signals are maintained.
Recordings from the seven IMUs are then synchronized using their timestamps.
PPS signals are aligned with the IMU recordings on the same time base.

\subsection{Gait Phase Annotation}
\label{sec:Gait_Phase_Annotation}

Gait event identification provides timing references for robot assistance control based on gait phase ~\cite{zhang2025lower}.
To generate gait phase labels, an event-based annotation strategy is applied to the synchronized IMU sequences.
Three biomechanically meaningful events occurring during ongoing locomotion are selected: toe-off, maximum thigh elevation, and heel-contact, as shown in Fig.~\ref{fig:gait_event_annotation}.
Candidate gait events are detected from lower-limb orientation angle trajectories recorded by IMU sensors.
Event 1 corresponds to toe-off and is identified by a local minimum in the foot orientation angle near the transition from stance to swing.
Event 2 corresponds to maximum thigh elevation during swing and is identified by a local minimum in the thigh orientation angle.
Event 3 corresponds to heel-contact and is identified by a local minimum in the shank orientation angle near the end of swing.
The timings of Events 1 and 3 are refined using PPS signals.
As shown in Fig.~\ref{fig:sensor_placement}, the sensing units cover the heel, midfoot, and forefoot regions of both feet.
For Event 1, the toe-off timing is refined based on the final loss of contact in the forefoot and toe regions.
Contact in these regions is monitored by sensing units 1, 2, 6, 7, 8, 12, 13, 14, 16, 17, and 18.
For Event 3, the heel-contact timing is refined based on the onset of a pressure increase in the heel region.
Heel pressure is monitored by sensing units 3, 4, 9, and 10.
Based on the corrected gait events, gait phase labels are generated independently for the left and right lower limbs.
Phase 1 spans Events 1 to 2, and Phase 2 spans Events 2 to 3.
Phase 3 extends from Event 3 to the next Event 1.
Phase 0 represents the stationary periods before and after locomotion.
Segments before the first valid gait event and after the last valid gait event are labeled as Phase 0.
Fig.~\ref{fig:gait_event_annotation} illustrates Events 1--3 and the corresponding labels for Phases 0–3.

\begin{figure}[t]
    \centering
    \includegraphics[width=0.35\textwidth]{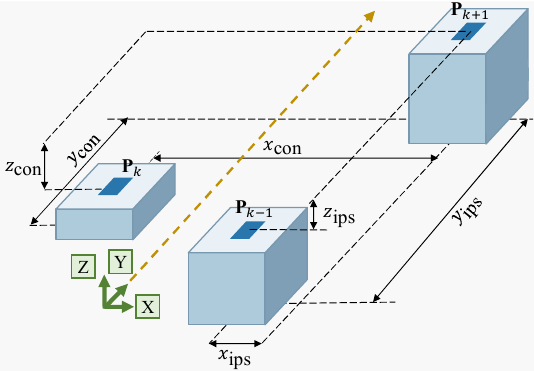}
    \vspace{-0.6em}
    \caption{Terrain constraint annotation based on predefined foothold configurations along the X, Y, and Z axes.}
    \label{fig:terrain_annotation_annotation}
\end{figure}

%--------------------------------
%--------------------------------
%--------------------------------

\subsection{Terrain Constraint Annotation}
\label{sec:Terrain_Constraint_Annotation}

Terrain constraint annotations are derived from predefined feasible foothold locations in each locomotion scenario.
The number and directions of the terrain labels correspond directly to the spatial constraints designed in each scenario.
Directions without designed constraints are treated as unconstrained and are excluded from the corresponding labels.
Terrain constraints are expressed in the locomotion-centered terrain coordinate frame.
To capture coordinated bilateral locomotion, each terrain label includes ipsilateral and contralateral components defined relative to the limb associated with the target foothold.
Foot-contact events are identified from the onset of Phase~3 (Event~3: heel-contact).
The detected contact timestamps from the left and right feet are merged and sorted to form a chronological sequence $\{t_k\}_{k=1}^{K}$.
The corresponding foothold locations are denoted by $\{\mathbf{P}_k\}_{k=1}^{K}$.
Each interval between two consecutive contact events is defined as $I_k=[t_k,t_{k+1})$,
where $I_k$ starts at contact time $t_k$ and ends immediately before contact time $t_{k+1}$.
The limb that contacts the ground at $t_{k+1}$ is designated as the target limb, and the corresponding target foothold is denoted by $\mathbf{P}_{k+1}$.
Under alternating foot contacts, the opposite limb contacts the ground at $t_k$, and the corresponding foothold is denoted by $\mathbf{P}_k$.
The previous contact of the target limb occurs at $t_{k-1}$, and the corresponding foothold is denoted by $\mathbf{P}_{k-1}$.
As illustrated in Fig.~\ref{fig:terrain_annotation_annotation}, the contralateral component is defined as the signed displacement from the most recent foothold of the opposite limb to the target foothold:
$\Delta\mathbf{P}_{\mathrm{con}}=\mathbf{P}_{k+1}-\mathbf{P}_k
=[x_{\mathrm{con}},y_{\mathrm{con}},z_{\mathrm{con}}]^{T}$.
The ipsilateral component is defined as the signed displacement from the previous foothold of the same limb to the target foothold:
$\Delta\mathbf{P}_{\mathrm{ips}}=\mathbf{P}_{k+1}-\mathbf{P}_{k-1}
=[x_{\mathrm{ips}},y_{\mathrm{ips}},z_{\mathrm{ips}}]^{T}$.
All continuous data frames within interval $I_k$ receive the corresponding terrain constraint label:
$[x_{\mathrm{ips}},y_{\mathrm{ips}},z_{\mathrm{ips}},
x_{\mathrm{con}},y_{\mathrm{con}},z_{\mathrm{con}}]^{T}$.
Components associated with directions without designed constraints are excluded from the label.

%------------------------
%------------------------
%------------------------
\begin{table*}[t]
\centering
\caption{Kinematic characteristics and temporal gait parameters across locomotion scenarios.}
\label{tab:spatial_constraint_kinematics}
\renewcommand{\arraystretch}{0.82}
\setlength{\tabcolsep}{0pt}
\scriptsize
\providecommand{\mstd}[2]{#1{\tiny$\,\pm\,$}#2}
\begin{tabular*}{\textwidth}{@{\extracolsep{\fill}}lcccccccccc@{}}
\toprule
\multirow{3}{*}[-5pt]{Task} & 
\multicolumn{6}{c}{Sagittal Plane Angle ($^\circ$)} & 
\multicolumn{2}{c}{Frontal Plane Angle ($^\circ$)} & 
\multicolumn{2}{c}{Temporal Parameters} \\
\cmidrule(lr){2-7} \cmidrule(lr){8-9} \cmidrule(lr){10-11}
& \multicolumn{2}{c}{Thigh X} & \multicolumn{2}{c}{Shank X} & \multicolumn{2}{c}{Foot Y} 
& \multicolumn{2}{c}{Thigh Y} 
& Gait Cycle & Stance Phase \\
\cmidrule(lr){2-3} \cmidrule(lr){4-5} \cmidrule(lr){6-7} \cmidrule(lr){8-9}
& Left & Right & Left & Right & Left & Right & Left & Right & (s) & (\%) \\
\midrule
$WALK$\_FWD  & \mstd{-9.7}{2.5}  & \mstd{-9.6}{3.2}  & \mstd{10.2}{3.3} & \mstd{11.0}{4.2} & \mstd{-4.6}{3.3}  & \mstd{-6.9}{3.2}  & \mstd{-2.4}{2.4} & \mstd{1.2}{2.7}  & \mstd{1.14}{0.09} & \mstd{51.3}{9.4} \\
$WALK$\_BWD  & \mstd{-8.8}{2.9}  & \mstd{-8.4}{3.4}  & \mstd{15.5}{4.6} & \mstd{13.7}{3.8} & \mstd{-11.9}{5.0} & \mstd{-10.8}{3.0} & \mstd{-0.8}{2.7} & \mstd{2.8}{3.2}  & \mstd{1.13}{0.10} & \mstd{51.5}{7.6} \\
\midrule
$STAIR$\_FWD & \mstd{-24.9}{4.8} & \mstd{-23.1}{5.2} & \mstd{17.6}{4.4} & \mstd{18.6}{4.0} & \mstd{-7.3}{3.2}  & \mstd{-8.2}{3.0}  & \mstd{-2.4}{3.9} & \mstd{1.0}{3.8}  & \mstd{1.32}{0.17} & \mstd{65.2}{8.6} \\
$STAIR$\_BWD & \mstd{-20.1}{5.0} & \mstd{-19.4}{5.1} & \mstd{20.8}{5.6} & \mstd{22.5}{4.6} & \mstd{-13.9}{6.0} & \mstd{-18.1}{3.8} & \mstd{-1.8}{3.0} & \mstd{2.5}{4.8}  & \mstd{1.20}{0.20} & \mstd{53.1}{6.4} \\
\midrule
$X$\_FWD     & \mstd{-11.9}{2.9} & \mstd{-12.6}{3.8} & \mstd{11.9}{4.1} & \mstd{10.2}{5.1} & \mstd{-9.1}{2.7}  & \mstd{-7.5}{2.9}  & \mstd{-2.8}{2.8} & \mstd{6.2}{3.1}  & \mstd{1.36}{0.16} & \mstd{53.3}{7.9} \\
$X$\_BWD     & \mstd{-12.0}{3.4} & \mstd{-12.6}{3.8} & \mstd{11.9}{5.3} & \mstd{10.9}{5.3} & \mstd{-7.0}{3.6}  & \mstd{-9.2}{3.2}  & \mstd{-6.5}{2.5} & \mstd{3.0}{3.6}  & \mstd{1.35}{0.17} & \mstd{55.1}{5.6} \\
\midrule
$Y$\_FWD     & \mstd{-12.3}{3.1} & \mstd{-11.6}{3.5} & \mstd{12.1}{4.6} & \mstd{12.5}{4.3} & \mstd{-10.1}{2.6} & \mstd{-9.5}{3.0}  & \mstd{-1.0}{2.6} & \mstd{3.1}{2.5}  & \mstd{1.30}{0.15} & \mstd{53.2}{9.2} \\
$Y$\_BWD     & \mstd{-11.4}{3.5} & \mstd{-11.2}{3.9} & \mstd{12.9}{4.9} & \mstd{12.9}{4.1} & \mstd{-7.8}{3.7}  & \mstd{-11.8}{2.8} & \mstd{-3.4}{2.6} & \mstd{0.3}{3.0}  & \mstd{1.27}{0.15} & \mstd{53.3}{7.1} \\
\midrule
$Z1$\_FWD    & \mstd{-18.1}{3.6} & \mstd{-18.1}{4.5} & \mstd{14.2}{4.4} & \mstd{13.5}{3.7} & \mstd{-4.9}{2.2}  & \mstd{-7.2}{3.2}  & \mstd{-5.9}{3.5} & \mstd{4.8}{3.6}  & \mstd{1.42}{0.18} & \mstd{53.4}{6.9} \\
$Z1$\_BWD    & \mstd{-16.8}{3.4} & \mstd{-18.8}{4.6} & \mstd{17.7}{5.5} & \mstd{17.6}{4.3} & \mstd{-9.9}{4.5}  & \mstd{-11.7}{3.6} & \mstd{-5.1}{3.7} & \mstd{6.5}{4.2}  & \mstd{1.42}{0.17} & \mstd{53.9}{6.8} \\
$Z2$\_FWD    & \mstd{-26.5}{4.3} & \mstd{-26.6}{3.9} & \mstd{17.1}{4.0} & \mstd{17.7}{4.0} & \mstd{-6.4}{3.5}  & \mstd{-8.6}{2.5}  & \mstd{-1.4}{4.5} & \mstd{0.9}{3.7}  & \mstd{1.56}{0.22} & \mstd{66.9}{7.8} \\
$Z2$\_BWD    & \mstd{-23.0}{5.2} & \mstd{-23.6}{5.4} & \mstd{18.6}{4.0} & \mstd{19.3}{3.8} & \mstd{-9.5}{4.3}  & \mstd{-12.4}{2.9} & \mstd{-1.2}{4.1} & \mstd{0.3}{4.1}  & \mstd{1.60}{0.27} & \mstd{58.0}{7.4} \\
$Z3$\_FWD    & \mstd{-27.0}{4.8} & \mstd{-27.0}{4.8} & \mstd{16.3}{4.1} & \mstd{17.0}{3.8} & \mstd{-6.6}{3.0}  & \mstd{-7.9}{3.6}  & \mstd{-2.0}{4.7} & \mstd{1.1}{3.4}  & \mstd{1.70}{0.27} & \mstd{69.2}{6.3} \\
$Z3$\_BWD    & \mstd{-23.6}{4.4} & \mstd{-24.8}{5.4} & \mstd{17.7}{4.3} & \mstd{18.4}{4.4} & \mstd{-8.9}{4.3}  & \mstd{-10.7}{2.8} & \mstd{-2.6}{4.0} & \mstd{0.3}{3.7}  & \mstd{1.78}{0.30} & \mstd{60.3}{6.5} \\
$Z4$\_FWD    & \mstd{-27.7}{5.3} & \mstd{-29.6}{5.9} & \mstd{16.7}{3.9} & \mstd{17.8}{4.2} & \mstd{-5.8}{3.6}  & \mstd{-7.8}{2.4}  & \mstd{-2.3}{4.8} & \mstd{1.6}{4.2}  & \mstd{1.88}{0.33} & \mstd{69.2}{8.1} \\
$Z4$\_BWD    & \mstd{-25.0}{6.1} & \mstd{-28.6}{7.0} & \mstd{18.1}{6.0} & \mstd{18.8}{5.4} & \mstd{-8.7}{4.0}  & \mstd{-9.1}{3.2}  & \mstd{-1.2}{4.4} & \mstd{1.8}{4.7}  & \mstd{2.04}{0.40} & \mstd{61.7}{7.8} \\
\midrule
$XY1$\_FWD   & \mstd{-12.0}{3.9} & \mstd{-12.5}{4.5} & \mstd{14.8}{6.7} & \mstd{12.9}{5.8} & \mstd{-8.7}{4.0}  & \mstd{-9.9}{4.5}  & \mstd{-2.7}{2.9} & \mstd{7.0}{3.3}  & \mstd{1.33}{0.15} & \mstd{52.3}{6.9} \\
$XY1$\_BWD   & \mstd{-12.0}{4.3} & \mstd{-12.0}{4.7} & \mstd{11.1}{4.3} & \mstd{12.1}{4.1} & \mstd{-6.5}{3.4}  & \mstd{-10.1}{3.0} & \mstd{-5.7}{2.8} & \mstd{3.5}{3.8}  & \mstd{1.31}{0.14} & \mstd{54.6}{6.4} \\
$XY2$\_FWD   & \mstd{-11.5}{3.5} & \mstd{-12.7}{4.0} & \mstd{14.3}{6.9} & \mstd{12.2}{4.7} & \mstd{-9.3}{4.1}  & \mstd{-9.2}{4.4}  & \mstd{-2.7}{2.7} & \mstd{7.0}{3.0}  & \mstd{1.29}{0.14} & \mstd{51.9}{8.7} \\
$XY2$\_BWD   & \mstd{-11.8}{4.0} & \mstd{-12.2}{4.3} & \mstd{11.2}{4.5} & \mstd{11.4}{4.9} & \mstd{-6.7}{3.6}  & \mstd{-9.5}{3.4}  & \mstd{-5.8}{2.5} & \mstd{3.5}{3.4}  & \mstd{1.29}{0.15} & \mstd{52.6}{7.0} \\
$XY3$\_FWD   & \mstd{-11.5}{3.6} & \mstd{-12.5}{4.3} & \mstd{14.9}{6.8} & \mstd{12.9}{5.6} & \mstd{-9.0}{4.8}  & \mstd{-9.7}{4.5}  & \mstd{-2.5}{2.9} & \mstd{7.0}{3.6}  & \mstd{1.29}{0.15} & \mstd{52.2}{7.3} \\
$XY3$\_BWD   & \mstd{-12.0}{4.0} & \mstd{-12.4}{4.7} & \mstd{11.9}{4.3} & \mstd{11.9}{4.2} & \mstd{-6.5}{3.5}  & \mstd{-9.2}{3.1}  & \mstd{-5.9}{2.9} & \mstd{3.6}{4.0}  & \mstd{1.28}{0.14} & \mstd{54.1}{5.6} \\
$XY4$\_FWD   & \mstd{-12.0}{3.8} & \mstd{-12.6}{4.3} & \mstd{15.3}{6.8} & \mstd{12.8}{5.9} & \mstd{-8.9}{4.4}  & \mstd{-9.4}{4.8}  & \mstd{-2.1}{2.9} & \mstd{6.8}{3.4}  & \mstd{1.28}{0.12} & \mstd{51.1}{7.7} \\
$XY4$\_BWD   & \mstd{-12.9}{4.4} & \mstd{-12.2}{4.3} & \mstd{11.6}{4.4} & \mstd{12.0}{4.5} & \mstd{-6.2}{3.8}  & \mstd{-9.7}{3.1}  & \mstd{-5.0}{2.9} & \mstd{3.3}{3.7}  & \mstd{1.29}{0.14} & \mstd{53.5}{7.0} \\
$XY5$\_FWD   & \mstd{-11.8}{3.3} & \mstd{-12.4}{4.2} & \mstd{15.1}{7.3} & \mstd{13.0}{6.0} & \mstd{-8.9}{4.4}  & \mstd{-9.5}{5.0}  & \mstd{-2.9}{2.8} & \mstd{7.4}{3.5}  & \mstd{1.29}{0.14} & \mstd{50.9}{9.8} \\
$XY5$\_BWD   & \mstd{-12.0}{3.4} & \mstd{-12.0}{4.6} & \mstd{11.4}{4.8} & \mstd{12.2}{4.0} & \mstd{-6.4}{3.7}  & \mstd{-9.1}{3.8}  & \mstd{-6.0}{2.6} & \mstd{3.9}{4.2}  & \mstd{1.28}{0.12} & \mstd{52.5}{7.5} \\
$XY6$\_FWD   & \mstd{-12.2}{3.4} & \mstd{-12.3}{3.9} & \mstd{15.1}{6.9} & \mstd{13.2}{5.4} & \mstd{-8.4}{3.9}  & \mstd{-9.6}{4.6}  & \mstd{-3.0}{2.9} & \mstd{7.3}{3.4}  & \mstd{1.31}{0.15} & \mstd{51.3}{9.5} \\
$XY6$\_BWD   & \mstd{-13.0}{3.1} & \mstd{-12.4}{4.7} & \mstd{11.7}{4.2} & \mstd{12.5}{3.9} & \mstd{-6.0}{4.3}  & \mstd{-8.8}{3.6}  & \mstd{-5.7}{2.9} & \mstd{3.9}{4.1}  & \mstd{1.30}{0.16} & \mstd{51.5}{8.6} \\
\midrule
$XYZ1$\_FWD  & \mstd{-13.2}{3.6} & \mstd{-25.4}{5.2} & \mstd{13.7}{5.2} & \mstd{14.9}{5.3} & \mstd{-10.5}{3.6} & \mstd{-7.5}{3.9}  & \mstd{-3.9}{2.4} & \mstd{7.3}{4.0}  & \mstd{1.59}{0.22} & \mstd{59.3}{5.6} \\
$XYZ1$\_BWD  & \mstd{-19.0}{4.6} & \mstd{-20.1}{5.6} & \mstd{19.7}{4.8} & \mstd{11.0}{5.0} & \mstd{-6.7}{3.1}  & \mstd{-10.6}{4.7} & \mstd{-8.0}{3.2} & \mstd{4.5}{4.0}  & \mstd{1.64}{0.20} & \mstd{58.1}{6.6} \\
$XYZ2$\_FWD  & \mstd{-25.9}{5.4} & \mstd{-27.6}{5.8} & \mstd{14.9}{5.0} & \mstd{17.2}{4.8} & \mstd{-5.9}{2.8}  & \mstd{-6.7}{2.7}  & \mstd{-6.5}{4.7} & \mstd{7.4}{3.9}  & \mstd{1.86}{0.28} & \mstd{66.9}{7.5} \\
$XYZ2$\_BWD  & \mstd{-25.3}{6.1} & \mstd{-24.2}{6.5} & \mstd{17.5}{5.4} & \mstd{18.5}{5.6} & \mstd{-6.7}{3.8}  & \mstd{-9.3}{2.5}  & \mstd{-7.5}{4.3} & \mstd{6.3}{3.8}  & \mstd{2.09}{0.37} & \mstd{62.7}{5.4} \\
$XYZ3$\_FWD  & \mstd{-21.7}{4.6} & \mstd{-21.2}{4.9} & \mstd{13.4}{5.0} & \mstd{19.5}{5.1} & \mstd{-7.8}{3.9}  & \mstd{-11.4}{3.0} & \mstd{-5.1}{3.9} & \mstd{5.5}{3.4}  & \mstd{1.72}{0.23} & \mstd{62.2}{6.4} \\
$XYZ3$\_BWD  & \mstd{-24.8}{5.7} & \mstd{-18.8}{5.0} & \mstd{15.1}{4.5} & \mstd{14.6}{4.5} & \mstd{-4.4}{2.8}  & \mstd{-7.1}{2.7}  & \mstd{-7.3}{4.4} & \mstd{4.8}{3.4}  & \mstd{1.80}{0.24} & \mstd{59.7}{5.6} \\
\bottomrule
\end{tabular*}
\end{table*}
%------------------------
%------------------------
%------------------------

%------------------------
%------------------------
%------------------------
%------------------------

\begin{figure}[t]
\centering
\includegraphics[width=1\linewidth]{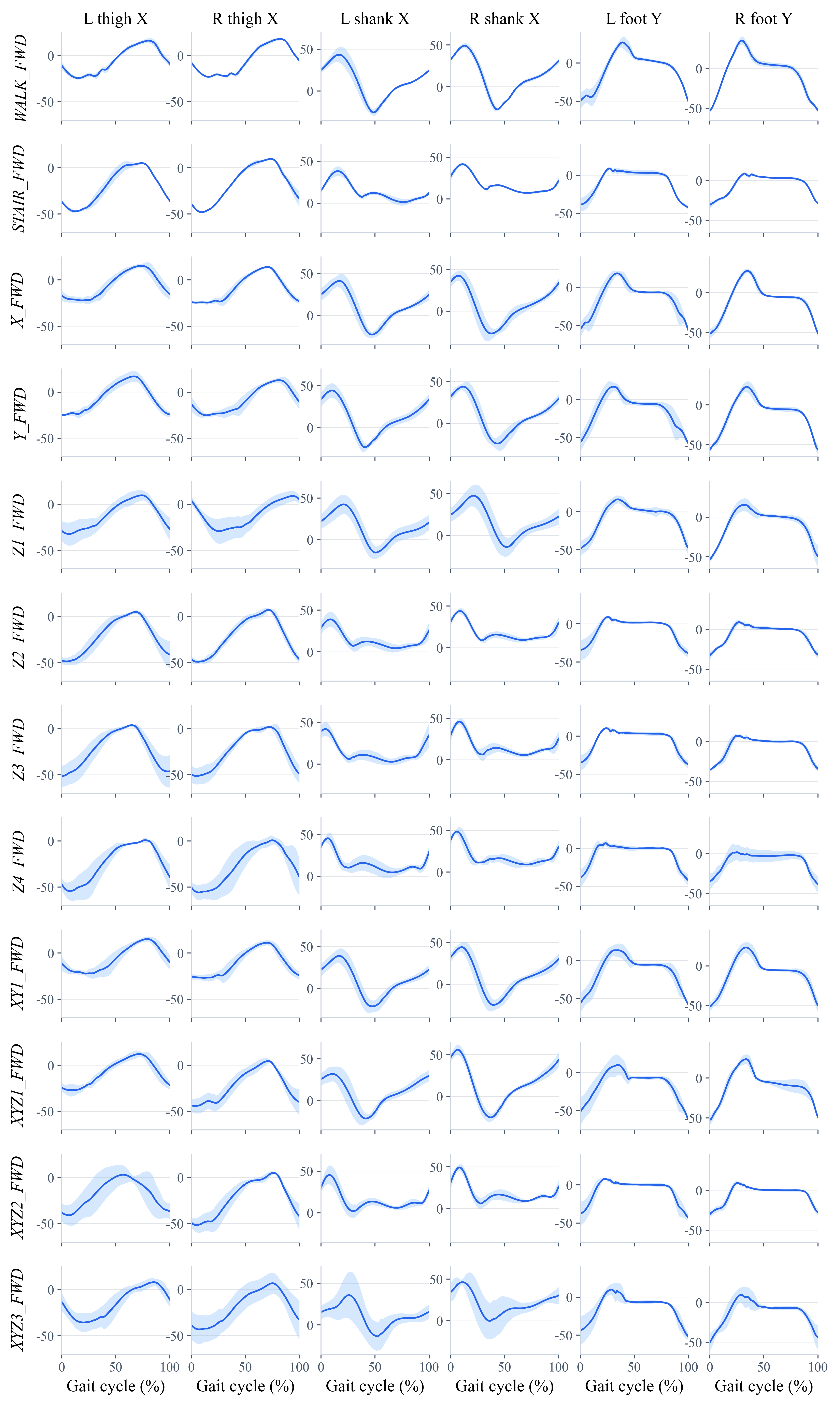}
\caption{Representative lower-limb kinematic trajectories under diverse terrain configurations (e.g., $WALK$, $STAIR$, $X$, $Y$, $Z1$, $Z2$, $Z3$, $Z4$, $XY1$, $XYZ1$, $XYZ2$, $XYZ3$).}
\label{fig:kinematic_patterns}
\end{figure}

\subsection{Data Analysis}

Lower-limb orientation angles and temporal gait parameters are analyzed across locomotion scenarios to examine how different environmental spatial constraints affect human locomotion.
 The analysis is based on data collected from 48 participants. 
Results for each locomotion scenario and traversal direction are summarized in TABLE~\ref{tab:spatial_constraint_kinematics}. 
Values are reported as mean $\pm$ standard deviation across trials within each condition.
The unconstrained $WALK$ condition exhibited the shortest gait cycles and balanced bilateral kinematics.
By contrast, repeated 15 cm steps in $STAIR$ produced more negative sagittal thigh angles, elevated shank angles, longer gait cycles, and higher stance phase ratios.
The accumulated vertical conditions $Z2$--$Z4$ produced progressively greater sagittal thigh flexion as step height and variation range increased.
The progressive increases in gait cycle duration and stance phase ratio from $Z2$ to $Z4$ indicate greater ground support and terrain negotiation demands with accumulated height transitions.
Compared with $WALK$\_FWD, the non-accumulated condition $Z1$ prolonged forward gait cycle duration by approximately $25\%$.
In $Z1$, stance phase ratios changed minimally and thigh flexion remained milder than in $Z2$--$Z4$.
Vertical variation and spatial accumulation induced distinct locomotor adaptations.
Horizontal constraints $X$ and $Y$ prolonged forward cycle duration by $14\%$ to $19\%$ relative to $WALK$, while stance phase ratios changed minimally.
The lateral constraint $X$ increased bilateral asymmetry in frontal-plane thigh angles.
Combined horizontal conditions $XY1$--$XY6$ produced similar temporal increases and additional bilateral orientation differences.
Three-axis conditions produced the largest gait deviations across all scenarios.
Forward cycle duration increased by $39\%$ in $XYZ1$, $63\%$ in $XYZ2$, and $51\%$ in $XYZ3$ relative to $WALK$.
The $XYZ1$ condition triggered the strongest bilateral asymmetry in thigh angles.
The accumulated condition $XYZ2$ produced the deepest sagittal thigh flexion and the highest stance phase ratio, whereas $XYZ3$ exhibited an intermediate pattern.
Differences across single-axis and multi-axis conditions show that terrain constraints alter gait timing, lower-limb orientation, and bilateral coordination beyond level walking and uniform stairs.

To further characterize locomotion adaptations across terrain conditions, sagittal plane orientation trajectories from a representative participant are presented in Fig.~\ref{fig:kinematic_patterns}.
The bilateral thigh, shank, and foot trajectories were obtained during forward trials and normalized to 0--100\% of the gait cycle.
Shaded bands indicate the standard deviation across gait cycles within each trial.
Relative to $WALK$, the horizontal constraint scenarios ($X$, $Y$, and $XY1$) exhibited changes in thigh and shank angle amplitudes and the timing of waveform extrema.
Under the non-accumulated vertical condition $Z1$, thigh and shank trajectories exhibited amplitude changes and broader standard deviation bands over portions of the gait cycle relative to $WALK$.
The combined condition $XYZ1$ exhibited pronounced bilateral differences in thigh angle profiles and shank angle trough depths.
Negative shank angle troughs and local foot angle peaks were evident under $Z1$ and $XYZ1$.
Relative to $STAIR$, the accumulated vertical conditions ($Z2$ to $Z4$ and $XYZ2$) exhibited changes in thigh angle peak shape and shank angle fluctuations near the middle of the gait cycle.
Broader standard deviation bands were particularly evident in the thigh trajectories under $Z4$ and $XYZ2$.
Bilateral differences in waveform timing were also evident under $XYZ2$.
The hybrid condition $XYZ3$ combined horizontal constraints with accumulated and non-accumulated height variations.
Under $XYZ3$, bilateral differences were evident in thigh angle profiles and shank angle trough depths.
Broad standard deviation bands in the thigh and shank trajectories indicated substantial variability across gait cycles within the trial.
Relative to the $WALK$ and $STAIR$, the representative trajectories under individual and combined terrain constraints showed changes in waveform shape, bilateral alignment, and cycle-to-cycle variability.

%----------------------------
%----------------------------
%----------------------------
%----------------------------

\section{Benchmark and Evaluation}
\label{sec:benchmark}
In this section, we describe the 
 benchmark tasks, data splits, baseline models, training strategies, and evaluation metrics.
The performance of representative  models is evaluated
and analyzed under subject-level, scenario-level, and joint settings.

\subsection{Benchmark Setup}

\subsubsection{Benchmark tasks}
We define three benchmark tasks, including orientation angle prediction, gait phase prediction, and terrain constraint prediction.
The first two tasks are commonly studied in human locomotion analysis.
The third task is introduced to investigate terrain inference from human locomotion.
All three tasks use historical IMU sequences with 42 channels recorded by seven IMUs.
Each IMU contributes six channels, comprising angular velocities, accelerations, and orientation angles along the local X and Y axes.
All angles are defined using the local sensor coordinate systems described in Subsection~\ref{sec:Sensor_Setup_imu}.
Orientation angle prediction is formulated as a regression task to predict future lower-limb segment orientations.
The prediction targets comprise eight angles, with four for each lower limb.
The thigh and shank X-axis angles and the foot Y-axis angle describe sagittal-plane adaptations to forward and vertical terrain constraints.
The thigh Y-axis angle describes frontal-plane adjustments to lateral terrain constraints.
Gait phase prediction is formulated as a frame-level classification task.
A phase label is predicted for each lower limb at each future time step.
The labels follow the four-class scheme defined in Subsection~\ref{sec:Gait_Phase_Annotation}.
Terrain constraint prediction is formulated as a regression task
to predict three-dimensional terrain constraints for the
ipsilateral and contralateral lower limbs.
The six prediction targets are defined in Subsection~\ref{sec:Terrain_Constraint_Annotation} as $(x_{ips},y_{ips},z_{ips})$ for the ipsilateral limb and $(x_{con},y_{con},z_{con})$ for the contralateral limb.

\subsubsection{Data splits}
Four evaluation protocols assess model generalization across the three benchmark tasks.
The protocols cover unseen subjects, unseen terrain scenarios, and their joint setting: a subject split, subject-level five-fold cross-validation, a scenario generalization split, and a joint subject-scenario split.

\textbf{Setting 1 (S1: Subject Split).}
Subjects are divided into disjoint training, validation, and testing sets to prevent subject-specific information leakage.
The training set includes 34 subjects ($\text{sub\_001}$--$\text{sub\_034}$; 24 males and 10 females), the validation set includes 7 subjects ($\text{sub\_035}$--$\text{sub\_041}$; 2 males and 5 females), and the testing set includes 7 subjects ($\text{sub\_042}$--$\text{sub\_048}$; all female).

\textbf{Setting 2 (S2: Subject-Level Five-Fold Cross-Validation).}
Subjects are randomly divided into five folds.
Each round assigns one fold to testing, the next fold in cyclic order to validation, and the remaining three folds to training.
Each fold serves as the test fold once, producing five evaluation rounds denoted as S2-1 to S2-5.

\textbf{Setting 3 (S3: Scenario Generalization Split).}
Unlike subject-level splitting, scenario-level splitting separates training and testing data according to locomotion scenarios.
All subjects are included, with recordings from distinct scenarios assigned to the training and testing sets.
For each subject, 10\% of the training trials are randomly selected for validation.

Five scenario generalization cases are considered.
In S3-1, the training set contains basic locomotion and single-axis constraint scenarios ($WALK$, $STAIR$, $X$, $Y$, and $Z1$--$Z4$).
The testing set includes two-axis and three-axis constraint scenarios ($XY1$--$XY6$ and $XYZ1$--$XYZ3$).
In S3-2, the training set includes basic locomotion, single-axis constraints, and selected two-axis constraints.
The training scenarios are $WALK$, $STAIR$, $X$, $Y$, $Z1$--$Z4$, and $XY1$--$XY3$.
The testing set contains the remaining two-axis scenarios ($XY4$--$XY6$) and all three-axis scenarios ($XYZ1$--$XYZ3$).
In S3-3, the training set follows the same scenario configuration as S3-2, whereas the testing set contains only the remaining unseen two-axis scenarios ($XY4$--$XY6$).
In S3-4, the training set includes all training scenarios from
S3-1 and all two-axis constraint scenarios ($XY1$--$XY6$).
The testing set contains only three-axis constraint scenarios
($XYZ1$--$XYZ3$).
In S3-5, training and validation are restricted to the basic locomotion scenarios $WALK$ and $STAIR$.
The testing set contains unseen two-axis and three-axis constraint scenarios ($XY1$--$XY6$ and $XYZ1$--$XYZ3$).

\textbf{Setting 4 (S4: Subject-Scenario Generalization Split).}
S4 evaluates the ability of different methods to generalize
to unseen subjects and unseen terrain scenarios simultaneously.
The subject partition follows S1, with 34 subjects for training,
7 for validation, and 7 for testing.
Training and validation include basic locomotion and all single-axis and two-axis constraint scenarios.
The scenarios are $WALK$, $STAIR$, $X$, $Y$, $Z1$--$Z4$, and $XY1$--$XY6$.
Testing uses recordings from the held-out subjects in the three-axis constraint scenarios $XYZ1$--$XYZ3$.

\subsubsection{Baseline methods}

Representative models are selected as baselines
to evaluate performance on the three benchmark tasks.
Persistence~\cite{hyndman2006another} is included as a
non-learning reference.
For orientation angle prediction, the latest observed orientation angles are repeated throughout the prediction horizon.
For gait phase prediction, the latest ground-truth phase label
is assumed to be available and is held constant throughout
the prediction horizon.
Long short-term memory (LSTM)~\cite{hochreiter1997long}
and temporal convolutional network (TCN)~\cite{lea2017temporal}
represent recurrent and convolutional approaches to sequence modeling.
LSTM models temporal dependencies through memory cells controlled by input, forget, and output gates, while TCN uses temporal convolutions to extract sequential features.
Transformer~\cite{vaswani2017attention} and
PatchTST~\cite{nie2023time} provide attention-based baselines.
Transformer models dependencies across time steps through
self-attention, while PatchTST groups consecutive time steps
into patches for temporal representation learning.
TimesNet~\cite{wu2023timesnet} represents temporal variations
within and across periods through two-dimensional transformations of time series.
Mamba~\cite{gu2024mamba} uses selective state-space modeling
to capture temporal dependencies.
TimeMixer~\cite{wang2024timemixer} combines decomposed temporal
patterns across multiple scales.
GPT4TS~\cite{zhou2023one} adapts a pretrained language model
for time-series analysis.

\subsubsection{Training strategies}

All baseline methods are evaluated using the same data splits.
Learning-based models are trained under consistent conditions
to support a fair comparison.
Each learning-based model receives a 200-frame, 42-channel
IMU sequence, covering 2 s at a sampling rate of 100 Hz.
The prediction horizon is 30 frames, corresponding to 300 ms.
This horizon is consistent with short-term prediction settings
used in wearable locomotion prediction and lower-limb robotic
assistance~\cite{lin2025leveraging}.

The learning-based models are jointly trained for orientation angle prediction and gait phase classification using a multi-task learning strategy~\cite{luvizon2021multitask}.
The training objective is defined as
\begin{equation}
\begin{aligned}
\mathcal{L}_{\mathrm{motion}}
=
&\frac{1}{NTD_a}
\sum_{i=1}^{N}
\sum_{t=1}^{T}
\sum_{d=1}^{D_a}
\left(
\hat{y}^{a}_{i,t,d}-y^{a}_{i,t,d}
\right)^2 \\
&+
\lambda_g
\left[
-\frac{1}{NT}
\sum_{i=1}^{N}
\sum_{t=1}^{T}
\sum_{c=1}^{C}
y^{g}_{i,t,c}
\log\left(\hat{y}^{g}_{i,t,c}\right)
\right].
\end{aligned}
\end{equation}
where $N$ denotes the batch size, $T$ denotes the prediction horizon, $D_a$ denotes the number of predicted orientation angle dimensions, and $C$ denotes the number of gait phase classes.
The variables $\hat{y}^{a}_{i,t,d}$ and $y^{a}_{i,t,d}$ denote the predicted and ground-truth orientation angles for sample $i$, prediction step $t$, and angle dimension $d$, respectively.
The variables $\hat{y}^{g}_{i,t,c}$ and $y^{g}_{i,t,c}$ denote the predicted probability and ground-truth indicator for gait phase class $c$, respectively.
The coefficient $\lambda_g$ weights the gait phase classification loss and is set to $0.2$.

For terrain constraint prediction, the models estimate six components associated with the ipsilateral and contralateral footholds.
The valid components vary across locomotion scenarios because each scenario imposes constraints along a different set of spatial directions.
A binary terrain mask identifies the valid components for each sample and prediction step.
Let $D_c=6$ denote the total number of terrain constraint components.
For component $d$, the masked mean squared error is defined as
\begin{equation}
\begin{aligned}
\mathcal{L}_{d}
&=\!\!
\frac{\!
\displaystyle
\sum_{i=1}^{N}\!\sum_{t=1}^{T}
\!m_{i,t,d}
\left(
\hat{y}^{c}_{i,t,d}\!-\!y^{c}_{i,t,d}
\right)^2
}{
\displaystyle
n_d
},~\!
n_d\!=\!\!\!
\sum_{i=1}^{N}\!\sum_{t=1}^{T}\!m_{i,t,d}.
\end{aligned}
\end{equation}
The terrain regression loss is defined as
\begin{equation}
\mathcal{L}_{\mathrm{terrain}}
=
\frac{
\sum_{d=1}^{D_c}
\mathbb{I}(n_d>0)\,w_d\mathcal{L}_{d}
}{
\sum_{d=1}^{D_c}
\mathbb{I}(n_d>0)\,w_d
},
\end{equation}
where $\hat{y}^{c}_{i,t,d}$ and $y^{c}_{i,t,d}$ denote the predicted and ground-truth values of terrain constraint component $d$ for sample $i$ at prediction step $t$, respectively.
The mask $m_{i,t,d}$ equals 1 when component $d$ is valid for sample $i$ at prediction step $t$ and 0 otherwise.
The quantity $n_d$ denotes the number of valid targets for component $d$ in the batch, and $\mathbb{I}(\cdot)$ denotes the indicator function.
The coefficient $w_d$ specifies the loss weight for component $d$.
The vertical components have fewer valid annotations than the horizontal components and therefore receive larger weights.
The weights for $z_{\mathrm{ips}}$ and $z_{\mathrm{con}}$ are set to $3.0$.
The weights for $x_{\mathrm{ips}}$, $y_{\mathrm{ips}}$, $x_{\mathrm{con}}$, and $y_{\mathrm{con}}$ are set to $1.0$.

All learning-based models are trained using AdamW with a learning rate of $1\times10^{-3}$ and a weight decay of $1\times10^{-4}$.
Gradient clipping with a maximum norm of 1.0 is applied to improve training stability.
For each learning-based model, the checkpoint with the lowest validation loss is selected for final evaluation.
%--------------------------------------
%--------------------------------------
%--------------------------------------
%--------------------------------------
\begin{table*}[t]
\centering
\caption{Performance of different models for orientation angle prediction and gait phase prediction under designed data split settings.}
\label{tab:generalization_results}
\renewcommand{\arraystretch}{0.85}
\setlength{\tabcolsep}{0pt}
\scriptsize
\providecommand{\mstd}[2]{#1{\tiny$\,\pm\,$}#2}
\begin{tabular*}{\textwidth}{@{\extracolsep{\fill}}llccccccc@{}}
\toprule
\multirow{2}{*}[-3pt]{Model} &
\multirow{2}{*}[-3pt]{Setting} &
\multicolumn{3}{c}{Angle Prediction} &
\multicolumn{4}{c}{Gait Classification} \\
\cmidrule(lr){3-5} \cmidrule(lr){6-9}
& & MAE ($^\circ$) & RMSE ($^\circ$) &
$R^2$ & Accuracy & Precision &
Recall & F1-score \\
\midrule

\multirow{5}{*}{GPT4TS}
& S1   & \mstd{5.19}{0.55} & \mstd{6.74}{0.71} & \mstd{0.24}{0.17}  & \mstd{0.915}{0.012} & \mstd{0.860}{0.017} & \mstd{0.864}{0.017} & \mstd{0.848}{0.018} \\
& S2   & \mstd{4.17}{0.26} & \mstd{5.39}{0.33} & \mstd{0.66}{0.04}  & \mstd{0.926}{0.004} & \mstd{0.879}{0.005} & \mstd{0.881}{0.006} & \mstd{0.867}{0.006} \\
& S3-1 & \mstd{4.15}{0.49} & \mstd{5.36}{0.62} & \mstd{0.71}{0.10}  & \mstd{0.923}{0.013} & \mstd{0.875}{0.017} & \mstd{0.876}{0.017} & \mstd{0.862}{0.019} \\
& S3-5 & \mstd{6.36}{0.74} & \mstd{8.18}{0.94} & \mstd{0.45}{0.22}  & \mstd{0.880}{0.022} & \mstd{0.815}{0.026} & \mstd{0.814}{0.027} & \mstd{0.794}{0.029} \\
& S4   & \mstd{5.99}{0.45} & \mstd{7.74}{0.64} & \mstd{0.39}{0.08}  & \mstd{0.900}{0.018} & \mstd{0.841}{0.024} & \mstd{0.845}{0.024} & \mstd{0.827}{0.026} \\
\midrule

\multirow{5}{*}{LSTM}
& S1   & \mstd{4.85}{0.39} & \mstd{6.62}{0.57} & \mstd{0.55}{0.25}  & \mstd{0.877}{0.020} & \mstd{0.820}{0.024} & \mstd{0.816}{0.027} & \mstd{0.797}{0.028} \\
& S2   & \mstd{3.90}{0.19} & \mstd{5.29}{0.24} & \mstd{0.81}{0.02}  & \mstd{0.903}{0.003} & \mstd{0.850}{0.004} & \mstd{0.852}{0.004} & \mstd{0.833}{0.004} \\
& S3-1 & \mstd{4.64}{0.45} & \mstd{6.21}{0.60} & \mstd{0.74}{0.18}  & \mstd{0.892}{0.014} & \mstd{0.836}{0.017} & \mstd{0.839}{0.018} & \mstd{0.818}{0.019} \\
& S3-5 & \mstd{6.78}{0.65} & \mstd{8.95}{0.84} & \mstd{0.43}{0.27}  & \mstd{0.857}{0.019} & \mstd{0.792}{0.021} & \mstd{0.793}{0.022} & \mstd{0.768}{0.024} \\
& S4   & \mstd{6.22}{0.28} & \mstd{8.31}{0.33} & \mstd{0.33}{0.24}  & \mstd{0.832}{0.027} & \mstd{0.771}{0.029} & \mstd{0.767}{0.031} & \mstd{0.743}{0.032} \\
\midrule

\multirow{5}{*}{Mamba}
& S1   & \mstd{5.04}{0.24} & \mstd{6.82}{0.31} & \mstd{0.40}{0.28}  & \mstd{0.851}{0.020} & \mstd{0.785}{0.018} & \mstd{0.776}{0.020} & \mstd{0.756}{0.021} \\
& S2   & \mstd{3.94}{0.21} & \mstd{5.32}{0.27} & \mstd{0.72}{0.07}  & \mstd{0.889}{0.004} & \mstd{0.831}{0.005} & \mstd{0.832}{0.006} & \mstd{0.812}{0.006} \\
& S3-1 & \mstd{4.28}{0.44} & \mstd{5.72}{0.59} & \mstd{0.75}{0.14}  & \mstd{0.887}{0.020} & \mstd{0.829}{0.023} & \mstd{0.829}{0.025} & \mstd{0.809}{0.027} \\
& S3-5 & \mstd{6.11}{0.64} & \mstd{8.10}{0.84} & \mstd{0.61}{0.18}  & \mstd{0.850}{0.020} & \mstd{0.781}{0.023} & \mstd{0.780}{0.025} & \mstd{0.755}{0.025} \\
& S4   & \mstd{5.92}{0.56} & \mstd{7.96}{0.77} & \mstd{0.12}{0.61}  & \mstd{0.822}{0.039} & \mstd{0.763}{0.040} & \mstd{0.758}{0.042} & \mstd{0.734}{0.045} \\
\midrule

\multirow{5}{*}{PatchTST}
& S1   & \mstd{4.44}{0.28} & \mstd{5.84}{0.34} & \mstd{0.32}{0.12}  & \mstd{0.879}{0.035} & \mstd{0.823}{0.037} & \mstd{0.821}{0.038} & \mstd{0.805}{0.040} \\
& S2   & \mstd{4.08}{0.66} & \mstd{5.36}{0.82} & \mstd{0.56}{0.21}  & \mstd{0.898}{0.014} & \mstd{0.843}{0.018} & \mstd{0.846}{0.017} & \mstd{0.829}{0.019} \\
& S3-1 & \mstd{3.78}{0.58} & \mstd{4.98}{0.76} & \mstd{0.70}{0.17}  & \mstd{0.907}{0.024} & \mstd{0.854}{0.027} & \mstd{0.853}{0.027} & \mstd{0.837}{0.029} \\
& S3-5 & \mstd{11.65}{0.72} & \mstd{15.32}{1.02} & \mstd{-0.68}{0.56} & \mstd{0.629}{0.032} & \mstd{0.534}{0.036} & \mstd{0.622}{0.030} & \mstd{0.552}{0.034} \\
& S4   & \mstd{6.75}{0.49} & \mstd{8.64}{0.57} & \mstd{-0.24}{0.34} & \mstd{0.819}{0.040} & \mstd{0.763}{0.040} & \mstd{0.760}{0.039} & \mstd{0.736}{0.043} \\
\midrule

\multirow{5}{*}{TCN}
& S1   & \mstd{5.28}{0.31} & \mstd{7.21}{0.41} & \mstd{0.62}{0.11}  & \mstd{0.842}{0.023} & \mstd{0.780}{0.022} & \mstd{0.773}{0.026} & \mstd{0.750}{0.025} \\
& S2   & \mstd{4.26}{0.15} & \mstd{5.83}{0.20} & \mstd{0.76}{0.10}  & \mstd{0.885}{0.004} & \mstd{0.823}{0.005} & \mstd{0.824}{0.005} & \mstd{0.803}{0.006} \\
& S3-1 & \mstd{4.63}{0.44} & \mstd{6.30}{0.57} & \mstd{0.79}{0.06}  & \mstd{0.879}{0.015} & \mstd{0.816}{0.019} & \mstd{0.817}{0.021} & \mstd{0.795}{0.022} \\
& S3-5 & \mstd{6.38}{0.65} & \mstd{8.47}{0.84} & \mstd{0.56}{0.31}  & \mstd{0.844}{0.019} & \mstd{0.769}{0.021} & \mstd{0.768}{0.022} & \mstd{0.741}{0.024} \\
& S4   & \mstd{6.13}{0.33} & \mstd{8.33}{0.43} & \mstd{0.52}{0.21}  & \mstd{0.823}{0.040} & \mstd{0.757}{0.040} & \mstd{0.745}{0.047} & \mstd{0.723}{0.048} \\
\midrule

\multirow{5}{*}{TimeMixer}
& S1   & \mstd{5.28}{0.33} & \mstd{7.00}{0.45} & \mstd{0.30}{0.17}  & \mstd{0.899}{0.013} & \mstd{0.838}{0.016} & \mstd{0.845}{0.015} & \mstd{0.826}{0.017} \\
& S2   & \mstd{4.43}{0.07} & \mstd{5.87}{0.08} & \mstd{0.71}{0.03}  & \mstd{0.912}{0.005} & \mstd{0.859}{0.006} & \mstd{0.863}{0.006} & \mstd{0.846}{0.007} \\
& S3-1 & \mstd{5.00}{0.48} & \mstd{6.56}{0.63} & \mstd{0.65}{0.15}  & \mstd{0.905}{0.014} & \mstd{0.849}{0.018} & \mstd{0.854}{0.018} & \mstd{0.835}{0.020} \\
& S3-5 & \mstd{7.08}{0.80} & \mstd{9.25}{1.04} & \mstd{0.38}{0.24}  & \mstd{0.846}{0.023} & \mstd{0.776}{0.025} & \mstd{0.774}{0.028} & \mstd{0.750}{0.029} \\
& S4   & \mstd{6.47}{0.46} & \mstd{8.52}{0.59} & \mstd{0.26}{0.24}  & \mstd{0.873}{0.018} & \mstd{0.809}{0.022} & \mstd{0.812}{0.023} & \mstd{0.790}{0.024} \\
\midrule

\multirow{5}{*}{TimesNet}
& S1   & \mstd{2.80}{0.17} & \mstd{3.96}{0.23} & \mstd{0.73}{0.15}  & \mstd{0.922}{0.012} & \mstd{0.869}{0.019} & \mstd{0.872}{0.018} & \mstd{0.859}{0.019} \\
& S2   & \mstd{2.49}{0.09} & \mstd{3.52}{0.11} & \mstd{0.91}{0.01}  & \mstd{0.927}{0.002} & \mstd{0.880}{0.004} & \mstd{0.883}{0.004} & \mstd{0.869}{0.004} \\
& S3-1 & \mstd{2.70}{0.26} & \mstd{3.78}{0.36} & \mstd{0.88}{0.09}  & \mstd{0.922}{0.012} & \mstd{0.871}{0.016} & \mstd{0.876}{0.016} & \mstd{0.861}{0.017} \\
& S3-5 & \mstd{4.47}{0.42} & \mstd{6.05}{0.58} & \mstd{0.70}{0.17}  & \mstd{0.885}{0.019} & \mstd{0.822}{0.020} & \mstd{0.820}{0.025} & \mstd{0.802}{0.025} \\
& S4   & \mstd{3.41}{0.22} & \mstd{4.76}{0.29} & \mstd{0.75}{0.11}  & \mstd{0.901}{0.023} & \mstd{0.843}{0.028} & \mstd{0.845}{0.028} & \mstd{0.829}{0.030} \\
\midrule

\multirow{5}{*}{Transformer}
& S1   & \mstd{2.71}{0.17} & \mstd{3.78}{0.24} & \mstd{0.72}{0.17}  & \mstd{0.906}{0.015} & \mstd{0.853}{0.019} & \mstd{0.853}{0.018} & \mstd{0.838}{0.020} \\
& S2   & \mstd{2.19}{0.07} & \mstd{3.14}{0.11} & \mstd{0.91}{0.02}  & \mstd{0.923}{0.003} & \mstd{0.874}{0.005} & \mstd{0.876}{0.005} & \mstd{0.862}{0.005} \\
& S3-1 & \mstd{2.39}{0.23} & \mstd{3.41}{0.33} & \mstd{0.92}{0.03}  & \mstd{0.923}{0.013} & \mstd{0.872}{0.017} & \mstd{0.875}{0.017} & \mstd{0.860}{0.018} \\
& S3-5 & \mstd{3.56}{0.36} & \mstd{4.96}{0.49} & \mstd{0.88}{0.03}  & \mstd{0.902}{0.016} & \mstd{0.844}{0.019} & \mstd{0.846}{0.020} & \mstd{0.828}{0.021} \\
& S4   & \mstd{3.19}{0.24} & \mstd{4.45}{0.33} & \mstd{0.69}{0.28}  & \mstd{0.900}{0.022} & \mstd{0.840}{0.027} & \mstd{0.838}{0.027} & \mstd{0.824}{0.029} \\
\midrule

\multirow{5}{*}{Persistence}
& S1   & \mstd{6.97}{0.35} & \mstd{10.78}{0.51} & \mstd{0.56}{0.06}  & \mstd{0.834}{0.008} & \mstd{0.749}{0.012} & \mstd{0.832}{0.008} & \mstd{0.769}{0.011} \\
& S2   & \mstd{8.28}{0.32} & \mstd{12.59}{0.47} & \mstd{0.38}{0.04}  & \mstd{0.801}{0.008} & \mstd{0.707}{0.012} & \mstd{0.800}{0.008} & \mstd{0.729}{0.011} \\
& S3-1 & \mstd{8.11}{0.91} & \mstd{12.50}{1.36} & \mstd{0.42}{0.12}  & \mstd{0.811}{0.023} & \mstd{0.716}{0.034} & \mstd{0.810}{0.022} & \mstd{0.738}{0.031} \\
& S3-5 & \mstd{8.11}{0.91} & \mstd{12.50}{1.36} & \mstd{0.42}{0.12}  & \mstd{0.811}{0.023} & \mstd{0.716}{0.034} & \mstd{0.810}{0.022} & \mstd{0.738}{0.031} \\
& S4   & \mstd{7.26}{0.41} & \mstd{11.19}{0.62} & \mstd{0.55}{0.07}  & \mstd{0.829}{0.011} & \mstd{0.741}{0.015} & \mstd{0.827}{0.010} & \mstd{0.762}{0.014} \\
\bottomrule
\end{tabular*}
\end{table*}
%--------------------------------------
%--------------------------------------
%--------------------------------------
%--------------------------------------

\subsubsection{Evaluation metrics}

Orientation angle prediction is evaluated using mean absolute
error (MAE), root mean square error (RMSE), and the coefficient
of determination ($R^2$).
MAE measures the average absolute error between predicted
and ground-truth orientation angles.
RMSE is more sensitive to large prediction errors because
the errors are squared before averaging.
$R^2$ measures prediction performance relative to a baseline
that predicts the mean ground-truth value.
Negative values indicate worse performance than the mean baseline.

Gait phase prediction is evaluated using accuracy, precision, recall, and F1-score.
Accuracy measures the proportion of correctly classified frames.
For each gait phase class, precision measures the proportion of predicted labels that are correct.
Recall measures the proportion of ground-truth labels that are correctly identified.
F1-score is the harmonic mean of precision and recall.

For terrain constraint prediction, MAE, RMSE, and $R^2$
are used to evaluate prediction accuracy for ipsilateral
and contralateral constraint components along the X, Y, and Z axes.
Additional metrics include normalized root mean square error
(NRMSE), the Pearson correlation coefficient ($r$),
and the Spearman rank correlation coefficient ($\rho$).
NRMSE expresses error relative to target variability by dividing
RMSE by the standard deviation of the ground-truth values.
The Pearson coefficient measures linear association between
predictions and ground truth.
The Spearman coefficient measures correlation between
the ranks of predicted and ground-truth values.

Results are reported as mean $\pm$ standard deviation.
For S1, S3, and S4, metrics are computed for each test subject
and then summarized across subjects.
For S2, results are summarized across the five subject-level
cross-validation folds.
The reported standard deviation reflects variation across
subjects or folds, rather than across repeated training runs.

\subsection{Results and Analysis}
%--------------------------------------
%--------------------------------------
%--------------------------------------
%--------------------------------------

\subsubsection{Orientation angle prediction}
Orientation angle prediction is evaluated under subject-level, scenario-level, and joint generalization settings.
The quantitative results are summarized in TABLE~\ref{tab:generalization_results}.

Under S1, models are evaluated on unseen subjects within terrain scenarios represented in training.
All learning-based models outperform persistence in both MAE and RMSE.
MAEs range from $2.71^\circ$ to $5.28^\circ$, compared with $6.97^\circ$ for persistence, a reduction of 24.2\%--61.1\%.
The lower errors show that learned temporal patterns provide more accurate forecasts than holding the latest observed orientation constant.
The variation in error reductions also shows that the models differ in how effectively they use historical motion sequences for prediction on unseen subjects.

Under S2, all learning-based models achieve lower MAE than under S1, with reductions of approximately 8.1\%--21.8\%.
In contrast, persistence MAE increases by 18.8\%, from $6.97^\circ$ to $8.28^\circ$.
The opposite trends show that the gains of the learning-based models are not accompanied by an easier prediction task for the persistence baseline.
The consistent MAE reductions across learning-based models highlight the importance of subject partitioning in evaluation.
S1 uses a predominantly male training group and an exclusively female test group, whereas S2 evaluates five randomly formed subject folds.
However, the differences between S1 and S2 do not isolate the contribution of sex or any other individual characteristic.

S3-1 evaluates prediction on unseen two-axis and three-axis constraint combinations using subjects represented in training.
All learning-based models achieve lower MAE and RMSE than persistence.
The advantage over persistence indicates that temporal relationships learned from basic locomotion and single-axis scenarios remain useful under combined constraints.
Relative to S2, six models have MAE increases of approximately 8.4\%--19.0\%, while GPT4TS remains nearly unchanged and PatchTST improves.
The mixed changes show that performance does not shift uniformly across models.

S3-5 restricts training and validation to $WALK$ and $STAIR$ while retaining the same test scenarios and subject population as S3-1.
All eight learning-based models have higher MAE and RMSE under S3-5.
For seven models, MAE increases by approximately 37.8\%--65.6\% relative to S3-1.
The consistent deterioration supports the value of the additional single-axis recordings for prediction under
unseen combined constraints.
PatchTST shows the largest increase, with MAE rising by 208.2\%, from $3.78^\circ$ to $11.65^\circ$.
The corresponding $R^2$ decreases from 0.70 to $-0.68$, and PatchTST becomes the only model with higher MAE
and RMSE than persistence.
The loss of the advantage over persistence shows that the evaluated PatchTST configuration is particularly sensitive to the restricted training data.
The comparison provides evidence that training beyond basic walking and stair scenarios benefits prediction
on the evaluated complex terrain configurations.

S4 evaluates unseen subjects on the unseen three-axis scenarios $XYZ1$--$XYZ3$.
All learning-based models have higher MAE and RMSE than under S1, S2, and S3-1.
Relative to S2, MAE increases by approximately 36.9\%--65.4\%.
The error increases show that the evaluated models are less accurate under S4, although the different test scenario coverage also contributes to the comparison.
Despite the higher errors, all learning-based models retain lower MAE and RMSE than persistence on the S4 test data.
The retained advantage indicates that motion patterns learned from basic locomotion, single-axis constraints, and two-axis combinations remain useful for new subjects on unseen three-axis configurations.
The learned patterns support prediction beyond constant-angle extrapolation but do not preserve the accuracy observed under the subject-level settings.

The orientation prediction results show that learned motion patterns support forecasting for unseen subjects, although performance is sensitive to subject partitioning.
The comparison between S3-1 and S3-5 demonstrates the value of additional single-axis recordings for prediction under unseen constraint combinations.
The advantage over persistence is retained when both subjects and terrain combinations are unseen, but prediction errors increase under the joint setting.
TerraCon provides a basis for evaluating how training scenario coverage affects motion prediction and for identifying limitations in generalization.
Further improvements in prediction accuracy and robustness are needed to support reliably timed, terrain-adaptive assistance in lower-limb robots.

%------------------------------------------
%总表
\begin{table*}[t]
\centering
\caption{Performance of different models for ipsilateral and contralateral terrain constraint prediction.}
\label{tab:terrain_limb_generalization}
\renewcommand{\arraystretch}{0.82}
\setlength{\tabcolsep}{0pt}
\scriptsize

\begin{tabular*}{\textwidth}{@{\extracolsep{\fill}}llcccccccccc@{}}
\toprule
\multirow{2}{*}[-3pt]{Model} &
\multirow{2}{*}[-3pt]{Setting} &
\multicolumn{5}{c}{Ipsilateral} &
\multicolumn{5}{c}{Contralateral} \\
\cmidrule(lr){3-7}
\cmidrule(lr){8-12}
& &
MAE (cm) &
RMSE (cm) &
$R^2$ &
Pearson $r$ &
Spearman $\rho$ &
MAE (cm) &
RMSE (cm) &
$R^2$ &
Pearson $r$ &
Spearman $\rho$ \\
\midrule

% GPT4TS
\multirow{7}{*}{GPT4TS}
& S1
& \mstd{11.39}{1.68} & \mstd{15.85}{2.51}
& \mstd{0.581}{0.166} & \mstd{0.789}{0.067} & \mstd{0.716}{0.071}
& \mstd{9.27}{0.70} & \mstd{12.01}{0.92}
& \mstd{0.401}{0.104} & \mstd{0.650}{0.067}
& \mstd{0.621}{0.068} \\

& S2
& \mstd{8.03}{0.29}
& \mstd{11.47}{0.42}
& \mstd{0.773}{0.015}
& \mstd{0.879}{0.009}
& \mstd{0.804}{0.014}
& \mstd{7.13}{0.21}
& \mstd{9.66}{0.25}
& \mstd{0.595}{0.021}
& \mstd{0.772}{0.013}
& \mstd{0.748}{0.014} \\

& S3-1
& \mstd{14.55}{1.30}
& \mstd{19.91}{1.63}
& \mstd{0.344}{0.065}
& \mstd{0.580}{0.038}
& \mstd{0.534}{0.045}
& \mstd{12.36}{0.78} & \mstd{16.04}{0.94}
& \mstd{-0.183}{0.098}
& \mstd{0.382}{0.047}
& \mstd{0.383}{0.052} \\

& S3-2
& \mstd{13.95}{1.15} & \mstd{20.09}{1.40}
& \mstd{0.405}{0.047} & \mstd{0.639}{0.032}
& \mstd{0.645}{0.039}
& \mstd{11.00}{0.76}
& \mstd{14.85}{0.84} & \mstd{0.106}{0.061}
& \mstd{0.477}{0.039}
& \mstd{0.495}{0.047} \\

& S3-3
& \mstd{8.35}{0.87}
& \mstd{11.32}{1.04}
& \mstd{0.618}{0.068}
& \mstd{0.792}{0.043}
& \mstd{0.685}{0.059}
& \mstd{7.81}{0.84}
& \mstd{10.48}{0.91}
& \mstd{0.425}{0.087}
& \mstd{0.667}{0.062}
& \mstd{0.671}{0.071} \\

& S3-4
& \mstd{24.96}{1.57} & \mstd{30.30}{1.63}
& \mstd{0.099}{0.088} & \mstd{0.556}{0.041} & \mstd{0.527}{0.049}
& \mstd{16.76}{0.96} & \mstd{20.00}{1.00}
& \mstd{-0.284}{0.126} & \mstd{0.300}{0.050} & \mstd{0.277}{0.054} \\

& S4
& \mstd{26.42}{0.78} & \mstd{32.00}{0.94}
& \mstd{0.011}{0.063} & \mstd{0.480}{0.064} & \mstd{0.434}{0.083}
& \mstd{17.48}{0.45} & \mstd{20.62}{0.48}
& \mstd{-0.377}{0.069} & \mstd{0.206}{0.037} & \mstd{0.192}{0.041} \\

\midrule

% LSTM
\multirow{7}{*}{LSTM}
& S1
& \mstd{10.09}{0.78} & \mstd{14.64}{1.72}
& \mstd{0.637}{0.092} & \mstd{0.804}{0.047} & \mstd{0.702}{0.035}
& \mstd{9.00}{0.34} & \mstd{11.76}{0.60}
& \mstd{0.411}{0.059} & \mstd{0.636}{0.039} & \mstd{0.581}{0.028} \\

& S2
& \mstd{8.10}{0.33} & \mstd{11.91}{0.35}
& \mstd{0.749}{0.019} & \mstd{0.864}{0.011} & \mstd{0.761}{0.023}
& \mstd{7.66}{0.29} & \mstd{10.39}{0.22}
& \mstd{0.519}{0.024} & \mstd{0.715}{0.019} & \mstd{0.663}{0.029} \\

& S3-1
& \mstd{15.66}{1.24} & \mstd{21.16}{1.71}
& \mstd{0.271}{0.060} & \mstd{0.473}{0.034} & \mstd{0.416}{0.033}
& \mstd{12.87}{0.62} & \mstd{16.39}{0.82}
& \mstd{-0.347}{0.095} & \mstd{0.317}{0.043} & \mstd{0.297}{0.037} \\

& S3-2
& \mstd{14.06}{1.15} & \mstd{20.55}{1.60}
& \mstd{0.377}{0.053} & \mstd{0.597}{0.034} & \mstd{0.576}{0.039}
& \mstd{11.37}{0.71} & \mstd{15.27}{0.80}
& \mstd{0.034}{0.068} & \mstd{0.408}{0.040} & \mstd{0.419}{0.042} \\

& S3-3
& \mstd{9.72}{0.89} & \mstd{12.63}{1.12}
& \mstd{0.480}{0.072} & \mstd{0.686}{0.054} & \mstd{0.482}{0.064}
& \mstd{9.12}{0.88} & \mstd{11.84}{0.93}
& \mstd{0.219}{0.123} & \mstd{0.511}{0.083} & \mstd{0.419}{0.077} \\

& S3-4
& \mstd{23.74}{1.60} & \mstd{29.13}{1.87}
& \mstd{0.165}{0.104} & \mstd{0.496}{0.053} & \mstd{0.464}{0.051}
& \mstd{16.35}{0.86} & \mstd{19.57}{0.91}
& \mstd{-0.237}{0.116} & \mstd{0.258}{0.044} & \mstd{0.247}{0.045} \\

& S4
& \mstd{25.35}{1.57} & \mstd{31.80}{2.40}
& \mstd{0.014}{0.163} & \mstd{0.471}{0.050} & \mstd{0.452}{0.054}
& \mstd{17.01}{1.05} & \mstd{20.60}{1.31}
& \mstd{-0.383}{0.154} & \mstd{0.215}{0.038} & \mstd{0.188}{0.037} \\

\midrule

% Mamba
\multirow{7}{*}{Mamba}
& S1
& \mstd{11.15}{1.25} & \mstd{15.25}{2.10}
& \mstd{0.589}{0.119} & \mstd{0.780}{0.053} & \mstd{0.666}{0.039}
& \mstd{9.48}{0.47} & \mstd{12.05}{0.81}
& \mstd{0.380}{0.089} & \mstd{0.618}{0.048} & \mstd{0.548}{0.036} \\

& S2
& \mstd{8.71}{0.16} & \mstd{12.23}{0.26}
& \mstd{0.730}{0.005} & \mstd{0.852}{0.003} & \mstd{0.752}{0.008}
& \mstd{7.90}{0.04} & \mstd{10.47}{0.06}
& \mstd{0.513}{0.006} & \mstd{0.715}{0.009} & \mstd{0.670}{0.011} \\

& S3-1
& \mstd{14.82}{1.08} & \mstd{19.91}{1.47}
& \mstd{0.326}{0.054} & \mstd{0.543}{0.026} & \mstd{0.473}{0.031}
& \mstd{12.88}{0.54} & \mstd{16.24}{0.71}
& \mstd{-0.331}{0.088} & \mstd{0.317}{0.041} & \mstd{0.297}{0.038} \\

& S3-2
& \mstd{14.23}{1.13} & \mstd{19.73}{1.42}
& \mstd{0.426}{0.053} & \mstd{0.632}{0.042} & \mstd{0.617}{0.045}
& \mstd{11.38}{0.72} & \mstd{14.93}{0.80}
& \mstd{0.072}{0.074} & \mstd{0.404}{0.050} & \mstd{0.404}{0.056} \\

& S3-3
& \mstd{9.56}{0.95} & \mstd{12.48}{1.14}
& \mstd{0.526}{0.082} & \mstd{0.726}{0.056} & \mstd{0.565}{0.072}
& \mstd{9.17}{0.81} & \mstd{11.88}{0.90}
& \mstd{0.235}{0.121} & \mstd{0.540}{0.076} & \mstd{0.493}{0.079} \\

& S3-4
& \mstd{23.58}{1.40} & \mstd{28.38}{1.61}
& \mstd{0.206}{0.084} & \mstd{0.542}{0.052} & \mstd{0.505}{0.061}
& \mstd{16.12}{0.64} & \mstd{19.44}{0.68}
& \mstd{-0.244}{0.095} & \mstd{0.272}{0.047} & \mstd{0.254}{0.052} \\

& S4
& \mstd{22.03}{1.60} & \mstd{26.60}{2.02}
& \mstd{0.282}{0.100} & \mstd{0.524}{0.077}
& \mstd{0.514}{0.067}
& \mstd{15.78}{0.53}
& \mstd{18.79}{0.66}
& \mstd{-0.174}{0.060}
& \mstd{0.279}{0.038}
& \mstd{0.254}{0.045} \\

\midrule

% PatchTST
\multirow{7}{*}{PatchTST}
& S1
& \mstd{10.09}{0.60}
& \mstd{14.44}{1.31}
& \mstd{0.657}{0.066}
& \mstd{0.820}{0.030}
& \mstd{0.716}{0.022}
& \mstd{8.68}{0.30}
& \mstd{11.35}{0.43}
& \mstd{0.452}{0.044}
& \mstd{0.678}{0.022}
& \mstd{0.619}{0.021} \\

& S2
& \mstd{12.10}{0.42} & \mstd{17.23}{0.47}
& \mstd{0.476}{0.018} & \mstd{0.655}{0.021} & \mstd{0.487}{0.016}
& \mstd{10.16}{0.08} & \mstd{12.50}{0.12}
& \mstd{0.307}{0.007} & \mstd{0.520}{0.007} & \mstd{0.386}{0.015} \\

& S3-1
& \mstd{16.91}{1.17} & \mstd{23.03}{1.50}
& \mstd{0.173}{0.066} & \mstd{0.443}{0.040} & \mstd{0.342}{0.047}
& \mstd{12.72}{0.48} & \mstd{16.05}{0.73}
& \mstd{-0.224}{0.077} & \mstd{0.260}{0.045} & \mstd{0.212}{0.040} \\

& S3-2
& \mstd{17.70}{1.27} & \mstd{24.83}{1.55}
& \mstd{0.184}{0.068} & \mstd{0.468}{0.056} & \mstd{0.380}{0.058}
& \mstd{12.71}{0.51} & \mstd{15.50}{0.65}
& \mstd{0.035}{0.052} & \mstd{0.283}{0.053} & \mstd{0.217}{0.049} \\

& S3-3
& \mstd{12.50}{0.34} & \mstd{17.21}{0.63}
& \mstd{0.189}{0.089} & \mstd{0.426}{0.102} & \mstd{0.125}{0.051}
& \mstd{10.71}{0.13} & \mstd{13.06}{0.18}
& \mstd{0.062}{0.066} & \mstd{0.316}{0.103} & \mstd{0.087}{0.050} \\

& S3-4
& \mstd{23.00}{1.87} & \mstd{28.45}{2.08}
& \mstd{0.200}{0.112} & \mstd{0.521}{0.051} & \mstd{0.504}{0.051}
& \mstd{16.52}{0.51} & \mstd{18.82}{0.57}
& \mstd{-0.148}{0.086} & \mstd{0.253}{0.031} & \mstd{0.267}{0.044} \\

& S4
& \mstd{33.00}{0.67} & \mstd{39.45}{0.56}
& \mstd{-0.515}{0.054} & \mstd{0.221}{0.038} & \mstd{0.121}{0.025}
& \mstd{18.66}{0.34} & \mstd{21.38}{0.37}
& \mstd{-0.475}{0.058} & \mstd{0.040}{0.026} & \mstd{0.018}{0.021} \\

\midrule

% TCN
\multirow{7}{*}{TCN}
& S1
& \mstd{11.55}{0.73} & \mstd{16.25}{1.29}
& \mstd{0.539}{0.077} & \mstd{0.744}{0.036} & \mstd{0.635}{0.027}
& \mstd{9.62}{0.24} & \mstd{12.25}{0.47}
& \mstd{0.364}{0.056} & \mstd{0.602}{0.029} & \mstd{0.537}{0.024} \\

& S2
& \mstd{9.38}{0.26} & \mstd{13.14}{0.32}
& \mstd{0.683}{0.010} & \mstd{0.821}{0.007} & \mstd{0.699}{0.011}
& \mstd{8.33}{0.13} & \mstd{10.76}{0.15}
& \mstd{0.484}{0.018} & \mstd{0.685}{0.015} & \mstd{0.621}{0.015} \\

& S3-1
& \mstd{14.74}{1.20} & \mstd{19.98}{1.61}
& \mstd{0.334}{0.053} & \mstd{0.540}{0.033} & \mstd{0.496}{0.032}
& \mstd{11.94}{0.65}
& \mstd{15.15}{0.79}
& \mstd{-0.116}{0.096}
& \mstd{0.380}{0.039} & \mstd{0.367}{0.039} \\

& S3-2
& \mstd{14.99}{1.08} & \mstd{20.56}{1.48}
& \mstd{0.401}{0.054} & \mstd{0.634}{0.038} & \mstd{0.572}{0.040}
& \mstd{11.50}{0.66} & \mstd{14.88}{0.86}
& \mstd{0.100}{0.076} & \mstd{0.427}{0.043} & \mstd{0.418}{0.044} \\

& S3-3
& \mstd{10.51}{0.54} & \mstd{12.98}{0.75}
& \mstd{0.452}{0.067} & \mstd{0.663}{0.055} & \mstd{0.431}{0.051}
& \mstd{9.70}{0.47} & \mstd{11.92}{0.50}
& \mstd{0.214}{0.079} & \mstd{0.487}{0.077} & \mstd{0.388}{0.068} \\

& S3-4
& \mstd{24.03}{1.61} & \mstd{29.10}{1.77}
& \mstd{0.172}{0.098}
& \mstd{0.591}{0.042}
& \mstd{0.568}{0.049}
& \mstd{15.89}{0.77}
& \mstd{18.79}{0.90}
& \mstd{-0.134}{0.121}
& \mstd{0.331}{0.045}
& \mstd{0.315}{0.047} \\

& S4
& \mstd{25.77}{1.11} & \mstd{31.29}{1.18}
& \mstd{0.054}{0.069} & \mstd{0.529}{0.047} & \mstd{0.486}{0.047}
& \mstd{16.58}{0.58} & \mstd{19.57}{0.61}
& \mstd{-0.246}{0.077} & \mstd{0.262}{0.038} & \mstd{0.243}{0.044} \\

\midrule

% TimeMixer
\multirow{7}{*}{TimeMixer}
& S1
& \mstd{11.72}{0.73} & \mstd{16.27}{1.09}
& \mstd{0.575}{0.057} & \mstd{0.771}{0.035} & \mstd{0.628}{0.030}
& \mstd{10.14}{0.35} & \mstd{12.92}{0.51}
& \mstd{0.291}{0.051} & \mstd{0.543}{0.045} & \mstd{0.465}{0.036} \\

& S2
& \mstd{9.43}{0.34} & \mstd{13.26}{0.58}
& \mstd{0.692}{0.021} & \mstd{0.831}{0.012} & \mstd{0.696}{0.012}
& \mstd{8.65}{0.17} & \mstd{11.30}{0.23}
& \mstd{0.435}{0.024} & \mstd{0.659}{0.018} & \mstd{0.587}{0.018} \\

& S3-1
& \mstd{14.56}{1.28}
& \mstd{19.28}{1.64}
& \mstd{0.365}{0.074}
& \mstd{0.566}{0.044} & \mstd{0.474}{0.039}
& \mstd{12.51}{0.60} & \mstd{15.66}{0.76}
& \mstd{-0.272}{0.115} & \mstd{0.355}{0.049} & \mstd{0.311}{0.046} \\

& S3-2
& \mstd{13.56}{0.91}
& \mstd{18.32}{1.21}
& \mstd{0.473}{0.051}
& \mstd{0.649}{0.038}
& \mstd{0.597}{0.043}
& \mstd{11.06}{0.46}
& \mstd{14.23}{0.61}
& \mstd{0.135}{0.070}
& \mstd{0.436}{0.043} & \mstd{0.435}{0.043} \\

& S3-3
& \mstd{10.42}{0.87} & \mstd{13.72}{1.14}
& \mstd{0.449}{0.090} & \mstd{0.674}{0.061} & \mstd{0.467}{0.080}
& \mstd{9.76}{0.69} & \mstd{12.53}{0.75}
& \mstd{0.150}{0.112} & \mstd{0.476}{0.082} & \mstd{0.407}{0.086} \\

& S3-4
& \mstd{22.26}{1.39}
& \mstd{26.74}{1.53}
& \mstd{0.288}{0.075}
& \mstd{0.566}{0.046} & \mstd{0.539}{0.048}
& \mstd{16.09}{0.73} & \mstd{19.07}{0.87}
& \mstd{-0.183}{0.109} & \mstd{0.280}{0.048} & \mstd{0.277}{0.051} \\

& S4
& \mstd{21.00}{2.03}
& \mstd{25.61}{2.38}
& \mstd{0.323}{0.106}
& \mstd{0.532}{0.073}
& \mstd{0.503}{0.071}
& \mstd{16.55}{0.75} & \mstd{19.61}{0.82}
& \mstd{-0.294}{0.088} & \mstd{0.220}{0.065} & \mstd{0.214}{0.077} \\

\midrule

% TimesNet
\multirow{7}{*}{TimesNet}
& S1
& \mstd{11.86}{0.97} & \mstd{15.98}{1.36}
& \mstd{0.564}{0.075} & \mstd{0.770}{0.038} & \mstd{0.651}{0.027}
& \mstd{9.81}{0.35} & \mstd{12.47}{0.62}
& \mstd{0.338}{0.075} & \mstd{0.592}{0.044} & \mstd{0.532}{0.034} \\

& S2
& \mstd{9.57}{0.25} & \mstd{12.91}{0.23}
& \mstd{0.700}{0.016} & \mstd{0.835}{0.009} & \mstd{0.711}{0.009}
& \mstd{8.62}{0.11} & \mstd{11.03}{0.16}
& \mstd{0.457}{0.020} & \mstd{0.672}{0.014} & \mstd{0.606}{0.010} \\

& S3-1
& \mstd{16.31}{1.45} & \mstd{22.43}{2.05}
& \mstd{0.201}{0.087} & \mstd{0.462}{0.054} & \mstd{0.414}{0.042}
& \mstd{13.50}{0.86} & \mstd{17.19}{1.12}
& \mstd{-0.387}{0.115} & \mstd{0.218}{0.059} & \mstd{0.199}{0.056} \\

& S3-2
& \mstd{15.49}{1.20} & \mstd{21.29}{1.67}
& \mstd{0.366}{0.060} & \mstd{0.602}{0.044} & \mstd{0.547}{0.044}
& \mstd{12.33}{0.71} & \mstd{15.76}{0.91}
& \mstd{0.013}{0.073} & \mstd{0.353}{0.048} & \mstd{0.339}{0.053} \\

& S3-3
& \mstd{10.81}{0.91} & \mstd{13.59}{1.12}
& \mstd{0.439}{0.081} & \mstd{0.665}{0.061} & \mstd{0.464}{0.068}
& \mstd{9.99}{0.69} & \mstd{12.40}{0.72}
& \mstd{0.146}{0.115} & \mstd{0.452}{0.085} & \mstd{0.377}{0.079} \\

& S3-4
& \mstd{25.29}{2.10} & \mstd{31.10}{2.48}
& \mstd{0.047}{0.153} & \mstd{0.483}{0.069} & \mstd{0.452}{0.069}
& \mstd{17.26}{1.07} & \mstd{20.82}{1.34}
& \mstd{-0.398}{0.200} & \mstd{0.200}{0.059} & \mstd{0.187}{0.065} \\

& S4
& \mstd{26.57}{1.18} & \mstd{32.59}{1.71}
& \mstd{-0.028}{0.111} & \mstd{0.468}{0.081} & \mstd{0.441}{0.086}
& \mstd{17.35}{1.00} & \mstd{20.64}{1.36}
& \mstd{-0.382}{0.180} & \mstd{0.200}{0.062} & \mstd{0.176}{0.065} \\

\midrule

% Transformer
\multirow{7}{*}{Transformer}
& S1
& \mstd{11.66}{1.17} & \mstd{16.47}{1.89}
& \mstd{0.518}{0.136} & \mstd{0.785}{0.046} & \mstd{0.686}{0.034}
& \mstd{9.68}{0.61} & \mstd{12.81}{0.80}
& \mstd{0.303}{0.076} & \mstd{0.613}{0.032} & \mstd{0.563}{0.027} \\

& S2
& \mstd{13.48}{0.50} & \mstd{18.92}{1.01}
& \mstd{0.390}{0.044} & \mstd{0.599}{0.031} & \mstd{0.444}{0.023}
& \mstd{10.67}{0.20} & \mstd{13.25}{0.28}
& \mstd{0.229}{0.031} & \mstd{0.481}{0.019} & \mstd{0.361}{0.013} \\

& S3-1
& \mstd{18.48}{1.43} & \mstd{24.89}{1.73}
& \mstd{0.059}{0.084} & \mstd{0.430}{0.035} & \mstd{0.379}{0.037}
& \mstd{14.30}{0.59} & \mstd{18.11}{0.76}
& \mstd{-0.570}{0.122} & \mstd{0.256}{0.046} & \mstd{0.252}{0.043} \\

& S3-2
& \mstd{16.04}{1.34} & \mstd{21.91}{1.72}
& \mstd{0.326}{0.065} & \mstd{0.557}{0.046} & \mstd{0.476}{0.048}
& \mstd{12.49}{0.51} & \mstd{15.35}{0.69}
& \mstd{0.053}{0.048} & \mstd{0.318}{0.038} & \mstd{0.302}{0.038} \\

& S3-3
& \mstd{9.86}{0.76} & \mstd{12.90}{1.08}
& \mstd{0.482}{0.078} & \mstd{0.701}{0.051} & \mstd{0.524}{0.058}
& \mstd{9.07}{0.68} & \mstd{11.84}{0.72}
& \mstd{0.225}{0.091} & \mstd{0.535}{0.067} & \mstd{0.455}{0.070} \\

& S3-4
& \mstd{25.60}{1.93} & \mstd{31.51}{2.01}
& \mstd{0.031}{0.122} & \mstd{0.473}{0.056} & \mstd{0.431}{0.063}
& \mstd{17.63}{0.74} & \mstd{20.41}{0.85}
& \mstd{-0.335}{0.121} & \mstd{0.196}{0.031} & \mstd{0.226}{0.049} \\

& S4
& \mstd{24.24}{1.98} & \mstd{29.83}{2.62}
& \mstd{0.130}{0.148} & \mstd{0.506}{0.085} & \mstd{0.468}{0.081}
& \mstd{17.10}{1.09} & \mstd{20.43}{1.32}
& \mstd{-0.365}{0.153} & \mstd{0.209}{0.062} & \mstd{0.192}{0.074} \\

\bottomrule
\end{tabular*}

\end{table*}
%------------------------------------------

%------------------------------------------
%------------------------------------------
%------------------------------------------
%MAMBA分表1
\begin{table*}[t]
\centering
\caption{Terrain constraint prediction performance of Mamba under single-axis constraints (ipsilateral / contralateral).}
\label{tab:mamba_single_paired}
\renewcommand{\arraystretch}{0.82}
\setlength{\tabcolsep}{2pt}
\scriptsize
\resizebox{\textwidth}{!}{%
\begin{tabular}{lllcccccc}
\toprule
Scene & Setting & Axis & MAE (cm) & RMSE (cm) & NRMSE & $R^2$ & Pearson $r$ & Spearman $\rho$ \\
\midrule
\multirow{2}{*}{X} & S1 & X
& \mstd{9.03}{0.93}\,/\,\mstd{10.96}{0.80}
& \mstd{11.75}{1.24}\,/\,\mstd{13.32}{0.86}
& \mstd{1.237}{0.141}\,/\,\mstd{0.915}{0.043}
& \mstd{-0.547}{0.341}\,/\,\mstd{0.161}{0.080}
& \mstd{0.150}{0.129}\,/\,\mstd{0.446}{0.114}
& \mstd{0.149}{0.084}\,/\,\mstd{0.406}{0.112} \\
& S2 & X
& \mstd{7.64}{0.32}\,/\,\mstd{9.07}{0.67}
& \mstd{10.01}{0.55}\,/\,\mstd{11.23}{0.78}
& \mstd{1.029}{0.062}\,/\,\mstd{0.808}{0.060}
& \mstd{-0.063}{0.132}\,/\,\mstd{0.345}{0.099}
& \mstd{0.315}{0.045}\,/\,\mstd{0.594}{0.098}
& \mstd{0.251}{0.032}\,/\,\mstd{0.571}{0.109} \\
\midrule
\multirow{2}{*}{Y} & S1 & Y
& \mstd{16.67}{1.99}\,/\,\mstd{13.27}{0.53}
& \mstd{21.42}{2.54}\,/\,\mstd{16.04}{0.77}
& \mstd{0.574}{0.068}\,/\,\mstd{0.902}{0.042}
& \mstd{0.666}{0.079}\,/\,\mstd{0.185}{0.076}
& \mstd{0.828}{0.041}\,/\,\mstd{0.482}{0.051}
& \mstd{0.704}{0.076}\,/\,\mstd{0.439}{0.069} \\
& S2 & Y
& \mstd{15.08}{1.33}\,/\,\mstd{12.99}{0.59}
& \mstd{19.79}{1.90}\,/\,\mstd{15.93}{0.76}
& \mstd{0.589}{0.060}\,/\,\mstd{0.912}{0.048}
& \mstd{0.650}{0.072}\,/\,\mstd{0.167}{0.088}
& \mstd{0.815}{0.039}\,/\,\mstd{0.490}{0.047}
& \mstd{0.751}{0.054}\,/\,\mstd{0.474}{0.051} \\
\midrule
\multirow{2}{*}{Z1} & S1 & Z
& \mstd{7.71}{3.09}\,/\,\mstd{7.41}{0.98}
& \mstd{9.91}{4.14}\,/\,\mstd{9.38}{1.05}
& \mstd{1.105}{0.491}\,/\,\mstd{0.831}{0.098}
& \mstd{-0.428}{1.413}\,/\,\mstd{0.302}{0.170}
& \mstd{0.564}{0.111}\,/\,\mstd{0.584}{0.113}
& \mstd{0.483}{0.050}\,/\,\mstd{0.575}{0.121} \\
& S2 & Z
& \mstd{5.48}{0.60}\,/\,\mstd{5.81}{0.30}
& \mstd{7.70}{1.16}\,/\,\mstd{7.91}{0.43}
& \mstd{0.896}{0.130}\,/\,\mstd{0.712}{0.037}
& \mstd{0.184}{0.250}\,/\,\mstd{0.492}{0.052}
& \mstd{0.577}{0.078}\,/\,\mstd{0.710}{0.032}
& \mstd{0.549}{0.035}\,/\,\mstd{0.712}{0.034} \\
\midrule
\multirow{2}{*}{Z2} & S1 & Z
& \mstd{6.41}{0.61}\,/\,\mstd{5.16}{0.79}
& \mstd{8.20}{0.92}\,/\,\mstd{6.96}{1.02}
& \mstd{0.509}{0.341}\,/\,\mstd{0.978}{0.886}
& \mstd{0.641}{0.451}\,/\,\mstd{-0.630}{2.413}
& \mstd{0.906}{0.101}\,/\,\mstd{0.741}{0.274}
& \mstd{0.893}{0.074}\,/\,\mstd{0.690}{0.216} \\
& S2 & Z
& \mstd{5.48}{0.29}\,/\,\mstd{3.80}{0.32}
& \mstd{7.62}{0.52}\,/\,\mstd{5.47}{0.53}
& \mstd{0.272}{0.019}\,/\,\mstd{0.358}{0.035}
& \mstd{0.926}{0.010}\,/\,\mstd{0.871}{0.025}
& \mstd{0.964}{0.006}\,/\,\mstd{0.935}{0.013}
& \mstd{0.914}{0.004}\,/\,\mstd{0.858}{0.015} \\
\midrule
\multirow{2}{*}{Z3} & S1 & Z
& \mstd{11.20}{10.97}\,/\,\mstd{8.07}{5.83}
& \mstd{14.49}{14.97}\,/\,\mstd{10.33}{7.50}
& \mstd{0.497}{0.509}\,/\,\mstd{0.634}{0.457}
& \mstd{0.537}{0.927}\,/\,\mstd{0.425}{0.911}
& \mstd{0.802}{0.386}\,/\,\mstd{0.761}{0.340}
& \mstd{0.785}{0.349}\,/\,\mstd{0.724}{0.301} \\
& S2 & Z
& \mstd{6.52}{1.30}\,/\,\mstd{4.61}{0.65}
& \mstd{10.03}{3.61}\,/\,\mstd{6.78}{1.72}
& \mstd{0.339}{0.123}\,/\,\mstd{0.413}{0.103}
& \mstd{0.873}{0.103}\,/\,\mstd{0.821}{0.097}
& \mstd{0.939}{0.045}\,/\,\mstd{0.911}{0.044}
& \mstd{0.908}{0.042}\,/\,\mstd{0.883}{0.038} \\
\midrule
\multirow{2}{*}{Z4} & S1 & Z
& \mstd{8.94}{1.48}\,/\,\mstd{6.64}{0.61}
& \mstd{11.42}{1.94}\,/\,\mstd{8.64}{1.04}
& \mstd{0.411}{0.224}\,/\,\mstd{0.552}{0.319}
& \mstd{0.788}{0.270}\,/\,\mstd{0.608}{0.536}
& \mstd{0.936}{0.045}\,/\,\mstd{0.857}{0.151}
& \mstd{0.920}{0.034}\,/\,\mstd{0.857}{0.089} \\
& S2 & Z
& \mstd{7.14}{0.76}\,/\,\mstd{5.21}{0.49}
& \mstd{10.03}{1.12}\,/\,\mstd{6.95}{0.59}
& \mstd{0.284}{0.032}\,/\,\mstd{0.353}{0.029}
& \mstd{0.919}{0.018}\,/\,\mstd{0.875}{0.021}
& \mstd{0.962}{0.010}\,/\,\mstd{0.940}{0.011}
& \mstd{0.929}{0.016}\,/\,\mstd{0.914}{0.016} \\
\bottomrule
\end{tabular}%
}
\end{table*}
%------------------------------------------

\subsubsection{Gait phase prediction}
Gait phase prediction is evaluated under subject-level, scenario-level, and joint generalization settings.
The quantitative results are summarized in TABLE~\ref{tab:generalization_results}.

Under S1, learning-based models achieve accuracies of 0.842--0.922 and F1-scores of 0.750--0.859.
All eight models exceed the persistence accuracy of 0.834, but only six exceed the persistence F1-score of 0.769.
Mamba and TCN have lower F1-scores of 0.756 and 0.750, respectively, despite their higher accuracy.
For six models, improvements in both metrics support the use of learned temporal patterns for gait phase prediction on unseen subjects.

Under S2, all learning-based models achieve higher accuracy and F1-score than under S1.
Absolute F1-score gains range from 0.010 to 0.056, and all models outperform persistence in both metrics.
In contrast, persistence accuracy decreases by 0.033, from 0.834 to 0.801, and its F1-score decreases by 0.040, from 0.769 to 0.729.
The opposite trends indicate that the improved performance of the learning-based models cannot be attributed to an easier gait-phase sequence for the persistence baseline.
The consistent gains across models suggest that performance varies with the subject partition, although the effects of sex and other subject characteristics remain to be investigated.

Under S3-1, all learning-based models outperform persistence in accuracy and F1-score on unseen two-axis and three-axis constraint combinations.
Compared with S2, seven models show small absolute F1-score decreases of 0.002--0.015, while PatchTST improves.
The limited changes indicate broadly comparable aggregate F1-scores across the two settings.
The advantage over persistence on the S3-1 test data provides more direct evidence that gait patterns learned
from simpler scenarios remain useful under combined constraints.

S3-5 restricts training and validation to $WALK$ and $STAIR$ while retaining the test scenarios and subject population used in S3-1.
Accuracy and F1-score decrease for all eight models.
For seven models, the absolute F1-score reductions range from 0.032 to 0.085.
The consistent deterioration supports the value of additional single-axis recordings for phase prediction
under unseen combined constraints.
PatchTST shows a larger decline, with F1-score decreasing by 0.285, from 0.837 to 0.552, and accuracy decreasing by 0.278, from 0.907 to 0.629.
PatchTST becomes the only model to fall below persistence in both metrics.
The loss of the baseline advantage indicates that the evaluated PatchTST configuration is particularly sensitive to the restricted training data.

Under S4, all learning-based models achieve lower accuracy and F1-score than under S1, S2, and S3-1.
Absolute F1-score reductions relative to S2 range from 0.038 to 0.093, compared with decreases of
0.002--0.015 for seven models under S3-1.
The larger reductions show that performance is less stable under the S4 evaluation, where both subjects and terrain combinations are unseen.
Differences in test scenario coverage also need to be considered when comparing the reductions.
Only four models outperform persistence in both accuracy and F1-score, compared with all eight under S2 and S3-1.
Five models exceed persistence in accuracy, but LSTM, Mamba, PatchTST, and TCN fall below the persistence
F1-score of 0.762.
The reduced number of models with gains in both metrics shows that the advantage of learned phase prediction
is less consistent under joint generalization.
Persistence assumes access to the latest ground-truth phase label, whereas learning-based models use historical IMU measurements.
The comparison shows that several IMU-based models do not exceed the constant-label reference in F1-score
under S4, despite their ability to model temporal information.

The gait phase results show that historical IMU sequences support prediction for unseen subjects, although performance depends on the subject partition and modeling approach.
The comparison between S3-1 and S3-5 supports the value of individual constraint scenarios for learning gait patterns that transfer to unseen combinations.
Under joint generalization, fewer models retain an advantage over persistence in both accuracy and F1-score.
TerraCon provides bilateral gait annotations across individual and combined constraint scenarios for developing and evaluating gait phase prediction methods.
Further improvements in generalization and direct assessment of phase-transition timing are needed to support reliably synchronized assistance in lower-limb robots.

%------------------------------------------
%------------------------------------------
%------------------------------------------
%------------------------------------------
%MAMBA分表2
\begin{table*}[t]
\centering
\caption{Terrain constraint prediction performance of Mamba under two-axis constraints (ipsilateral / contralateral).}
\label{tab:mamba_double_paired}
\renewcommand{\arraystretch}{0.82}
\setlength{\tabcolsep}{2pt}
\scriptsize
\resizebox{\textwidth}{!}{%
\begin{tabular}{lllcccccc}
\toprule
Scene & Setting & Axis & MAE (cm) & RMSE (cm) & NRMSE & $R^2$ & Pearson $r$ & Spearman $\rho$ \\
\midrule
\multirow{6}{*}{XY1} & \multirow{2}{*}{S1} & X & \mstd{8.32}{1.24}\,/\,\mstd{6.46}{0.61} & \mstd{10.56}{1.62}\,/\,\mstd{8.35}{0.65} & \mstd{1.114}{0.186}\,/\,\mstd{0.945}{0.059} & \mstd{-0.270}{0.437}\,/\,\mstd{0.104}{0.111} & \mstd{0.409}{0.107}\,/\,\mstd{0.405}{0.101} & \mstd{0.274}{0.102}\,/\,\mstd{0.249}{0.063} \\
 &  & Y & \mstd{15.12}{0.83}\,/\,\mstd{14.10}{0.58} & \mstd{19.39}{1.16}\,/\,\mstd{16.79}{0.59} & \mstd{0.539}{0.036}\,/\,\mstd{0.881}{0.027} & \mstd{0.708}{0.038}\,/\,\mstd{0.224}{0.048} & \mstd{0.849}{0.019}\,/\,\mstd{0.489}{0.039} & \mstd{0.550}{0.059}\,/\,\mstd{0.382}{0.050} \\
\addlinespace[1pt]
 & \multirow{2}{*}{S2} & X & \mstd{5.76}{0.23}\,/\,\mstd{5.30}{0.31} & \mstd{7.29}{0.35}\,/\,\mstd{6.83}{0.38} & \mstd{0.821}{0.038}\,/\,\mstd{0.852}{0.040} & \mstd{0.326}{0.062}\,/\,\mstd{0.273}{0.070} & \mstd{0.599}{0.034}\,/\,\mstd{0.572}{0.065} & \mstd{0.503}{0.027}\,/\,\mstd{0.487}{0.066} \\
 &  & Y & \mstd{12.77}{0.54}\,/\,\mstd{12.24}{0.35} & \mstd{16.77}{0.80}\,/\,\mstd{15.31}{0.42} & \mstd{0.542}{0.020}\,/\,\mstd{0.836}{0.024} & \mstd{0.706}{0.022}\,/\,\mstd{0.301}{0.041} & \mstd{0.844}{0.013}\,/\,\mstd{0.561}{0.030} & \mstd{0.641}{0.009}\,/\,\mstd{0.519}{0.042} \\
\addlinespace[1pt]
 & \multirow{2}{*}{S3-1} & X & \mstd{7.17}{0.53}\,/\,\mstd{9.20}{1.30} & \mstd{9.11}{0.77}\,/\,\mstd{11.61}{1.51} & \mstd{1.031}{0.055}\,/\,\mstd{1.467}{0.220} & \mstd{-0.065}{0.116}\,/\,\mstd{-1.200}{0.634} & \mstd{0.218}{0.080}\,/\,\mstd{0.251}{0.152} & \mstd{0.220}{0.085}\,/\,\mstd{0.143}{0.103} \\
 &  & Y & \mstd{18.73}{1.88}\,/\,\mstd{16.11}{0.70} & \mstd{23.67}{2.27}\,/\,\mstd{19.30}{0.89} & \mstd{0.788}{0.122}\,/\,\mstd{1.056}{0.067} & \mstd{0.365}{0.214}\,/\,\mstd{-0.119}{0.144} & \mstd{0.669}{0.131}\,/\,\mstd{0.218}{0.133} & \mstd{0.344}{0.093}\,/\,\mstd{0.153}{0.101} \\
\midrule
\multirow{6}{*}{XY2} & \multirow{2}{*}{S1} & X & \mstd{7.61}{0.51}\,/\,\mstd{6.51}{0.39} & \mstd{9.74}{0.75}\,/\,\mstd{8.47}{0.59} & \mstd{1.006}{0.122}\,/\,\mstd{0.962}{0.078} & \mstd{-0.024}{0.250}\,/\,\mstd{0.070}{0.158} & \mstd{0.495}{0.051}\,/\,\mstd{0.374}{0.134} & \mstd{0.309}{0.094}\,/\,\mstd{0.251}{0.079} \\
 &  & Y & \mstd{17.04}{2.86}\,/\,\mstd{14.38}{0.85} & \mstd{22.48}{4.10}\,/\,\mstd{17.04}{1.13} & \mstd{0.602}{0.110}\,/\,\mstd{0.890}{0.063} & \mstd{0.627}{0.142}\,/\,\mstd{0.204}{0.116} & \mstd{0.807}{0.074}\,/\,\mstd{0.485}{0.082} & \mstd{0.550}{0.082}\,/\,\mstd{0.401}{0.074} \\
\addlinespace[1pt]
 & \multirow{2}{*}{S2} & X & \mstd{6.01}{0.40}\,/\,\mstd{5.31}{0.24} & \mstd{7.60}{0.61}\,/\,\mstd{6.93}{0.46} & \mstd{0.849}{0.063}\,/\,\mstd{0.850}{0.050} & \mstd{0.277}{0.110}\,/\,\mstd{0.275}{0.087} & \mstd{0.570}{0.045}\,/\,\mstd{0.574}{0.047} & \mstd{0.475}{0.049}\,/\,\mstd{0.489}{0.054} \\
 &  & Y & \mstd{13.39}{0.44}\,/\,\mstd{12.44}{0.40} & \mstd{17.63}{0.80}\,/\,\mstd{15.52}{0.42} & \mstd{0.555}{0.026}\,/\,\mstd{0.839}{0.023} & \mstd{0.692}{0.028}\,/\,\mstd{0.295}{0.039} & \mstd{0.836}{0.013}\,/\,\mstd{0.562}{0.029} & \mstd{0.633}{0.024}\,/\,\mstd{0.518}{0.034} \\
\addlinespace[1pt]
 & \multirow{2}{*}{S3-1} & X & \mstd{7.16}{0.55}\,/\,\mstd{9.39}{1.38} & \mstd{9.15}{0.81}\,/\,\mstd{11.81}{1.48} & \mstd{1.028}{0.067}\,/\,\mstd{1.464}{0.206} & \mstd{-0.062}{0.142}\,/\,\mstd{-1.183}{0.606} & \mstd{0.208}{0.108}\,/\,\mstd{0.277}{0.141} & \mstd{0.202}{0.109}\,/\,\mstd{0.163}{0.107} \\
 &  & Y & \mstd{19.50}{2.05}\,/\,\mstd{16.24}{0.81} & \mstd{24.71}{2.75}\,/\,\mstd{19.47}{1.04} & \mstd{0.803}{0.136}\,/\,\mstd{1.056}{0.077} & \mstd{0.337}{0.226}\,/\,\mstd{-0.120}{0.164} & \mstd{0.667}{0.112}\,/\,\mstd{0.227}{0.120} & \mstd{0.346}{0.096}\,/\,\mstd{0.157}{0.098} \\
\midrule
\multirow{6}{*}{XY3} & \multirow{2}{*}{S1} & X & \mstd{8.30}{1.54}\,/\,\mstd{6.85}{0.79} & \mstd{10.70}{2.21}\,/\,\mstd{8.78}{0.87} & \mstd{1.132}{0.268}\,/\,\mstd{0.981}{0.106} & \mstd{-0.344}{0.660}\,/\,\mstd{0.028}{0.210} & \mstd{0.433}{0.143}\,/\,\mstd{0.336}{0.183} & \mstd{0.299}{0.116}\,/\,\mstd{0.217}{0.127} \\
 &  & Y & \mstd{16.84}{2.35}\,/\,\mstd{14.41}{1.04} & \mstd{22.11}{3.04}\,/\,\mstd{17.05}{1.17} & \mstd{0.599}{0.082}\,/\,\mstd{0.893}{0.072} & \mstd{0.636}{0.103}\,/\,\mstd{0.199}{0.132} & \mstd{0.802}{0.061}\,/\,\mstd{0.472}{0.101} & \mstd{0.511}{0.109}\,/\,\mstd{0.365}{0.125} \\
\addlinespace[1pt]
 & \multirow{2}{*}{S2} & X & \mstd{5.90}{0.21}\,/\,\mstd{5.43}{0.35} & \mstd{7.46}{0.34}\,/\,\mstd{7.11}{0.61} & \mstd{0.847}{0.045}\,/\,\mstd{0.868}{0.045} & \mstd{0.281}{0.075}\,/\,\mstd{0.245}{0.079} & \mstd{0.572}{0.041}\,/\,\mstd{0.548}{0.055} & \mstd{0.484}{0.046}\,/\,\mstd{0.466}{0.032} \\
 &  & Y & \mstd{13.36}{0.60}\,/\,\mstd{12.56}{0.30} & \mstd{17.63}{0.94}\,/\,\mstd{15.57}{0.38} & \mstd{0.551}{0.012}\,/\,\mstd{0.842}{0.016} & \mstd{0.696}{0.014}\,/\,\mstd{0.291}{0.027} & \mstd{0.837}{0.008}\,/\,\mstd{0.556}{0.016} & \mstd{0.633}{0.021}\,/\,\mstd{0.511}{0.028} \\
\addlinespace[1pt]
 & \multirow{2}{*}{S3-1} & X & \mstd{7.22}{0.65}\,/\,\mstd{9.22}{1.54} & \mstd{9.14}{0.93}\,/\,\mstd{11.64}{1.79} & \mstd{1.041}{0.062}\,/\,\mstd{1.438}{0.273} & \mstd{-0.088}{0.132}\,/\,\mstd{-1.142}{0.861} & \mstd{0.201}{0.093}\,/\,\mstd{0.257}{0.154} & \mstd{0.198}{0.089}\,/\,\mstd{0.137}{0.113} \\
 &  & Y & \mstd{20.35}{2.59}\,/\,\mstd{16.54}{1.04} & \mstd{25.42}{3.32}\,/\,\mstd{19.85}{1.32} & \mstd{0.822}{0.165}\,/\,\mstd{1.074}{0.094} & \mstd{0.298}{0.275}\,/\,\mstd{-0.163}{0.199} & \mstd{0.662}{0.125}\,/\,\mstd{0.217}{0.138} & \mstd{0.340}{0.108}\,/\,\mstd{0.148}{0.116} \\
\midrule
\multirow{10}{*}{XY4} & \multirow{2}{*}{S1} & X & \mstd{8.64}{2.14}\,/\,\mstd{6.47}{0.69} & \mstd{10.88}{2.84}\,/\,\mstd{8.20}{0.76} & \mstd{1.174}{0.329}\,/\,\mstd{0.942}{0.112} & \mstd{-0.471}{0.865}\,/\,\mstd{0.102}{0.215} & \mstd{0.433}{0.137}\,/\,\mstd{0.428}{0.160} & \mstd{0.293}{0.122}\,/\,\mstd{0.245}{0.125} \\
 &  & Y & \mstd{15.66}{1.60}\,/\,\mstd{14.41}{0.58} & \mstd{20.06}{2.39}\,/\,\mstd{17.06}{0.87} & \mstd{0.556}{0.080}\,/\,\mstd{0.896}{0.059} & \mstd{0.685}{0.094}\,/\,\mstd{0.195}{0.109} & \mstd{0.838}{0.052}\,/\,\mstd{0.478}{0.081} & \mstd{0.557}{0.052}\,/\,\mstd{0.373}{0.069} \\
\addlinespace[1pt]
 & \multirow{2}{*}{S2} & X & \mstd{6.03}{0.60}\,/\,\mstd{5.48}{0.21} & \mstd{7.84}{1.01}\,/\,\mstd{7.10}{0.26} & \mstd{0.900}{0.113}\,/\,\mstd{0.879}{0.055} & \mstd{0.180}{0.218}\,/\,\mstd{0.224}{0.096} & \mstd{0.539}{0.066}\,/\,\mstd{0.548}{0.066} & \mstd{0.477}{0.037}\,/\,\mstd{0.465}{0.043} \\
 &  & Y & \mstd{13.45}{0.83}\,/\,\mstd{12.39}{0.34} & \mstd{17.47}{1.34}\,/\,\mstd{15.33}{0.48} & \mstd{0.560}{0.050}\,/\,\mstd{0.836}{0.026} & \mstd{0.685}{0.055}\,/\,\mstd{0.300}{0.044} & \mstd{0.830}{0.030}\,/\,\mstd{0.564}{0.021} & \mstd{0.630}{0.026}\,/\,\mstd{0.521}{0.022} \\
\addlinespace[1pt]
 & \multirow{2}{*}{S3-1} & X & \mstd{7.19}{0.45}\,/\,\mstd{9.64}{1.67} & \mstd{9.06}{0.73}\,/\,\mstd{12.09}{1.78} & \mstd{1.048}{0.068}\,/\,\mstd{1.511}{0.275} & \mstd{-0.102}{0.149}\,/\,\mstd{-1.357}{0.893} & \mstd{0.195}{0.074}\,/\,\mstd{0.258}{0.141} & \mstd{0.193}{0.077}\,/\,\mstd{0.145}{0.097} \\
 &  & Y & \mstd{19.83}{2.57}\,/\,\mstd{16.50}{0.98} & \mstd{25.04}{3.02}\,/\,\mstd{19.73}{1.22} & \mstd{0.821}{0.137}\,/\,\mstd{1.079}{0.084} & \mstd{0.308}{0.245}\,/\,\mstd{-0.171}{0.184} & \mstd{0.647}{0.120}\,/\,\mstd{0.204}{0.129} & \mstd{0.323}{0.092}\,/\,\mstd{0.140}{0.106} \\
\addlinespace[1pt]
 & \multirow{2}{*}{S3-2} & X & \mstd{5.18}{0.50}\,/\,\mstd{5.04}{0.74} & \mstd{6.58}{0.69}\,/\,\mstd{6.52}{0.97} & \mstd{0.761}{0.078}\,/\,\mstd{0.812}{0.135} & \mstd{0.415}{0.124}\,/\,\mstd{0.323}{0.242} & \mstd{0.657}{0.090}\,/\,\mstd{0.622}{0.126} & \mstd{0.590}{0.108}\,/\,\mstd{0.553}{0.135} \\
 &  & Y & \mstd{12.60}{2.32}\,/\,\mstd{11.65}{1.76} & \mstd{16.52}{3.11}\,/\,\mstd{14.99}{2.12} & \mstd{0.540}{0.116}\,/\,\mstd{0.819}{0.113} & \mstd{0.695}{0.152}\,/\,\mstd{0.317}{0.189} & \mstd{0.844}{0.083}\,/\,\mstd{0.603}{0.120} & \mstd{0.682}{0.110}\,/\,\mstd{0.574}{0.126} \\
\addlinespace[1pt]
 & \multirow{2}{*}{S3-3} & X & \mstd{5.34}{0.45}\,/\,\mstd{5.17}{0.84} & \mstd{6.62}{0.61}\,/\,\mstd{6.63}{1.12} & \mstd{0.766}{0.069}\,/\,\mstd{0.825}{0.153} & \mstd{0.409}{0.111}\,/\,\mstd{0.296}{0.317} & \mstd{0.645}{0.090}\,/\,\mstd{0.616}{0.123} & \mstd{0.566}{0.097}\,/\,\mstd{0.534}{0.115} \\
 &  & Y & \mstd{12.88}{2.29}\,/\,\mstd{12.02}{1.77} & \mstd{16.78}{3.05}\,/\,\mstd{15.35}{2.08} & \mstd{0.549}{0.117}\,/\,\mstd{0.839}{0.114} & \mstd{0.685}{0.151}\,/\,\mstd{0.284}{0.198} & \mstd{0.840}{0.077}\,/\,\mstd{0.573}{0.130} & \mstd{0.672}{0.106}\,/\,\mstd{0.544}{0.136} \\
\midrule
\multirow{10}{*}{XY5} & \multirow{2}{*}{S1} & X & \mstd{8.13}{1.04}\,/\,\mstd{6.52}{0.51} & \mstd{10.15}{1.37}\,/\,\mstd{8.43}{0.61} & \mstd{1.070}{0.133}\,/\,\mstd{0.949}{0.060} & \mstd{-0.160}{0.309}\,/\,\mstd{0.096}{0.114} & \mstd{0.471}{0.088}\,/\,\mstd{0.420}{0.107} & \mstd{0.314}{0.066}\,/\,\mstd{0.274}{0.059} \\
 &  & Y & \mstd{15.13}{1.30}\,/\,\mstd{14.23}{0.35} & \mstd{19.67}{1.88}\,/\,\mstd{16.92}{0.45} & \mstd{0.551}{0.049}\,/\,\mstd{0.885}{0.026} & \mstd{0.694}{0.056}\,/\,\mstd{0.216}{0.047} & \mstd{0.841}{0.026}\,/\,\mstd{0.484}{0.036} & \mstd{0.537}{0.073}\,/\,\mstd{0.377}{0.042} \\
\addlinespace[1pt]
 & \multirow{2}{*}{S2} & X & \mstd{6.05}{0.25}\,/\,\mstd{5.34}{0.18} & \mstd{7.70}{0.45}\,/\,\mstd{6.88}{0.26} & \mstd{0.854}{0.059}\,/\,\mstd{0.836}{0.008} & \mstd{0.267}{0.097}\,/\,\mstd{0.301}{0.014} & \mstd{0.576}{0.050}\,/\,\mstd{0.578}{0.027} & \mstd{0.495}{0.043}\,/\,\mstd{0.489}{0.034} \\
 &  & Y & \mstd{13.28}{0.83}\,/\,\mstd{12.43}{0.61} & \mstd{17.48}{1.21}\,/\,\mstd{15.45}{0.77} & \mstd{0.542}{0.052}\,/\,\mstd{0.833}{0.045} & \mstd{0.704}{0.054}\,/\,\mstd{0.304}{0.074} & \mstd{0.841}{0.031}\,/\,\mstd{0.565}{0.056} & \mstd{0.625}{0.054}\,/\,\mstd{0.516}{0.067} \\
\addlinespace[1pt]
 & \multirow{2}{*}{S3-1} & X & \mstd{7.33}{0.54}\,/\,\mstd{9.46}{1.42} & \mstd{9.39}{0.76}\,/\,\mstd{11.88}{1.49} & \mstd{1.051}{0.054}\,/\,\mstd{1.465}{0.215} & \mstd{-0.107}{0.116}\,/\,\mstd{-1.193}{0.649} & \mstd{0.194}{0.082}\,/\,\mstd{0.276}{0.143} & \mstd{0.194}{0.086}\,/\,\mstd{0.155}{0.113} \\
 &  & Y & \mstd{19.46}{1.96}\,/\,\mstd{16.31}{0.97} & \mstd{24.60}{2.58}\,/\,\mstd{19.50}{1.17} & \mstd{0.792}{0.134}\,/\,\mstd{1.056}{0.088} & \mstd{0.356}{0.219}\,/\,\mstd{-0.124}{0.186} & \mstd{0.684}{0.110}\,/\,\mstd{0.242}{0.135} & \mstd{0.337}{0.104}\,/\,\mstd{0.175}{0.125} \\
\addlinespace[1pt]
 & \multirow{2}{*}{S3-2} & X & \mstd{5.26}{0.59}\,/\,\mstd{5.08}{0.82} & \mstd{6.70}{0.75}\,/\,\mstd{6.61}{1.09} & \mstd{0.752}{0.091}\,/\,\mstd{0.812}{0.123} & \mstd{0.426}{0.148}\,/\,\mstd{0.327}{0.203} & \mstd{0.666}{0.110}\,/\,\mstd{0.623}{0.121} & \mstd{0.581}{0.124}\,/\,\mstd{0.549}{0.118} \\
 &  & Y & \mstd{12.43}{2.03}\,/\,\mstd{11.80}{1.80} & \mstd{16.54}{2.64}\,/\,\mstd{15.12}{2.02} & \mstd{0.529}{0.090}\,/\,\mstd{0.818}{0.110} & \mstd{0.712}{0.098}\,/\,\mstd{0.319}{0.189} & \mstd{0.851}{0.055}\,/\,\mstd{0.596}{0.134} & \mstd{0.675}{0.108}\,/\,\mstd{0.563}{0.144} \\
\addlinespace[1pt]
 & \multirow{2}{*}{S3-3} & X & \mstd{5.50}{0.68}\,/\,\mstd{5.21}{0.88} & \mstd{6.84}{0.79}\,/\,\mstd{6.67}{1.11} & \mstd{0.768}{0.095}\,/\,\mstd{0.818}{0.108} & \mstd{0.402}{0.159}\,/\,\mstd{0.320}{0.190} & \mstd{0.649}{0.097}\,/\,\mstd{0.622}{0.106} & \mstd{0.557}{0.105}\,/\,\mstd{0.542}{0.103} \\
 &  & Y & \mstd{12.65}{2.24}\,/\,\mstd{11.95}{1.94} & \mstd{16.57}{2.83}\,/\,\mstd{15.28}{2.09} & \mstd{0.529}{0.093}\,/\,\mstd{0.825}{0.103} & \mstd{0.711}{0.107}\,/\,\mstd{0.308}{0.172} & \mstd{0.852}{0.061}\,/\,\mstd{0.585}{0.121} & \mstd{0.675}{0.108}\,/\,\mstd{0.557}{0.132} \\
\midrule
\multirow{10}{*}{XY6} & \multirow{2}{*}{S1} & X & \mstd{8.61}{1.65}\,/\,\mstd{7.09}{0.48} & \mstd{10.86}{2.13}\,/\,\mstd{9.44}{0.55} & \mstd{1.096}{0.194}\,/\,\mstd{0.964}{0.038} & \mstd{-0.234}{0.489}\,/\,\mstd{0.070}{0.074} & \mstd{0.428}{0.096}\,/\,\mstd{0.402}{0.078} & \mstd{0.274}{0.040}\,/\,\mstd{0.271}{0.067} \\
 &  & Y & \mstd{17.28}{2.35}\,/\,\mstd{15.40}{0.52} & \mstd{22.62}{3.00}\,/\,\mstd{18.21}{0.96} & \mstd{0.622}{0.087}\,/\,\mstd{0.946}{0.048} & \mstd{0.606}{0.116}\,/\,\mstd{0.104}{0.092} & \mstd{0.794}{0.060}\,/\,\mstd{0.386}{0.053} & \mstd{0.419}{0.059}\,/\,\mstd{0.240}{0.038} \\
\addlinespace[1pt]
 & \multirow{2}{*}{S2} & X & \mstd{6.18}{0.26}\,/\,\mstd{5.83}{0.22} & \mstd{8.18}{0.42}\,/\,\mstd{7.98}{0.22} & \mstd{0.877}{0.042}\,/\,\mstd{0.865}{0.029} & \mstd{0.230}{0.071}\,/\,\mstd{0.251}{0.050} & \mstd{0.552}{0.028}\,/\,\mstd{0.532}{0.047} & \mstd{0.465}{0.020}\,/\,\mstd{0.506}{0.046} \\
 &  & Y & \mstd{15.51}{0.26}\,/\,\mstd{14.71}{0.27} & \mstd{20.33}{0.57}\,/\,\mstd{18.23}{0.24} & \mstd{0.641}{0.021}\,/\,\mstd{0.982}{0.016} & \mstd{0.589}{0.028}\,/\,\mstd{0.036}{0.031} & \mstd{0.779}{0.018}\,/\,\mstd{0.364}{0.036} & \mstd{0.441}{0.030}\,/\,\mstd{0.302}{0.027} \\
\addlinespace[1pt]
 & \multirow{2}{*}{S3-1} & X & \mstd{7.54}{0.56}\,/\,\mstd{9.81}{1.22} & \mstd{9.68}{0.77}\,/\,\mstd{12.46}{1.22} & \mstd{1.045}{0.064}\,/\,\mstd{1.354}{0.150} & \mstd{-0.096}{0.137}\,/\,\mstd{-0.854}{0.415} & \mstd{0.177}{0.101}\,/\,\mstd{0.234}{0.110} & \mstd{0.177}{0.087}\,/\,\mstd{0.158}{0.098} \\
 &  & Y & \mstd{20.31}{2.16}\,/\,\mstd{16.53}{0.89} & \mstd{25.59}{2.62}\,/\,\mstd{19.84}{1.21} & \mstd{0.829}{0.135}\,/\,\mstd{1.070}{0.075} & \mstd{0.295}{0.236}\,/\,\mstd{-0.150}{0.165} & \mstd{0.672}{0.094}\,/\,\mstd{0.229}{0.104} & \mstd{0.291}{0.076}\,/\,\mstd{0.158}{0.080} \\
\addlinespace[1pt]
 & \multirow{2}{*}{S3-2} & X & \mstd{5.49}{0.60}\,/\,\mstd{5.60}{0.69} & \mstd{7.28}{0.73}\,/\,\mstd{7.90}{0.85} & \mstd{0.787}{0.078}\,/\,\mstd{0.857}{0.094} & \mstd{0.375}{0.125}\,/\,\mstd{0.257}{0.172} & \mstd{0.625}{0.089}\,/\,\mstd{0.562}{0.116} & \mstd{0.529}{0.100}\,/\,\mstd{0.539}{0.125} \\
 &  & Y & \mstd{14.73}{1.17}\,/\,\mstd{14.62}{0.89} & \mstd{19.50}{1.48}\,/\,\mstd{18.64}{0.99} & \mstd{0.635}{0.111}\,/\,\mstd{1.006}{0.068} & \mstd{0.585}{0.146}\,/\,\mstd{-0.016}{0.136} & \mstd{0.781}{0.080}\,/\,\mstd{0.370}{0.089} & \mstd{0.466}{0.088}\,/\,\mstd{0.308}{0.079} \\
\addlinespace[1pt]
 & \multirow{2}{*}{S3-3} & X & \mstd{5.76}{0.57}\,/\,\mstd{5.80}{0.62} & \mstd{7.48}{0.65}\,/\,\mstd{8.02}{0.74} & \mstd{0.808}{0.063}\,/\,\mstd{0.869}{0.071} & \mstd{0.343}{0.102}\,/\,\mstd{0.240}{0.124} & \mstd{0.597}{0.078}\,/\,\mstd{0.546}{0.100} & \mstd{0.495}{0.090}\,/\,\mstd{0.523}{0.105} \\
 &  & Y & \mstd{15.25}{1.45}\,/\,\mstd{14.84}{0.89} & \mstd{20.12}{1.68}\,/\,\mstd{18.78}{0.98} & \mstd{0.652}{0.103}\,/\,\mstd{1.013}{0.060} & \mstd{0.564}{0.143}\,/\,\mstd{-0.029}{0.123} & \mstd{0.776}{0.071}\,/\,\mstd{0.362}{0.077} & \mstd{0.454}{0.065}\,/\,\mstd{0.311}{0.073} \\
\bottomrule
\end{tabular}%
}
\end{table*}
%------------------------------------------
%------------------------------------------
%MAMBA分表3
\begin{table*}[t]
\centering
\caption{Terrain constraint prediction performance of Mamba under three-axis constraints (ipsilateral / contralateral).}
\label{tab:mamba_triple_paired}
\renewcommand{\arraystretch}{0.90}
\setlength{\tabcolsep}{2pt}
\scriptsize
% Keep the undefined contralateral result at the start of its number slot.
\newcommand{\mambamissing}{\makebox[0pt][l]{--}\phantom{\mstd{0.000}{0.000}}}
\resizebox{\textwidth}{!}{%
\begin{tabular}{lllcccccc}
\toprule
Scene & Setting & Axis & MAE (cm) & RMSE (cm) & NRMSE & $R^2$ & Pearson $r$ & Spearman $\rho$ \\
\midrule
\multirow{18}{*}{XYZ1} & \multirow{3}{*}{S1} & X & \mstd{18.67}{2.45}\,/\,\mstd{12.50}{0.76} & \mstd{22.76}{2.85}\,/\,\mstd{14.82}{0.57} & \mstd{0.707}{0.086}\,/\,\mstd{0.886}{0.036} & \mstd{0.494}{0.126}\,/\,\mstd{0.215}{0.063} & \mstd{0.737}{0.108}\,/\,\mstd{0.475}{0.073} & \mstd{0.683}{0.113}\,/\,\mstd{0.454}{0.066} \\
 &  & Y & \mstd{17.31}{5.85}\,/\,\mstd{15.53}{2.98} & \mstd{21.83}{6.85}\,/\,\mstd{18.61}{3.68} & \mstd{0.685}{0.241}\,/\,\mstd{1.181}{0.228} & \mstd{0.481}{0.419}\,/\,\mstd{-0.438}{0.613} & \mstd{0.841}{0.088}\,/\,\mstd{0.366}{0.162} & \mstd{0.606}{0.053}\,/\,\mstd{0.390}{0.169} \\
 &  & Z & \mstd{6.73}{2.38}\,/\,\mstd{6.87}{1.36} & \mstd{9.24}{2.71}\,/\,\mstd{8.82}{1.72} & \mstd{1.102}{0.322}\,/\,\mstd{0.954}{0.161} & \mstd{-0.302}{0.804}\,/\,\mstd{0.068}{0.328} & \mstd{0.447}{0.166}\,/\,\mstd{0.489}{0.183} & \mstd{0.507}{0.159}\,/\,\mstd{0.472}{0.177} \\
\addlinespace[1.5pt]
 & \multirow{3}{*}{S2} & X & \mstd{15.89}{0.95}\,/\,\mstd{11.12}{0.38} & \mstd{20.26}{0.98}\,/\,\mstd{13.84}{0.29} & \mstd{0.618}{0.032}\,/\,\mstd{0.812}{0.018} & \mstd{0.618}{0.038}\,/\,\mstd{0.340}{0.030} & \mstd{0.802}{0.029}\,/\,\mstd{0.595}{0.024} & \mstd{0.776}{0.032}\,/\,\mstd{0.593}{0.024} \\
 &  & Y & \mstd{12.30}{0.54}\,/\,\mstd{11.40}{0.51} & \mstd{17.20}{1.03}\,/\,\mstd{14.68}{0.72} & \mstd{0.596}{0.047}\,/\,\mstd{0.895}{0.048} & \mstd{0.643}{0.057}\,/\,\mstd{0.197}{0.085} & \mstd{0.852}{0.033}\,/\,\mstd{0.580}{0.042} & \mstd{0.585}{0.045}\,/\,\mstd{0.598}{0.032} \\
 &  & Z & \mstd{4.16}{0.49}\,/\,\mstd{4.44}{0.17} & \mstd{6.03}{0.87}\,/\,\mstd{6.03}{0.30} & \mstd{0.728}{0.103}\,/\,\mstd{0.654}{0.029} & \mstd{0.462}{0.152}\,/\,\mstd{0.571}{0.037} & \mstd{0.728}{0.056}\,/\,\mstd{0.766}{0.020} & \mstd{0.688}{0.064}\,/\,\mstd{0.749}{0.024} \\
\addlinespace[1.5pt]
 & \multirow{3}{*}{S3-1} & X & \mstd{29.49}{1.26}\,/\,\mstd{20.95}{1.46} & \mstd{33.23}{1.40}\,/\,\mstd{24.74}{1.51} & \mstd{1.014}{0.034}\,/\,\mstd{1.453}{0.096} & \mstd{-0.029}{0.070}\,/\,\mstd{-1.119}{0.276} & \mstd{0.111}{0.125}\,/\,\mstd{-0.209}{0.119} & \mstd{0.075}{0.115}\,/\,\mstd{-0.215}{0.119} \\
 &  & Y & \mstd{21.41}{2.66}\,/\,\mstd{16.83}{1.74} & \mstd{27.36}{3.22}\,/\,\mstd{20.35}{1.82} & \mstd{0.974}{0.152}\,/\,\mstd{1.250}{0.114} & \mstd{0.029}{0.303}\,/\,\mstd{-0.574}{0.294} & \mstd{0.650}{0.130}\,/\,\mstd{0.138}{0.164} & \mstd{0.298}{0.151}\,/\,\mstd{0.121}{0.171} \\
 &  & Z & \mstd{7.66}{1.13}\,/\,\mstd{7.15}{1.10} & \mstd{9.96}{1.34}\,/\,\mstd{9.10}{1.39} & \mstd{1.205}{0.159}\,/\,\mstd{0.993}{0.150} & \mstd{-0.477}{0.386}\,/\,\mstd{-0.009}{0.312} & \mstd{0.371}{0.148}\,/\,\mstd{0.471}{0.153} & \mstd{0.285}{0.192}\,/\,\mstd{0.450}{0.160} \\
\addlinespace[1.5pt]
 & \multirow{3}{*}{S3-2} & X & \mstd{28.53}{1.13}\,/\,\mstd{17.30}{0.92} & \mstd{32.19}{1.05}\,/\,\mstd{19.65}{1.00} & \mstd{0.982}{0.028}\,/\,\mstd{1.153}{0.061} & \mstd{0.035}{0.054}\,/\,\mstd{-0.334}{0.141} & \mstd{0.228}{0.105}\,/\,\mstd{-0.099}{0.110} & \mstd{0.192}{0.114}\,/\,\mstd{-0.146}{0.113} \\
 &  & Y & \mstd{18.10}{2.05}\,/\,\mstd{15.65}{1.87} & \mstd{23.26}{2.70}\,/\,\mstd{19.24}{1.91} & \mstd{0.828}{0.134}\,/\,\mstd{1.183}{0.133} & \mstd{0.296}{0.228}\,/\,\mstd{-0.417}{0.325} & \mstd{0.709}{0.129}\,/\,\mstd{0.285}{0.147} & \mstd{0.382}{0.120}\,/\,\mstd{0.288}{0.153} \\
 &  & Z & \mstd{6.98}{1.21}\,/\,\mstd{7.46}{1.09} & \mstd{9.12}{1.33}\,/\,\mstd{9.50}{1.17} & \mstd{1.103}{0.149}\,/\,\mstd{1.038}{0.127} & \mstd{-0.238}{0.372}\,/\,\mstd{-0.093}{0.266} & \mstd{0.378}{0.153}\,/\,\mstd{0.430}{0.124} & \mstd{0.343}{0.225}\,/\,\mstd{0.406}{0.122} \\
\addlinespace[1.5pt]
 & \multirow{3}{*}{S3-4} & X & \mstd{29.56}{1.18}\,/\,\mstd{18.00}{1.14} & \mstd{32.97}{1.03}\,/\,\mstd{20.43}{1.12} & \mstd{1.006}{0.022}\,/\,\mstd{1.199}{0.073} & \mstd{-0.012}{0.045}\,/\,\mstd{-0.444}{0.173} & \mstd{0.098}{0.116}\,/\,\mstd{-0.110}{0.117} & \mstd{0.037}{0.106}\,/\,\mstd{-0.165}{0.110} \\
 &  & Y & \mstd{18.40}{2.01}\,/\,\mstd{16.75}{1.68} & \mstd{23.43}{2.58}\,/\,\mstd{20.35}{1.66} & \mstd{0.832}{0.113}\,/\,\mstd{1.251}{0.124} & \mstd{0.296}{0.194}\,/\,\mstd{-0.580}{0.313} & \mstd{0.734}{0.114}\,/\,\mstd{0.232}{0.130} & \mstd{0.385}{0.124}\,/\,\mstd{0.235}{0.146} \\
 &  & Z & \mstd{6.65}{1.07}\,/\,\mstd{7.21}{0.95} & \mstd{8.61}{1.30}\,/\,\mstd{9.21}{1.07} & \mstd{1.041}{0.151}\,/\,\mstd{1.006}{0.113} & \mstd{-0.107}{0.332}\,/\,\mstd{-0.024}{0.229} & \mstd{0.386}{0.164}\,/\,\mstd{0.449}{0.120} & \mstd{0.319}{0.200}\,/\,\mstd{0.422}{0.108} \\
\addlinespace[1.5pt]
 & \multirow{3}{*}{S4} & X & \mstd{28.24}{1.33}\,/\,\mstd{15.84}{0.70} & \mstd{31.67}{1.17}\,/\,\mstd{18.22}{0.87} & \mstd{0.984}{0.021}\,/\,\mstd{1.088}{0.048} & \mstd{0.032}{0.041}\,/\,\mstd{-0.187}{0.105} & \mstd{0.229}{0.123}\,/\,\mstd{0.038}{0.108} & \mstd{0.182}{0.074}\,/\,\mstd{0.011}{0.098} \\
 &  & Y & \mstd{18.69}{2.75}\,/\,\mstd{15.47}{1.80} & \mstd{24.70}{4.66}\,/\,\mstd{18.98}{2.15} & \mstd{0.776}{0.191}\,/\,\mstd{1.205}{0.133} & \mstd{0.367}{0.315}\,/\,\mstd{-0.466}{0.337} & \mstd{0.774}{0.096}\,/\,\mstd{0.327}{0.090} & \mstd{0.552}{0.081}\,/\,\mstd{0.311}{0.094} \\
 &  & Z & \mstd{8.12}{1.57}\,/\,\mstd{9.06}{1.53} & \mstd{10.42}{1.88}\,/\,\mstd{11.26}{1.75} & \mstd{1.243}{0.226}\,/\,\mstd{1.219}{0.166} & \mstd{-0.588}{0.614}\,/\,\mstd{-0.509}{0.406} & \mstd{0.325}{0.101}\,/\,\mstd{0.291}{0.120} & \mstd{0.344}{0.141}\,/\,\mstd{0.269}{0.115} \\
\midrule
\multirow{18}{*}{XYZ2} & \multirow{3}{*}{S1} & X & \mstd{13.83}{2.73}\,/\,\mstd{10.22}{1.07} & \mstd{19.52}{4.54}\,/\,\mstd{13.17}{1.46} & \mstd{0.667}{0.161}\,/\,\mstd{0.841}{0.092} & \mstd{0.533}{0.222}\,/\,\mstd{0.285}{0.153} & \mstd{0.754}{0.118}\,/\,\mstd{0.576}{0.103} & \mstd{0.757}{0.103}\,/\,\mstd{0.571}{0.092} \\
 &  & Y & \mstd{9.14}{1.99}\,/\,\mstd{4.90}{1.29} & \mstd{13.31}{2.49}\,/\,\mstd{7.35}{1.65} & \mstd{1.156}{0.252}\,/\,\mambamissing & \mstd{-0.392}{0.601}\,/\,\mambamissing & \mstd{0.609}{0.069}\,/\,\mambamissing & \mstd{0.550}{0.090}\,/\,\mambamissing \\
 &  & Z & \mstd{5.35}{1.12}\,/\,\mstd{5.83}{0.62} & \mstd{7.53}{2.20}\,/\,\mstd{7.23}{1.04} & \mstd{0.261}{0.071}\,/\,\mstd{0.448}{0.063} & \mstd{0.928}{0.042}\,/\,\mstd{0.796}{0.061} & \mstd{0.966}{0.019}\,/\,\mstd{0.899}{0.028} & \mstd{0.919}{0.020}\,/\,\mstd{0.846}{0.030} \\
\addlinespace[1.5pt]
 & \multirow{3}{*}{S2} & X & \mstd{11.53}{1.15}\,/\,\mstd{8.90}{0.58} & \mstd{16.79}{1.31}\,/\,\mstd{12.22}{0.88} & \mstd{0.574}{0.046}\,/\,\mstd{0.771}{0.058} & \mstd{0.669}{0.053}\,/\,\mstd{0.402}{0.090} & \mstd{0.821}{0.029}\,/\,\mstd{0.668}{0.054} & \mstd{0.806}{0.024}\,/\,\mstd{0.669}{0.051} \\
 &  & Y & \mstd{6.85}{1.26}\,/\,\mstd{3.93}{0.86} & \mstd{11.42}{2.43}\,/\,\mstd{7.37}{1.66} & \mstd{1.076}{0.241}\,/\,\mambamissing & \mstd{-0.204}{0.567}\,/\,\mambamissing & \mstd{0.536}{0.120}\,/\,\mambamissing & \mstd{0.483}{0.064}\,/\,\mambamissing \\
 &  & Z & \mstd{4.77}{1.31}\,/\,\mstd{4.83}{0.77} & \mstd{6.95}{2.33}\,/\,\mstd{6.37}{1.27} & \mstd{0.237}{0.080}\,/\,\mstd{0.393}{0.079} & \mstd{0.939}{0.044}\,/\,\mstd{0.841}{0.067} & \mstd{0.969}{0.023}\,/\,\mstd{0.918}{0.037} & \mstd{0.922}{0.023}\,/\,\mstd{0.878}{0.033} \\
\addlinespace[1.5pt]
 & \multirow{3}{*}{S3-1} & X & \mstd{27.48}{1.01}\,/\,\mstd{22.66}{1.37} & \mstd{30.10}{1.10}\,/\,\mstd{26.79}{1.59} & \mstd{1.030}{0.032}\,/\,\mstd{1.691}{0.106} & \mstd{-0.062}{0.067}\,/\,\mstd{-1.871}{0.349} & \mstd{0.073}{0.110}\,/\,\mstd{-0.175}{0.137} & \mstd{0.049}{0.101}\,/\,\mstd{-0.161}{0.142} \\
 &  & Y & \mstd{52.66}{9.58}\,/\,\mstd{35.41}{3.44} & \mstd{61.24}{9.73}\,/\,\mstd{38.44}{3.51} & \mstd{6.107}{1.519}\,/\,\mambamissing & \mstd{-38.554}{21.669}\,/\,\mambamissing & \mstd{0.414}{0.160}\,/\,\mambamissing & \mstd{0.394}{0.145}\,/\,\mambamissing \\
 &  & Z & \mstd{10.54}{2.46}\,/\,\mstd{8.16}{1.29} & \mstd{13.11}{2.91}\,/\,\mstd{10.13}{1.65} & \mstd{0.492}{0.344}\,/\,\mstd{0.649}{0.209} & \mstd{0.642}{1.025}\,/\,\mstd{0.536}{0.461} & \mstd{0.894}{0.088}\,/\,\mstd{0.785}{0.093} & \mstd{0.835}{0.083}\,/\,\mstd{0.749}{0.083} \\
\addlinespace[1.5pt]
 & \multirow{3}{*}{S3-2} & X & \mstd{27.15}{1.60}\,/\,\mstd{18.39}{1.19} & \mstd{29.88}{1.66}\,/\,\mstd{21.76}{1.27} & \mstd{1.023}{0.054}\,/\,\mstd{1.374}{0.078} & \mstd{-0.049}{0.111}\,/\,\mstd{-0.893}{0.216} & \mstd{0.144}{0.150}\,/\,\mstd{-0.148}{0.126} & \mstd{0.193}{0.154}\,/\,\mstd{-0.158}{0.130} \\
 &  & Y & \mstd{47.37}{6.36}\,/\,\mstd{29.27}{2.44} & \mstd{52.03}{6.09}\,/\,\mstd{31.87}{2.40} & \mstd{5.200}{1.163}\,/\,\mambamissing & \mstd{-27.360}{13.535}\,/\,\mambamissing & \mstd{0.514}{0.197}\,/\,\mambamissing & \mstd{0.416}{0.163}\,/\,\mambamissing \\
 &  & Z & \mstd{11.56}{3.18}\,/\,\mstd{8.56}{1.70} & \mstd{14.15}{3.34}\,/\,\mstd{10.73}{1.95} & \mstd{0.534}{0.399}\,/\,\mstd{0.688}{0.230} & \mstd{0.559}{1.352}\,/\,\mstd{0.475}{0.538} & \mstd{0.873}{0.129}\,/\,\mstd{0.750}{0.128} & \mstd{0.817}{0.105}\,/\,\mstd{0.709}{0.130} \\
\addlinespace[1.5pt]
 & \multirow{3}{*}{S3-4} & X & \mstd{26.94}{0.96}\,/\,\mstd{18.92}{1.07} & \mstd{29.11}{0.93}\,/\,\mstd{22.77}{1.62} & \mstd{0.996}{0.026}\,/\,\mstd{1.438}{0.105} & \mstd{0.007}{0.052}\,/\,\mstd{-1.077}{0.303} & \mstd{0.158}{0.108}\,/\,\mstd{-0.132}{0.100} & \mstd{0.175}{0.128}\,/\,\mstd{-0.141}{0.099} \\
 &  & Y & \mstd{48.42}{6.65}\,/\,\mstd{26.38}{2.81} & \mstd{53.82}{6.30}\,/\,\mstd{29.81}{2.90} & \mstd{5.390}{1.300}\,/\,\mambamissing & \mstd{-29.704}{16.607}\,/\,\mambamissing & \mstd{0.586}{0.155}\,/\,\mambamissing & \mstd{0.469}{0.136}\,/\,\mambamissing \\
 &  & Z & \mstd{10.90}{2.69}\,/\,\mstd{8.39}{1.32} & \mstd{13.53}{3.04}\,/\,\mstd{10.50}{1.64} & \mstd{0.513}{0.401}\,/\,\mstd{0.674}{0.228} & \mstd{0.580}{1.373}\,/\,\mstd{0.494}{0.564} & \mstd{0.891}{0.117}\,/\,\mstd{0.762}{0.139} & \mstd{0.827}{0.105}\,/\,\mstd{0.720}{0.132} \\
\addlinespace[1.5pt]
 & \multirow{3}{*}{S4} & X & \mstd{28.40}{1.33}\,/\,\mstd{18.15}{0.76} & \mstd{31.64}{2.46}\,/\,\mstd{21.71}{1.05} & \mstd{1.079}{0.086}\,/\,\mstd{1.388}{0.074} & \mstd{-0.171}{0.196}\,/\,\mstd{-0.930}{0.205} & \mstd{-0.029}{0.175}\,/\,\mstd{0.011}{0.151} & \mstd{0.035}{0.179}\,/\,\mstd{-0.007}{0.138} \\
 &  & Y & \mstd{33.95}{3.45}\,/\,\mstd{24.83}{2.39} & \mstd{39.74}{3.56}\,/\,\mstd{27.23}{2.81} & \mstd{3.458}{0.575}\,/\,\mambamissing & \mstd{-11.239}{4.141}\,/\,\mambamissing & \mstd{0.548}{0.070}\,/\,\mambamissing & \mstd{0.507}{0.074}\,/\,\mambamissing \\
 &  & Z & \mstd{11.83}{1.25}\,/\,\mstd{8.80}{0.79} & \mstd{14.60}{1.64}\,/\,\mstd{11.25}{1.13} & \mstd{0.507}{0.050}\,/\,\mstd{0.697}{0.067} & \mstd{0.741}{0.051}\,/\,\mstd{0.511}{0.097} & \mstd{0.882}{0.030}\,/\,\mstd{0.740}{0.058} & \mstd{0.841}{0.029}\,/\,\mstd{0.713}{0.052} \\
\midrule
\multirow{18}{*}{XYZ3} & \multirow{3}{*}{S1} & X & \mstd{16.81}{3.82}\,/\,\mstd{11.75}{1.75} & \mstd{22.89}{4.94}\,/\,\mstd{14.40}{2.00} & \mstd{0.767}{0.176}\,/\,\mstd{0.892}{0.127} & \mstd{0.385}{0.281}\,/\,\mstd{0.191}{0.238} & \mstd{0.659}{0.181}\,/\,\mstd{0.478}{0.187} & \mstd{0.634}{0.188}\,/\,\mstd{0.419}{0.186} \\
 &  & Y & \mstd{16.40}{8.91}\,/\,\mstd{13.01}{4.02} & \mstd{23.19}{11.37}\,/\,\mstd{18.31}{4.61} & \mstd{0.588}{0.285}\,/\,\mstd{0.827}{0.187} & \mstd{0.585}{0.472}\,/\,\mstd{0.286}{0.357} & \mstd{0.784}{0.258}\,/\,\mstd{0.577}{0.255} & \mstd{0.705}{0.251}\,/\,\mstd{0.613}{0.277} \\
 &  & Z & \mstd{8.40}{3.82}\,/\,\mstd{7.03}{1.24} & \mstd{11.42}{4.80}\,/\,\mstd{8.81}{1.72} & \mstd{0.500}{0.212}\,/\,\mstd{0.679}{0.186} & \mstd{0.712}{0.290}\,/\,\mstd{0.510}{0.289} & \mstd{0.866}{0.124}\,/\,\mstd{0.745}{0.146} & \mstd{0.815}{0.129}\,/\,\mstd{0.719}{0.136} \\
\addlinespace[1.5pt]
 & \multirow{3}{*}{S2} & X & \mstd{12.55}{0.62}\,/\,\mstd{9.83}{0.33} & \mstd{17.27}{1.25}\,/\,\mstd{12.80}{0.56} & \mstd{0.577}{0.039}\,/\,\mstd{0.785}{0.036} & \mstd{0.666}{0.046}\,/\,\mstd{0.383}{0.056} & \mstd{0.820}{0.030}\,/\,\mstd{0.634}{0.032} & \mstd{0.807}{0.029}\,/\,\mstd{0.600}{0.031} \\
 &  & Y & \mstd{11.21}{1.41}\,/\,\mstd{9.55}{0.58} & \mstd{17.83}{3.22}\,/\,\mstd{14.80}{1.00} & \mstd{0.453}{0.079}\,/\,\mstd{0.658}{0.052} & \mstd{0.790}{0.074}\,/\,\mstd{0.565}{0.067} & \mstd{0.897}{0.042}\,/\,\mstd{0.761}{0.040} & \mstd{0.828}{0.026}\,/\,\mstd{0.777}{0.031} \\
 &  & Z & \mstd{5.41}{0.73}\,/\,\mstd{5.25}{0.46} & \mstd{8.16}{1.50}\,/\,\mstd{7.05}{0.64} & \mstd{0.354}{0.066}\,/\,\mstd{0.527}{0.045} & \mstd{0.871}{0.049}\,/\,\mstd{0.721}{0.048} & \mstd{0.937}{0.022}\,/\,\mstd{0.855}{0.022} & \mstd{0.902}{0.024}\,/\,\mstd{0.839}{0.031} \\
\addlinespace[1.5pt]
 & \multirow{3}{*}{S3-1} & X & \mstd{26.63}{1.22}\,/\,\mstd{20.65}{1.38} & \mstd{30.51}{1.27}\,/\,\mstd{24.91}{1.54} & \mstd{1.024}{0.035}\,/\,\mstd{1.529}{0.101} & \mstd{-0.051}{0.071}\,/\,\mstd{-1.349}{0.312} & \mstd{0.083}{0.115}\,/\,\mstd{-0.118}{0.111} & \mstd{0.057}{0.115}\,/\,\mstd{-0.162}{0.106} \\
 &  & Y & \mstd{35.57}{4.46}\,/\,\mstd{27.02}{2.13} & \mstd{45.15}{5.24}\,/\,\mstd{31.77}{2.36} & \mstd{1.153}{0.139}\,/\,\mstd{1.421}{0.122} & \mstd{-0.348}{0.324}\,/\,\mstd{-1.034}{0.352} & \mstd{0.533}{0.110}\,/\,\mstd{0.009}{0.165} & \mstd{0.487}{0.131}\,/\,\mstd{0.009}{0.166} \\
 &  & Z & \mstd{10.17}{1.98}\,/\,\mstd{8.94}{1.12} & \mstd{12.89}{2.47}\,/\,\mstd{11.20}{1.48} & \mstd{0.566}{0.113}\,/\,\mstd{0.849}{0.126} & \mstd{0.668}{0.141}\,/\,\mstd{0.265}{0.219} & \mstd{0.836}{0.082}\,/\,\mstd{0.616}{0.129} & \mstd{0.815}{0.079}\,/\,\mstd{0.600}{0.139} \\
\addlinespace[1.5pt]
 & \multirow{3}{*}{S3-2} & X & \mstd{24.60}{1.71}\,/\,\mstd{16.27}{0.99} & \mstd{28.25}{1.78}\,/\,\mstd{19.34}{1.24} & \mstd{0.949}{0.067}\,/\,\mstd{1.188}{0.083} & \mstd{0.094}{0.132}\,/\,\mstd{-0.418}{0.205} & \mstd{0.336}{0.164}\,/\,\mstd{0.023}{0.139} & \mstd{0.306}{0.160}\,/\,\mstd{-0.038}{0.117} \\
 &  & Y & \mstd{29.87}{3.81}\,/\,\mstd{23.09}{2.30} & \mstd{37.51}{4.66}\,/\,\mstd{26.98}{2.57} & \mstd{0.957}{0.119}\,/\,\mstd{1.206}{0.120} & \mstd{0.070}{0.239}\,/\,\mstd{-0.468}{0.294} & \mstd{0.675}{0.096}\,/\,\mstd{0.169}{0.199} & \mstd{0.649}{0.120}\,/\,\mstd{0.152}{0.202} \\
 &  & Z & \mstd{11.66}{2.05}\,/\,\mstd{9.49}{1.15} & \mstd{14.89}{2.31}\,/\,\mstd{12.29}{1.46} & \mstd{0.654}{0.109}\,/\,\mstd{0.931}{0.126} & \mstd{0.561}{0.150}\,/\,\mstd{0.118}{0.241} & \mstd{0.764}{0.096}\,/\,\mstd{0.495}{0.163} & \mstd{0.743}{0.099}\,/\,\mstd{0.466}{0.174} \\
\addlinespace[1.5pt]
 & \multirow{3}{*}{S3-4} & X & \mstd{25.02}{1.17}\,/\,\mstd{16.72}{1.11} & \mstd{28.31}{1.20}\,/\,\mstd{20.19}{1.71} & \mstd{0.951}{0.043}\,/\,\mstd{1.239}{0.107} & \mstd{0.094}{0.084}\,/\,\mstd{-0.547}{0.271} & \mstd{0.328}{0.154}\,/\,\mstd{0.064}{0.115} & \mstd{0.282}{0.154}\,/\,\mstd{0.009}{0.106} \\
 &  & Y & \mstd{33.00}{3.89}\,/\,\mstd{22.92}{2.07} & \mstd{41.98}{4.72}\,/\,\mstd{27.32}{2.13} & \mstd{1.072}{0.129}\,/\,\mstd{1.221}{0.094} & \mstd{-0.166}{0.282}\,/\,\mstd{-0.499}{0.226} & \mstd{0.569}{0.115}\,/\,\mstd{0.164}{0.136} & \mstd{0.526}{0.135}\,/\,\mstd{0.155}{0.146} \\
 &  & Z & \mstd{11.10}{2.28}\,/\,\mstd{9.20}{1.23} & \mstd{14.28}{2.67}\,/\,\mstd{12.06}{1.45} & \mstd{0.628}{0.129}\,/\,\mstd{0.915}{0.135} & \mstd{0.590}{0.179}\,/\,\mstd{0.146}{0.256} & \mstd{0.789}{0.099}\,/\,\mstd{0.539}{0.151} & \mstd{0.763}{0.107}\,/\,\mstd{0.504}{0.160} \\
\addlinespace[1.5pt]
 & \multirow{3}{*}{S4} & X & \mstd{26.32}{2.25}\,/\,\mstd{16.45}{0.93} & \mstd{30.59}{2.47}\,/\,\mstd{19.59}{1.17} & \mstd{1.022}{0.069}\,/\,\mstd{1.212}{0.067} & \mstd{-0.048}{0.147}\,/\,\mstd{-0.474}{0.161} & \mstd{0.141}{0.161}\,/\,\mstd{-0.066}{0.088} & \mstd{0.177}{0.146}\,/\,\mstd{-0.129}{0.092} \\
 &  & Y & \mstd{28.12}{5.18}\,/\,\mstd{22.49}{1.55} & \mstd{35.37}{6.31}\,/\,\mstd{25.96}{1.62} & \mstd{0.898}{0.162}\,/\,\mstd{1.177}{0.075} & \mstd{0.171}{0.302}\,/\,\mstd{-0.391}{0.179} & \mstd{0.661}{0.159}\,/\,\mstd{0.191}{0.133} & \mstd{0.601}{0.167}\,/\,\mstd{0.207}{0.126} \\
 &  & Z & \mstd{12.40}{2.01}\,/\,\mstd{10.09}{0.92} & \mstd{15.75}{2.44}\,/\,\mstd{12.65}{1.23} & \mstd{0.689}{0.109}\,/\,\mstd{0.963}{0.107} & \mstd{0.515}{0.164}\,/\,\mstd{0.063}{0.207} & \mstd{0.752}{0.108}\,/\,\mstd{0.441}{0.187} & \mstd{0.744}{0.104}\,/\,\mstd{0.429}{0.149} \\
\bottomrule
\end{tabular}%
}
\par\smallskip
\noindent\parbox{\textwidth}{\raggedright\footnotesize
\textit{Note:} The Y direction in XYZ2 is fixed on stair terrain, resulting in constant ground-truth values for the contralateral Y-axis. NRMSE, $R^2$, Pearson $r$, and Spearman $\rho$ are thus undefined.
}
\end{table*}
%------------------------------------------
%------------------------------------------
%------------------------------------------
\subsubsection{Terrain constraint prediction}

Unlike orientation angle prediction and gait phase prediction, terrain constraint prediction estimates environmental spatial constraints from human locomotion recordings.
The aggregate ipsilateral and contralateral results are summarized in TABLE~\ref{tab:terrain_limb_generalization}.
Test scenarios and valid constraint components differ across settings. 
Aggregate results are thus supplemented by comparisons on shared test scenarios and valid components.
Detailed Mamba results under single-axis, two-axis, and three-axis constraints are reported in
TABLES~\ref{tab:mamba_single_paired}--\ref{tab:mamba_triple_paired}, respectively, to examine performance across scenarios and constraint directions.

Under S1, models are evaluated on unseen subjects within terrain scenarios represented in training.
Across all eight models, contralateral predictions have lower MAE but also lower $R^2$, Pearson $r$, and Spearman $\rho$.
The lower absolute errors are not accompanied by better performance relative to target variability or stronger correlations with terrain annotations.
Ipsilateral and contralateral prediction quality cannot be assessed from MAE alone.
Detailed results for Mamba reveal differences across constraint directions.
In the single-axis $X$ scenario, ipsilateral MAE is 9.03~cm, compared with 16.67~cm in the $Y$ scenario.
However, ipsilateral NRMSE is 1.237 in $X$ and 0.574 in $Y$, while Pearson $r$ is 0.15 and 0.83, respectively.
After normalization by target variability, prediction error is lower in the $Y$ scenario despite the larger MAE.
The stronger Y-axis correlation also indicates better capture of forward constraint variations than lateral constraint variations in the $X$ scenario.
Differences in annotation scale and variability must be considered before interpreting a larger absolute error as poorer prediction.
Vertical prediction also varies with terrain configuration.
Ipsilateral $R^2$ is $-0.43$ in $Z1$, compared with 0.79 in $Z4$ and 0.93 in the combined scenario $XYZ2$.
The negative $R^2$ in $Z1$ indicates poor performance relative to the mean baseline, whereas the positive values
in $Z4$ and $XYZ2$ indicate substantial explained variance.
The high $R^2$ in $XYZ2$ shows that vertical constraint variations can be captured for unseen subjects even when horizontal constraints are also present.
The contrast between $Z1$ and $XYZ2$ further shows that the number of constrained axes alone does not determine prediction difficulty.

S2 uses subject-level five-fold cross-validation with the same scenario coverage as S1.
Compared with S1, six of the eight models achieve lower ipsilateral and contralateral MAE and RMSE, whereas PatchTST and Transformer exhibit higher errors.
The contrasting trends indicate that performance varies across subject partitions and evaluation protocols, with different responses across models.
For Mamba, ipsilateral MAE in the single-axis $X$ scenario decreases by 15.4\% relative to S1.
However, $R^2$ remains negative at $-0.06$, despite an increase from $-0.55$.
The reduction in absolute error does not establish reliable prediction of lateral constraint variations.
In contrast, ipsilateral X-axis $R^2$ in $XY1$ increases from $-0.27$ to 0.33.
The transition to a positive $R^2$ indicates better performance relative to the mean baseline under S2.
The different outcomes in $X$ and $XY1$ show that lateral prediction difficulty depends on the terrain configuration, rather than on the constraint direction alone.
For vertical constraints, ipsilateral $R^2$ in $Z2$ increases from 0.64 to 0.93, whereas the corresponding value in $XYZ2$
remains high at approximately 0.93--0.94.
The improvement in $Z2$ suggests greater sensitivity to the subject partition, while the stable performance in $XYZ2$ supports the consistency of vertical prediction across the two evaluation protocols.
Ipsilateral $R^2$ in the $Y$ scenario also remains similar, at 0.67 under S1 and 0.65 under S2.
The stable Y-axis performance indicates that the ability to capture forward constraint variations is retained across subject partitions.

The S3 settings evaluate transfer from basic locomotion and single-axis constraint scenarios to unseen constraint combinations.
The evaluation also examines the benefit of adding combined constraint scenarios to training.
Under S3-1, all models have higher aggregate ipsilateral and contralateral MAE than under S2.
Contralateral $R^2$ ranges from $-0.57$ to $-0.12$, which indicates poor prediction relative to the mean baseline.
Although the test scenario coverage differs from S2, the negative $R^2$ values reveal limitations in predicting unseen constraint combinations.
The detailed Mamba results show that transferability differs across constraint directions within the same scenario.
On $XYZ2$, ipsilateral Z-axis Pearson $r$ and Spearman $\rho$ reach 0.89 and 0.84, respectively, with an $R^2$ of 0.64.
The positive $R^2$ and strong correlations indicate that the model captures vertical constraint variations in this unseen combined configuration.
In contrast, ipsilateral Y-axis Pearson $r$ is only 0.41, and MAE reaches 52.66~cm.
The weaker correlation and large absolute error indicate limited transfer of forward constraint prediction to $XYZ2$.
Successful transfer of vertical information does not imply equally effective prediction of other constraint components.
S3-2 adds $XY1$--$XY3$ to training.
Compared with S3-1, aggregate ipsilateral MAE decreases for six models and contralateral MAE decreases for all eight.
Because $XY1$--$XY3$ are also removed from testing, the aggregate changes alone do not isolate the benefit of the expanded training set.
Comparisons on shared test scenarios provide clearer evidence.
For Mamba on $XY6$, ipsilateral and contralateral X-axis MAEs decrease by 27.2\% and 42.9\%, respectively.
The corresponding Pearson $r$ values increase from 0.18 and 0.23 to 0.63 and 0.56.
The simultaneous reductions in error and increases in correlation show improved prediction of lateral constraint variations in an unseen two-axis configuration.
Exposure to combined constraints provides useful training information beyond the individual-axis scenarios.
S3-3 uses the same training scenarios as S3-2 but restricts testing to $XY4$--$XY6$.
Aggregate errors decrease, while performance on shared test scenarios remains similar.
The lower aggregate errors reflect the exclusion of three-axis test scenarios rather than a consistent improvement on the remaining two-axis scenarios.
Separate evaluation of two-axis and three-axis configurations helps distinguish prediction difficulty from changes in test scenario composition.
S3-4 expands the S3-1 training set with all two-axis scenarios.
For Mamba on $XYZ2$, ipsilateral and contralateral Y-axis MAEs decrease by 8.1\% and 25.5\%, respectively, relative to S3-1.
The reductions show that exposure to two-axis constraints can also benefit forward constraint prediction in an unseen three-axis scenario.
However, relative to S3-2, ipsilateral MAE increases by 2.2\%, while contralateral MAE decreases by 9.9\%.
Expanding coverage from selected to all two-axis scenarios does not produce uniform gains, even within the same test scenario.

S4 evaluates unseen subjects on the same three-axis test scenarios as S3-4.
Compared with S3-4, five models have higher ipsilateral MAE and six have higher contralateral MAE.
The increases suggest that prediction becomes more difficult for most models when the test subjects are also unseen.
However, Mamba and Transformer achieve lower MAE for both ipsilateral and contralateral predictions.
Because the evaluated subject groups differ between S3-4 and S4, the mixed trends reflect model-dependent performance
across subject groups rather than a uniform decline under joint generalization.
Detailed Mamba results show that vertical prediction on $XYZ2$ remains comparatively stable.
Ipsilateral and contralateral Z-axis Pearson $r$ values change from 0.89 and 0.76 under S3-4 to 0.88 and 0.74 under S4.
The retained correlations indicate that the model continues to capture vertical constraint variations when the test subjects are unseen.
In contrast, X-axis Pearson $r$ values remain low, at 0.16 and $-0.13$ under S3-4 and $-0.03$ and 0.01 under S4.
Lateral prediction is weak under both settings, so the difficulty is not specific to the additional subject generalization requirement in S4.
Vertical prediction also differs across terrain configurations.
Ipsilateral Z-axis $R^2$ on $XYZ1$ decreases from $-0.11$ under S3-4 to $-0.59$ under S4, whereas the corresponding value on $XYZ2$ remains positive at 0.74 under S4.
The deterioration on $XYZ1$ shows that an already weak prediction does not generalize reliably to the held-out subject group.
The contrast with $XYZ2$ indicates that the transferability of vertical motion-terrain relationships depends on the terrain configuration.

Subject-level evaluations support the feasibility of inferring terrain constraints from human locomotion across individuals, although performance varies with subject partitioning, constraint direction, and terrain configuration.
Training with individual constraints enables some motion-terrain relationships to transfer to unseen combinations.
Additional combined scenarios improve prediction on shared test scenarios, but the improvements vary across constraint components.
Under joint generalization, correlations remain strong for some components but weaken substantially for others.
The substantial numerical errors indicate that the evaluated methods do not yet provide consistently accurate terrain estimates across subjects and scenarios.
Relatively strong correlations for selected components nevertheless indicate that the models capture part of the variation in terrain constraints.
TerraCon provides paired motion recordings and quantitative terrain annotations across individual and combined constraints for investigating these generalization limits and supporting the development and evaluation of terrain inference methods for terrain-adaptive assistance in lower-limb robots.

%------------------------------------------

%--------------------------------------
%--------------------------------------
%--------------------------------------

%------------------------------------------

%--------------------------------------
%--------------------------------------
%--------------------------------------

\section{Conclusion}
\label{sec:conclusion}
In this paper, we present TerraCon, a terrain constraint-annotated human locomotion dataset.
A locomotion-centered coordinate frame is established to describe terrain constraints along the lateral, forward, and vertical directions.
Based on this frame, scenarios with individual and combined directional constraints are designed.
Analysis of the collected data shows that variations in constraint magnitude, spatial arrangement, and directional combinations are associated with changes in lower-limb orientations and gait timing.
Bilateral gait phase labels are generated from gait events identified using inertial and plantar pressure signals.
Quantitative ipsilateral and contralateral terrain annotations further link wearable motion recordings to environmental spatial constraints.

The benchmark comprises orientation angle prediction, gait phase prediction, and terrain constraint prediction.
Representative models are evaluated under subject-level, scenario-level, and joint generalization settings.
Compared with training only on level walking and stair scenarios, training with additional single-axis constraint scenarios improves angle and gait phase prediction under unseen combined constraints.
Such findings support the value of decomposing terrain constraints during scenario design to learn motion patterns that transfer to more complex configurations.
For terrain constraint prediction, correlations between predictions and ground truth support the feasibility of inferring terrain information from lower-limb motion.
However, substantial numerical errors and inconsistent performance across directions and scenarios reveal limitations of the evaluated methods.
Further research is needed to improve prediction accuracy and generalization across subjects and terrain configurations to support reliable assistance in lower-limb robots.

TerraCon supports research on human-terrain interactions during locomotion  for assistive robotics.
The current dataset maintains a fixed direction of travel within each trial.
Future work will include changes in heading and update the locomotion-centered coordinate frame accordingly.
Combining inferred terrain constraints with spatial localization will also be explored for three-dimensional terrain mapping.
Such  maps could provide a shared environmental representation to support information exchange and coordination among humans, wearable robots, and other robotic systems.

\bibliographystyle{IEEEtran}
\bibliography{references}

\end{document}